\def\publiccopy{}
\documentclass{article}
\ifdefined\pdfminorversion\pdfminorversion=7\relax\fi
\usepackage[T1]{fontenc}
\usepackage[utf8]{inputenc}
\usepackage{microtype,graphicx,booktabs,xcolor,colortbl,enumitem}
\definecolor{pay}{HTML}{1D5FAD}\definecolor{mist}{HTML}{E6EEF8}
\usepackage{hyperref}
\usepackage{xurl}

\ifdefined\publiccopy\usepackage[preprint]{icml2027}\else\usepackage{icml2027}\fi
\usepackage{amsmath,amssymb,mathtools,amsthm}
\usepackage[capitalize,noabbrev]{cleveref}
\hypersetup{pdftitle={Constant Share: Compute-Optimal Recursive Self-Improvement},colorlinks=true,linkcolor=pay,citecolor=pay,urlcolor=pay}
\theoremstyle{plain}
\newtheorem{theorem}{Theorem}
\newtheorem{lemma}[theorem]{Lemma}
\newtheorem{proposition}[theorem]{Proposition}
\newtheorem{corollary}[theorem]{Corollary}
\theoremstyle{definition}

\newcommand{\ministral}{Ministral 3 14B}\newcommand{\smollm}{SmolLM2 1.7B}
\crefname{assumption}{Assumption}{Assumptions}
\newcommand{\Pro}{\mathbb P}\newcommand{\Ex}{\mathbb E}
\newcommand{\ld}[2]{\makebox[2.3em][r]{#1}\,#2}
\newcommand{\val}[2]{#1}
\newcommand{\ci}[3]{#1 to #2}

\icmltitlerunning{Constant Share: Compute-Optimal Recursive Self-Improvement}

\begin{document}
\twocolumn[
\icmltitle{Constant Share:\\Compute-Optimal Recursive Self-Improvement}
\icmlsetsymbol{equal}{*}
\begin{icmlauthorlist}
\icmlauthor{Erfan Darzi}{harvard,mit}
\icmlauthor{Aliasghar Pourghani}{equal,purdue}
\icmlauthor{Shahab Rahimirad}{equal,purduecs}
\icmlauthor{Sheng He}{harvard}
\end{icmlauthorlist}
\icmlaffiliation{harvard}{Harvard University}
\icmlaffiliation{mit}{Massachusetts Institute of Technology (MIT)}
\icmlaffiliation{purdue}{Elmore Family School of Electrical and Computer Engineering, Purdue University}
\icmlaffiliation{purduecs}{Department of Computer Science, Purdue University}
\icmlcorrespondingauthor{Erfan Darzi}{darzi@mit.edu}
\icmlkeywords{recursive self-improvement, compute allocation, optimal stopping, prompt optimization}
\vskip 0.3in
]
\printAffiliationsAndNotice{\icmlEqualContribution}
\hypersetup{pdftitle={Constant Share: Compute-Optimal Recursive Self-Improvement}}

\begin{abstract}
Self-improving AI systems rewrite their own prompts, code and agents, yet there is no principled answer to when to stop improving and start deployment. Both draw on one total budget of model calls. Across hundreds of logged runs of prompt optimizers, GEPA and HyperAgents, running self-improvement to completion (the full-run baseline) can yield fewer correct answers than the no-improvement baseline. Many loops stop when progress stalls, yet stalled runs gain as much in the next round as runs that just improved. We prove that if versions, the initial one included, arrive in random order, waiting for improvements cannot beat the best fixed number of candidates (proposed rewrites). The best share of calls for improvement is set by the elasticity of accuracy (its percentage gain per 1\% more checks). Given only a range of elasticities, no rule that sees only its own run beats one constant share in the worst case, even if it sees the exact accuracy at every step. Our \emph{constant-share rule} stops improving once 4\% of all calls are spent, without observing scores. With its share set on separate runs and all calls priced alike, 
its average number of correct answers stays within 1\% of that of the best single share in hindsight at all six total budgets tested, and it beats
the no-improvement and full-run baselines and stall-based rules, and both baselines again on new models with longer runs.
\end{abstract}

\section{Introduction}
\label{sec:intro}

\begin{figure*}[t]
\centering
\includegraphics[width=\textwidth]{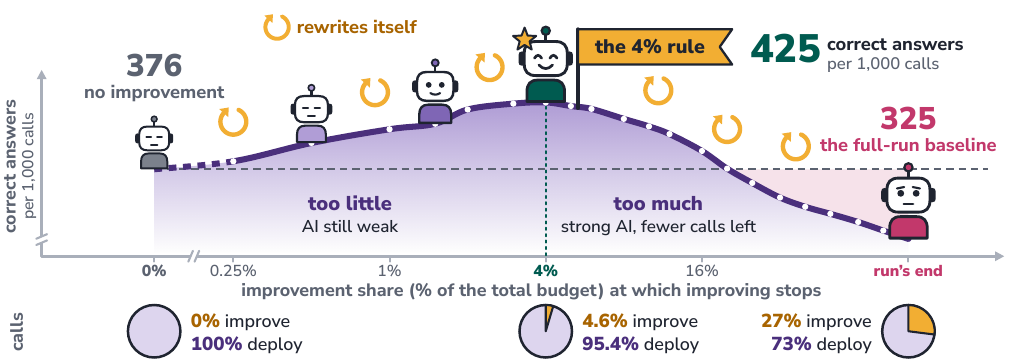}
\caption{\textbf{When to stop improving.} Under a fixed total budget of \val{16{,}384}{idea.B} model calls shared between testing candidates and answering new questions, the curve shows correct answers per 1{,}000 calls against the share of calls after which improvement stops (log scale; the vertical axis does not start at zero), averaged with equal weight over the four test sets (\val{466}{idea.runs} runs). The full-run baseline trails the no-improvement baseline (dashed line), whereas the 4\% rule (set on separate runs) yields \val{49}{idea.vs_never} more correct answers than the no-improvement baseline (95\% CI \ci{27}{70}{idea.vs_never}) and \val{99}{idea.vs_full} more than the full-run baseline (CI \ci{87}{113}{idea.vs_full}; plotted values are rounded). Pies show the calls actually spent; because rounds are never cut short, the 4\% rule spends \val{4.6}{idea.share4.tests}\% on checks on average, and the full-run baseline stops after \val{27}{idea.full.tests}\%. Over the four larger total budgets of our main averages, the rule's lead over the full-run baseline is \val{14.0}{rule.full.lead} (\cref{sec:results}).}
\label{fig:idea}
\end{figure*}

Self-improving AI systems are moving from demonstrations to compute-intensive pipelines. Across prompt optimization, algorithm discovery, agent engineering and automated research \citep{novikov2025alphaevolve,agrawal2026gepa,zhang2025dgm,zhang2026hyperagents,rsi2026research}, a self-improvement loop uses its language model in two competing ways under one shared total budget. It tests \emph{candidates} (proposed rewrites of the system) on labelled questions (each such call is a \emph{check}), and in \emph{deployment} it does the work the system was built for, answering new questions with the version held. The field builds stronger optimizers but still lacks a compute-allocation law for a basic question: how much compute should an AI system spend improving itself before switching to deployment? Spending too little leaves a weak system for deployment, whereas spending too much leaves too few calls for it.
Fixed total budgets like this are common in practice. Organizations often cap what they spend on model calls over a set period, such as a month \citep{qin2026pathwise}. Studies that choose which model should answer each question also work with one total budget, and try to get as many correct answers or solved tasks from it as possible \citep{zhang2024treacle,qin2026pathwise}. 
Just as \citet{hoffmann2022training} established compute-optimal scaling for pretraining, we seek the \emph{compute-optimal} improvement share that maximizes total correct answers for a fixed total budget.

Ignoring this tradeoff can make self-improvement harmful (\cref{fig:idea}). When we replay \val{466}{idea.runs} logged runs under a shared total budget of \val{16{,}384}{idea.B} calls each, running them to their logged end (the full-run baseline) spends \val{27}{idea.full.tests}\% of all calls on checks and yields \val{13}{idea.loss_pct}\% \emph{fewer} correct answers than the no-improvement baseline. Stopping the same runs once 4\% of the total budget is spent turns that loss into a \val{13}{idea.gain_pct}\% gain. The loop is the same in both cases; only the stopping point differs. We make three contributions: an empirical finding, a theory and a stopping rule.

\textbf{Finding.} Existing loops miss this gain because of how they stop. Loops stop at a fixed \emph{improvement limit} of rounds or checks \citep{hu2025adas,zhang2025dgm,agrawal2026gepa}, or, under \emph{stall-based} rules, once several consecutive rounds bring no accepted candidate (\emph{stalled rounds}) or no top-score gain \citep{zhang2025aflow}. Fixed improvement limits ignore how much deployment follows, while stall-based rules rest on an untested premise: that a \emph{stalled run}, whose recent rounds were all stalled, would gain little accuracy from more rounds. Testing this premise on \val{823}{long.total} logged runs across five sets of runs shows that it fails in two ways. First, among runs at the same round, a long stall does not mean a smaller average gain in the next round. Second, a rule waiting for improvements (accepted candidates) picks a stopping round by observing one run. This round works no better on that \emph{observed run} than on its \emph{replicate runs}, which the rule never observes: independent runs with the same configuration (all settings except the seed) and other seeds. What decides when to stop is instead the \emph{total budget}, all calls shared by improvement and deployment. Eight times the total budget calls for \val{4.8}{look.measured.times} times as many checks (95\% CI \val{2.2}{look.measured.times.low} to \val{8.0}{look.measured.times.high}), and one improvement share of 4\% gives nearly as many correct answers on average as the hindsight-optimal share at all six total budgets (\cref{fig:share}).

\textbf{Theory.} 
Our theory explains why patience rules (which count stalled rounds) and other rules that see only the order of the scores fail. It bounds what reading the score values can add when the log does not predict the next gain or under i.i.d. search, and explains why sizing improvement to the total budget succeeds.
First, suppose versions, the initial one included, arrive in random order and each candidate's cost is fixed in advance. Then the accuracy of the version held is independent of when candidates were accepted, so no rule observing this timing beats the best fixed number of candidates on average (\cref{thm:watch}). Even an oracle rule that sees exact accuracies gains little if returns diminish (\cref{thm:perfect}). Second, the best share is set by the \emph{elasticity} of accuracy, the percentage accuracy gain from 1\% more checks (\cref{thm:share}). The elasticity ranks the best shares of \val{17}{fit.many.kinds} task--model pairs (runs of one set that share the task and the model that answers) with rank correlation \val{0.91}{fit.many.rank} (\cref{fig:kinds}). How fast gains diminish predicts how the best number of checks scales with the total budget, forecasting \val{4.7}{look.predicted.times}-fold growth for eight times the total budget (\cref{thm:growth}). Third, when only a range of elasticities is known, no rule that sees only its own run beats one constant share in the worst case, even if it observes the exact accuracy at every step (\cref{thm:minimax}).

\textbf{Rule.} 
The theory motivates using a constant share, and the design runs set its value. The resulting \emph{constant-share rule} (\cref{sec:rule}) is a default for when nothing is known about a loop: stop improving once 4\% of the total budget is spent,
regardless of selection scores. Set solely on \val{317}{design.runs} design runs and tested on \val{466}{all.runs} test runs, with all calls priced alike, the 4\% rule delivers on average \val{18}{rule.never.lead_pct}\% more correct answers than the no-improvement baseline, \val{3}{rule.full.lead_pct}\% more than the full-run baseline and \val{4}{rule.patience5.lead_pct}\% more than stopping after five stalled rounds across 32{,}768 to 262{,}144 calls. Across 8{,}192 to 262{,}144 calls, 
its average number of correct answers stays within 1\% of that of the hindsight-optimal share at each of the six total budgets,
whereas every rule in \cref{tab:rules} that ignores the total budget falls at least \val{3.5}{safe.min_worst}\% behind somewhere, even under its safest design-run setting. With task--model pairs weighted equally, the rule loses \val{3.9}{pair.share4}\% on average against each pair's own best share, versus \val{5.4}{pair.others.min}\% to \val{19.7}{pair.others.max}\% for the \val{16}{count.others} baselines and competing rules.

Finally, the same 4\% share, unchanged, remains near-optimal on new models and longer runs. Our \emph{evaluation on new models} uses \val{40}{long.runs} runs of \val{160}{long.rounds} rounds on two additional models, with its primary comparison and total budgets fixed before the runs were generated. There, the 4\% rule at 262{,}144 calls yields \val{10}{long.more_pct}\% more correct answers than the full-run baseline (95\% CI \ci{7}{12}{long.more_pct}), and the elasticity explains the exceptions (\cref{sec:results}). If longer prompts make calls more expensive, improvement pays only while accuracy grows faster than the price of a call, and the 4\% rule loses its lead over the no-improvement baseline (\cref{app:tokens}). Below, we formalize the setup (\cref{sec:worth}), test progress against the total budget (\cref{sec:facts}), derive the theory (\cref{sec:theory}), state the rule (\cref{sec:rule}) and evaluate it on the four test sets and the long runs (\cref{sec:results}).

\section{Setup: improvement and deployment}
\label{sec:worth}

A self-improvement \emph{loop} starts from an initial version $v_0$ of a system, such as a prompt or agent code. In each round, it proposes \emph{candidates} (rewrites of the system) and evaluates them on a \emph{selection set} of $L$ labelled questions, which gives each candidate a \emph{selection score}. It accepts one candidate if that candidate meets the loop's \emph{acceptance criterion}. A \emph{check} is one attempt of the \emph{task model} (the model that answers) at one question that the loop uses to choose its versions. A check counts as one model call for agents as well. We leave out the calls that draft candidates; counting them on the public test runs (below) changes little (\cref{app:editor}). After round $t$, the loop has spent $C_t$ checks and holds a version with held-out accuracy $q_t$ on new questions. For example, a loop that scores the initial version and then $k$ candidates per round, each on all $L$ questions, has spent $C_t=L+kLt$ checks after round $t$.

Self-improvement and the deployment that follows share one fixed \emph{total budget} of $B$ model calls. Stopping after round $t$ leaves $B-C_t$ calls for deployment, in which the version held answers new questions at accuracy $q_t$. The number of correct answers is
\begin{equation}
\label{eq:worth}
V_t=(B-C_t)\,q_t
\end{equation}
or zero if the checks use up $B$. We report it per 1{,}000 calls, as $1000\,V_t/B$. This objective follows the fixed-horizon view of clinical trials and A/B tests \citep{colton1963model,feit2019test}, applied here to self-improvement loops. Model calls are a common unit of compute for self-improvement loops, which set their improvement limit at a fixed number of calls or rollouts \citep{zelikman2024stop,agrawal2026gepa}. Counting calls also reflects prefix caching: serving engines process the instructions shared by a version's questions only once \citep{kwon2023vllm}. \Cref{app:tokens} instead prices each call by its prompt tokens; there, the 4\% rule loses its lead over the no-improvement baseline. The \emph{no-improvement baseline} never improves and earns $B\,q_0$. The \emph{full-run baseline} runs to the last logged round. Finally, $C_t/B$ is the \emph{improvement share}.

\begin{figure*}[t]
\centering
\includegraphics[width=\textwidth]{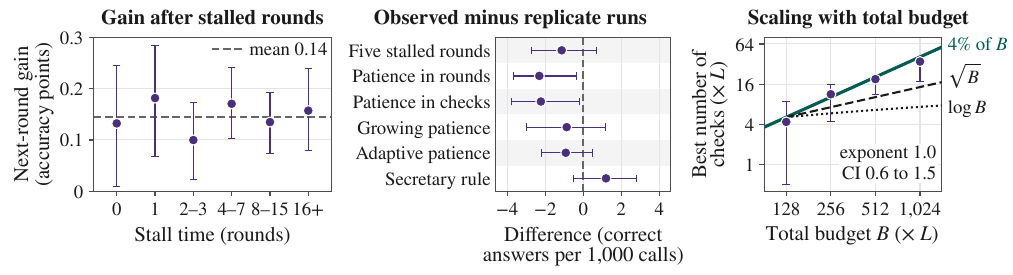}
\caption{\textbf{Progress and total budget.} \emph{Left:} accuracy gain in the next round against the stall time (rounds since the last accepted candidate), comparing rounds with the same round number and selection-set size $L$. Stalled runs gain no less. \emph{Middle:} each of six rules that wait for improvements picks a stopping round on one observed run. Shown are the correct answers on that run minus those on its unseen replicate runs (same configuration, other seeds) stopped at the same round. \emph{Right:} best number of checks against the total budget, both in multiples of $L$, beside square-root (A/B tests) and logarithmic (bandits) scaling, which start at the 4\% line at $128L$. The exponent is that of the best power of $B$, and the upper limit of the last point equals its estimate. Public runs, 95\% intervals (\cref{app:growth}).}
\label{fig:facts}
\end{figure*}


\textbf{Logged runs and replay.} A \emph{run} is one logged execution of a loop. Stopping a run early only cuts its log short, so we can \emph{replay} different stopping rules on the same logged runs. We use five sets of real runs (823 runs in total), organized into three experimental roles:

\emph{Design runs (\val{317}{design.runs}):} We use 650 \emph{public runs} of \citet{hu2026winners}. Each starts from a one-sentence prompt for TREC (50 classes) \citep{li2002learning}, Banking77 \citep{casanueva2020banking} or GSM8K \citep{cobbe2021gsm8k} and improves it, with a Qwen task model of 1.5B to 7B parameters \citep{qwen2024qwen25,qwen2026qwen35} and one of \val{seven}{public.rules} acceptance criteria. A hash of the run names splits them into \val{317}{design.runs} \emph{design runs}, used to set the 4\% rule and tune the competing rules, and \val{333}{public.runs} \emph{public test runs}. 

\emph{Test runs (\val{466}{all.runs}):} Four test sets 
span \val{15{,}545}{all.rounds} rounds and 
\val{2.6}{all.checks_m} million checks: the 
\val{333}{public.runs} public test runs; 
\val{32}{gpu.runs} prompt-improvement runs that we generated 
with greedy acceptance, accepting any higher-scoring 
candidate (\emph{our greedy runs}); \val{37}{gepa.runs} 
\emph{GEPA} runs of reflective prompt evolution 
\citep{agrawal2026gepa} from the same release as the public 
runs; and \val{64}{hyper.runs} \emph{HyperAgents} runs of 
code agents that rewrite themselves 
\citep{zhang2026hyperagents}, on grading olympiad proofs \citep{luong2025robust} 
and reviewing papers \citep{zhao2026apres}. \Cref{app:data} describes how we 
reconstruct the runs and measure accuracy for 
each set of runs.

\emph{New-model long runs (\val{40}{long.runs}):} To evaluate 
the finished rule on new models and longer runs, we 
generated \val{40}{long.runs} \emph{long runs} of 
\val{160}{long.rounds} rounds each, using \ministral{} 
\citep{liu2026ministral} and \smollm{} \citep{allal2025smollm2} 
on TREC and MMLU-Pro \citep{wang2024mmlupro}.

\textbf{Evaluation protocol.} Main averages cover total budgets of 32{,}768, 65{,}536, 131{,}072 and 262{,}144 calls and weight the four test sets equally. Long runs are reported separately. 
A rule's \emph{loss} is its shortfall in correct answers, in per cent. Unless stated otherwise, the comparator is the \emph{hindsight-optimal share}: the one share that, applied to all runs, gives the most correct answers on average at the same total budget. Intervals are 95\% bootstrap intervals over groups of runs that share a selection set. 

Before any test run was evaluated, we fixed the four main total budgets, the design--test split and an initial rule that observes the run. Initial analyses of the test runs motivated the constant-share rule, but the choice of \textit{the 4\% share} was based on design runs alone. To evaluate the finished rule on new models, we fixed its primary comparison and total budgets before generating the long runs. The elasticity-based share (\cref{sec:rule}) was evaluated last. \Cref{app:data} records the full order of analysis.
\section{What decides when to stop}
\label{sec:facts}

Does a run reveal when it is finished, or does the total budget decide? In our logged runs, stalled rounds are a worse stopping signal than the total budget.

\textbf{A stalled run is not a finished run.} Consider two runs at round ten. One has just accepted a candidate; the other has stalled for eight rounds. A stall-based rule stops only the second, assuming that a stalled run has little left to gain. We test this on all \val{650}{prompt.runs} public runs (design and public test runs, \val{12{,}120}{watch.prompt.rounds} rounds), comparing rounds with the same round number and selection-set size $L$. A round adds \val{0.14}{watch.prompt.mean} points of held-out accuracy on average, and this gain hardly depends on the \emph{stall time} (rounds since the last accepted candidate): doubling it changes the gain by \val{0.00}{watch.prompt.slope} points (CI \ci{$-$0.02}{0.02}{watch.prompt.slope}). Rounds right after an accepted candidate add \val{0.13}{watch.prompt.first} points, and rounds after sixteen or more stalled rounds add \val{0.16}{watch.prompt.last} (\cref{fig:facts}, left). The gain is as flat for HyperAgents (\val{0.01}{watch.hyper.slope}, CI \ci{$-$0.02}{0.04}{watch.hyper.slope}) and the long runs (\val{0.00}{long.quiet.slope}, CI \ci{$-$0.01}{0.02}{long.quiet.slope}; \cref{app:pattern}). This matches \citet{zheng2026stalls}, who find that at a fixed score the time since the last improvement does not change the expected gain.

\textbf{Waiting for improvements adds no run-specific signal.} By observing a run, a stopping rule can learn how runs of its configuration behave in general and how this particular run is going. \emph{Replicate runs} (same configuration, different seeds) share only the first. So we pick a stopping round on an observed run and apply it both to that run and to its replicate runs: if observing helps, the observed run gives more correct answers. Stopping after five stalled rounds gives \val{412.2}{twins.patience5.own} correct answers per 1{,}000 calls on observed runs and \val{413.4}{twins.patience5.twin} on replicate runs, a difference of \val{$-$1.1}{twins.patience5.gain} (CI \ci{$-$2.7}{0.7}{twins.patience5.gain}). None of the \val{six}{twins.pattern.count} rules that wait for improvements gains from observing, either on public runs (differences \val{$-$2.3}{twins.pattern.min} to \val{1.2}{twins.pattern.max}; \cref{fig:facts}, middle) or on the other three test sets. On long runs they gain \val{0.5}{long.twins.wait} on average (CI \ci{$-$1.3}{2.7}{long.twins.wait}), and one of them gains \val{3.4}{long.twins.one_growing.gain} (CI \ci{0.8}{6.5}{long.twins.one_growing.gain}). Rules that read the score values gain up to \val{7.2}{twins.score.max} on public runs, but still trail the 4\% rule (\cref{app:twins}).

\textbf{The total budget decides.} Across the \val{650}{prompt.runs} public runs, we vary the total budget $B$ in multiples of $L$, from $128\,L$ to $1{,}024\,L$. This eightfold increase calls for \val{8}{scale.prompt.growth} times as many checks (\cref{fig:facts}, right), so the best share stays between \val{3.4}{scale.prompt.min}\% and \val{4.4}{scale.prompt.max}\%. The best number of checks grows as a power of the total budget, and on the public runs this \emph{growth exponent} is \val{1.0}{scale.prompt.exponent} (CI \ci{0.6}{1.5}{scale.prompt.exponent}). This rules out both a fixed number of checks (exponent 0) and the square-root scaling of A/B tests (exponent $\frac12$). Averaged across the four test sets at fixed total budgets, the exponent is \val{0.75}{raw.average} (CI \ci{0.37}{1.00}{raw.average}; \cref{app:growth}), so eight times the total budget calls for \val{4.8}{look.measured.times} times as many checks. This interval includes $\frac12$, and the best share falls only slowly.

\begin{figure}[t]
\centering
\includegraphics[width=\columnwidth]{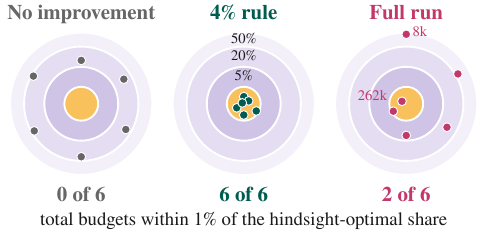}
\caption{\textbf{One share stays close to the best at all six total budgets.} Dots mark total budgets clockwise from 8{,}192 (8k) to 262{,}144 calls (262k); radial distance is loss against the hindsight-optimal share averaged over the four test sets (log scale; rings at 1, 5, 20 and 50\%). None of the \val{16}{count.others} baselines and competing rules in \cref{tab:rules} stays within 1\% at more than three total budgets.}
\label{fig:share}
\end{figure}

\textbf{One share serves all six total budgets.} At every total budget from 8{,}192 to 262{,}144 calls (\cref{fig:share}), the 4\% rule loses at most \val{0.8}{rule.share4.worst}\% of correct answers against the hindsight-optimal share. Each baseline fails at one end. The no-improvement baseline loses \val{17.6}{rule.never.loss.262k}\% at the largest total budget, and the full-run baseline loses \val{45.0}{rule.full.loss.8k}\% at the smallest. The full-run baseline looks close at 262{,}144 calls only because most logged runs end before they spend 4\% of that total budget; on the long runs, the 4\% rule leads it by \val{10}{long.more_pct}\% (\cref{sec:results}). A fixed number of checks also fails when the total budget changes: the number tuned on design runs loses up to \val{20.0}{rule.one_tuned_amount.worst}\%, and even the best number in hindsight loses up to \val{2.5}{number.worst}\%.

\section{What sets the best share}
\label{sec:theory}

Five results explain the findings of \cref{sec:facts}; all proofs are in \cref{app:proofs}. They show why observing a run fails, how little even an oracle rule gains, what sets the best share, how this share scales with the total budget, and why one constant share has the best worst-case guarantee. Let $q(n)$ be the average held-out accuracy after $n$ checks. Stopping after $n$ checks leaves $B-n$ calls for deployment, so $V(n)=(B-n)\,q(n)$ is the average number of correct answers. The \emph{elasticity} is the percentage gain in accuracy from 1\% more checks. It is defined as $\varepsilon(n)=n\,q'(n)/q(n)$, where $n$ is treated as continuous and $q'$ is the derivative of $q$.

\textbf{Why observing improvements does not help.} The loop tests a sequence of versions, starting with the initial one. Each version has a selection score, which the loop sees, and a held-out accuracy, which it does not. The loop keeps the version with the highest score so far. Versions arrive in \emph{random order} if no two scores tie and the (score, accuracy) pairs of all versions, the initial one included, are exchangeable, so that every order is equally likely. A replicate run is a second run, independent of the first, whose versions follow the same distribution.

\begin{theorem}[Observing improvements adds nothing]
\label{thm:watch}
Suppose versions arrive in random order and the cost of every candidate is fixed in advance. Take any stopping rule, deterministic or randomized, that sees only the relative order of the scores so far, not their values. Then, on average:
\begin{enumerate}[label=(\alph*),leftmargin=1.7em,itemsep=1pt,topsep=2pt]
\item The rule gives exactly as many correct answers as a replicate run stopped after the same number of candidates.
\item The rule never beats the best fixed number of candidates.
\end{enumerate}
\end{theorem}

Rules that count stalled rounds, such as patience rules, see only the relative order of the scores. So does the classical secretary rule, which stops at the first accepted candidate after a fixed fraction of the improvement limit. In the secretary problem, a rejected candidate is lost for good \citep{gkatzelis2026signal}, but a loop can still deploy the version held. Because the loop keeps its best version, the accuracy of that version depends on which versions were tested, not on the order in which they arrived. So the order, which is all that such a rule sees, says nothing about that accuracy. Real loops depart from random order by construction: the initial version is fixed, a candidate with an equal score is rejected, and candidates build on the version held. In principle, these departures can give a rule an edge (\cref{app:proofs}), but in the data the edge is tiny or absent (\cref{sec:facts}). \Cref{prop:patience} shows that, without random order, five stalled rounds and the other patience rules of \cref{app:rules} still gain nothing from observing if all runs of a configuration share the same chances of acceptance and if accepted candidates become rarer and bring smaller gains in a regular way. \Cref{prop:log} extends the analysis to any acceptance criterion and to rules that read the full log. If the log does not predict the next gain, a rule can gain from observing only by stopping early when the version held is better than usual. The proposition gives this gain exactly and, under further conditions, bounds it.

\textbf{Even an oracle rule adds little.} What if a rule looks beyond the timing of accepted candidates and reads exact accuracies, stopping as soon as it finds an unusually strong version? The next theorem bounds what even such an \emph{oracle rule} gains. It compares the rule with stopping after a \emph{fixed number} of candidates, which is set before the run starts. Let $V^*$ be the expected number of correct answers of the best fixed number, and let $x$ be the share of all calls that the loop spends if it tests one candidate more than this number.

\begin{theorem}[An oracle rule adds little]
\label{thm:perfect}
Let an oracle rule know the distribution of the loop's runs and see every accuracy.
\begin{enumerate}[label=(\alph*),leftmargin=1.7em,itemsep=1pt,topsep=2pt]
\item Let all runs start from the same accuracy, and let the cost of each candidate be fixed in advance; costs may differ. Let returns diminish: whatever a run has shown, its next candidate raises the accuracy held, $Q$, by $g(Q)$ per check on average, and raises it above any level $z>Q$ by at most $g(z)$ per check on average, where $g$ does not rise and is convex. If $x<1$, an oracle rule gives on average at most
\[
\frac12\Bigl(1+\frac1{(1-x)^2}\Bigr)\,V^*
\]
correct answers. The same bound holds if instead the loop holds the best of its versions, every candidate costs the same number of checks, and the accuracies of all versions, the initial one included, are independent draws from one distribution on $[0,1]$.
\item Let the loop be as in the last sentence of (a), and let the distribution be in the domain of attraction of an extreme-value law with index $\gamma$. Let $\varepsilon$ be the elasticity at the best fixed number, with the mean accuracy extended to real numbers of candidates (\cref{app:proofs}). Then $\gamma\le0$. As $B\to\infty$, the best oracle rule gives $V^*\,(1+\kappa_\gamma\,\varepsilon+o(\varepsilon))$ correct answers on average, and the best stop of every single run in hindsight gives $V^*\,(1+\eta_\gamma\,\varepsilon+o(\varepsilon))$. With $t_\gamma=\Gamma(2-\gamma)^{1/(1-\gamma)}$,
\[
\kappa_\gamma=\frac{1-\gamma}{-\gamma}\Bigl(1-\frac1{t_\gamma}\Bigr),\quad
\eta_\gamma=\frac{1-\gamma}{-\gamma}\Bigl(1-\frac{\Gamma\bigl(\frac{1-2\gamma}{1-\gamma}\bigr)}{t_\gamma}\Bigr)
\]
for $\gamma<0$. The limits for $\gamma=0$ are $\kappa_0=1-\gamma_E$ and $\eta_0=1$, where $\gamma_E=0.577\ldots$ is Euler's constant.
\end{enumerate}
\end{theorem}

For small shares $x$, the factor in part (a) is close to $1+x$, so at a 4\% share even an oracle rule adds at most \val{4.3}{see.4}\%. The conditions of part (a) are sufficient, not necessary, and our runs do not confirm them. They allow candidates that build on the version held, but they exclude loops that accept worse versions and loops whose gains speed up. For independent draws, part (b) sharpens the bound at large total budgets. The index $\gamma$ describes the upper tail: if a candidate falls within $\delta$ of the largest possible accuracy with probability of order $\delta^b$, then $\gamma=-1/b$. To leading order, at an elasticity of 5\% and $\gamma\in[-1,0]$, an oracle rule gains only \val{2.1}{theory.watching.at5.low}\% to \val{2.9}{theory.watching.at5.high}\%, and the best stop in hindsight \val{3.7}{theory.hindsight.at5.low}\% to \val{5.0}{theory.hindsight.at5.high}\%.

\textbf{What sets the best share.} Since observing gains so little, the choice that matters is how many checks to allocate in advance. \Cref{thm:share} shows that one dimensionless quantity determines this number: the elasticity $\varepsilon$.

\begin{theorem}[The elasticity sets the share]
\label{thm:share}
Let $q:[0,B_{\max}]\to(0,1]$ be concave with a continuous derivative, and let all total budgets be at most $B_{\max}$.
\begin{enumerate}[label=(\alph*),leftmargin=1.7em,itemsep=1pt,topsep=2pt]
\item $V$ has exactly one maximizer $n^*$ on $[0,B]$. If $B\,q'(0)\le q(0)$, it is $0$. Otherwise
\[
\frac{n^*}{B}=\frac{\varepsilon(n^*)}{1+\varepsilon(n^*)} .
\]
\item Let $0<x_1\le x_2<1$. The best share lies in $[x_1,x_2]$ at all total budgets from $B_1$ to $B_2$ if and only if
\begin{align*}
\varepsilon(n)&\ge\frac{x_1}{1-x_1}\quad\text{for all $n$ from $x_1B_1$ to $x_1B_2$,}\\
\varepsilon(n)&\le\frac{x_2}{1-x_2}\quad\text{for all $n$ from $x_2B_1$ to $x_2B_2$.}
\end{align*}
In particular, it is one number $x$ if and only if the elasticity is constant, $\varepsilon(n)=x/(1-x)$, for all $n$ from $xB_1$ to $xB_2$.
\item If the elasticity has one value $\varepsilon$ at all amounts between $n^*=x^*B$ and $xB$, then
\begin{gather*}
V(xB)=V(n^*)\,\exp\bigl\{-(1+\varepsilon)\,D(x^*\Vert x)\bigr\},\\
D(a\Vert b)=a\ln\tfrac ab+(1-a)\ln\tfrac{1-a}{1-b},\quad 0\ln0=0 .
\end{gather*}
\end{enumerate}
\end{theorem}

\begin{figure*}[t]
\centering
\includegraphics[width=\textwidth]{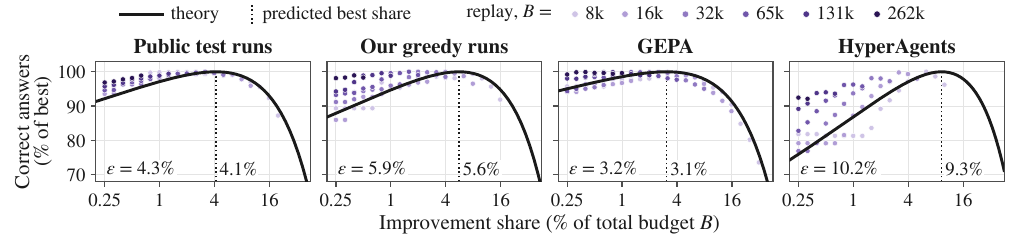}
\caption{\textbf{The elasticity predicts the curve.} The line is \cref{thm:share}c evaluated from a single number per set of runs, the elasticity measured in its logs, with no parameters fitted to the replay; the dotted line marks its best share, $\varepsilon/(1+\varepsilon)$. Dots show the replay at every third share, across six total budgets from 8{,}192 calls (light) to 262{,}144 (dark), as far as three quarters of the logs reach.}
\label{fig:theory}
\end{figure*}

Part (a) converts a property of the loop, its elasticity, into the best share of the total budget, echoing elasticity rules for advertising \citep{dorfman1954optimal} and training-versus-inference compute \citep{erdil2024optimally}. Under constant elasticity, part (c) predicts the entire tradeoff curve from that single number. Across \val{850}{curve.points} combinations of share and total budget in \cref{fig:theory}, this zero-fit prediction tracks the replay within \val{2.4}{curve.all.distance} points on average (\val{1.8}{curve.prompt.distance} for prompt improvement and \val{5.0}{curve.hyper.distance} for HyperAgents). Across \val{17}{fit.many.kinds} task--model pairs (\cref{fig:kinds}), measured elasticities span \val{$-$2.9}{fit.kind.gpu.banking77.qwen2_5-1_5b.elasticity}\% to \val{24.2}{fit.kind.gpu.trec.qwen2_5-1_5b.elasticity}\% and order the best shares in the replay with rank correlation \val{0.91}{fit.many.rank} (CI \ci{0.81}{0.95}{fit.many.rank}), correctly recommending no improvement when accuracy does not rise. Part (a) needs the elasticity at the best stop, but we measure it over whole runs. Because early rounds gain slightly more than later ones, the best shares in the replay sit slightly below the constant-elasticity prediction. Still, the predicted share loses only \val{0.9}{fit.many.loss}\% on average (at most \val{4.4}{fit.many.loss.max}\%) against each pair's best share, versus \val{3.9}{fit.many.loss4}\% on average (up to \val{18.8}{fit.many.loss4.max}\%) for the 4\% rule. Part (c) also shows why the best share is forgiving: small share errors incur only second-order loss \citep{tull1986leveraged}. At the public-run elasticity, halving or doubling the best share loses only \val{0.85}{flat.half}\% or \val{1.41}{flat.double}\%.

\textbf{How the best number of checks grows with the total budget.} By part (b), a fixed share is exact only when elasticity is constant; whenever gains decay faster, the best share must eventually shrink. \Cref{thm:growth} gives the rate.

\begin{theorem}[Growth rate]
\label{thm:growth}
Let $q:[0,\infty)\to(0,1]$ be concave with a continuous derivative $q'>0$.
\begin{enumerate}[label=(\alph*),leftmargin=1.7em,itemsep=1pt,topsep=2pt]
\item Let $n^*>0$, let $q$ be twice differentiable at $n^*$, and let $\beta=-n^*q''(n^*)/q'(n^*)$ be the exponent with which the gain per check falls there. Then, with $\varepsilon=\varepsilon(n^*)$,
\[
\frac{d\ln n^*}{d\ln B}=\frac{1+\varepsilon}{\beta+2\varepsilon} .
\]
\item If $\ln q'(n)/\ln n\to-\beta$ as $n\to\infty$, then $\beta\in[1,\infty]$, and $\ln n^*/\ln B\to1/\beta$ as $B\to\infty$.
\item The best share $n^*/B$ tends to zero as $B\to\infty$. Let $0<x<1$. At every total budget with $n^*\le xB$, the share $x$ gives $V(xB)>(1-x)\,V(n^*)$, and $V(xB)/V(n^*)\to1-x$ as $B\to\infty$.
\end{enumerate}
\end{theorem}

The best share stays constant when $\beta=1-\varepsilon$ and declines whenever $\beta$ is larger. Because accuracy is bounded by 1, every loop's best share eventually approaches zero, with $n^*/B=B^{1/\beta-1+o(1)}$ under the condition of part (b). In a two-arm A/B test, $\beta=2$, which gives the familiar square-root law \citep{feit2019test}. A self-improvement loop instead behaves like an infinitely-many-armed bandit \citep{berry1997bandit,wang2008algorithms}, with $\beta=1-\gamma$ under independent draws (\cref{cor:draws}). Plugging the decay of gains within runs into part (a) predicts growth exponents from \val{0.55}{look.growth.gepa} (GEPA) to \val{0.88}{look.growth.hyper} (HyperAgents), averaging \val{0.75}{look.growth.average} (CI \ci{0.66}{1.00}{look.growth.average}), consistent with the replay exponent of \val{0.75}{raw.average}. For eight times the total budget, the theorem predicts \val{4.7}{look.predicted.times} times as many checks (CI \ci{4.0}{7.9}{look.predicted.times}) against \val{4.8}{look.measured.times} measured in the replay (CI \ci{2.2}{8.0}{look.measured.times}; \cref{app:growth}). If the growth exponent stays at its estimated average of \val{0.75}{look.growth.average}, the best share halves only when the total budget grows 16-fold. Once the best share is below 4\%, part (c) shows that a share of 4\% still loses less than 4\% of the correct answers, as long as accuracy keeps rising.

\textbf{Why one constant share wins under uncertainty.} In practice, a user rarely knows a new loop's exact elasticity, and elasticity itself declines inside a run (for public runs, from \val{5.3}{depth.prompt.1.elasticity}\% in round 1 to \val{2.2}{depth.prompt.13.elasticity}\% past round twelve; \cref{app:growth}). When only a range of elasticities is known, \cref{thm:minimax} shows that a single constant share has the best worst-case guarantee among all rules that see only their own run. A rule \emph{guarantees} a fraction on a set of loops if on each of them it gives on average at least this fraction of $\sup_nV(n)$ correct answers.

\begin{theorem}[A constant share has the best guarantee]
\label{thm:minimax}
Let $0\le\varepsilon_1<\varepsilon_2\le1$ and $n_1=\varepsilon_1(1+\varepsilon_1)^{-1-1/\varepsilon_1}B$, with $n_1=0$ if $\varepsilon_1=0$. Let $\mathcal Q$ be the set of all nondecreasing functions $q:(0,B]\to(0,\infty)$ whose elasticity stays between $\varepsilon_1$ and $\varepsilon_2$ from $n_1$ on, that is, $(m/n)^{\varepsilon_1}\le q(m)/q(n)\le(m/n)^{\varepsilon_2}$ for $n_1\le n\le m\le B$. If the elasticity is always $\varepsilon$, a share $x$ gives the fraction $\varphi_\varepsilon(x)=(1-x)\,x^\varepsilon(1+\varepsilon)^{1+\varepsilon}\varepsilon^{-\varepsilon}$ of the best number of correct answers (\cref{thm:share}c, with $0^0=1$). Let $x_0$ be the geometric mean of the best shares $\varepsilon/(1+\varepsilon)$, taken over a uniformly distributed $\varepsilon\in[\varepsilon_1,\varepsilon_2]$, and $G=\varphi_{\varepsilon_1}(x_0)=\varphi_{\varepsilon_2}(x_0)$.
\begin{enumerate}[label=(\alph*),leftmargin=1.7em,itemsep=1pt,topsep=2pt]
\item For every $q\in\mathcal Q$ and every share $x\in(0,1)$ with $x\ge n_1/B$, $V(xB)\ge\min\{\varphi_{\varepsilon_1}(x),\varphi_{\varepsilon_2}(x)\}\,\sup_nV(n)$. This guarantee is largest at $x_0$, where it is $G\ge1-x_0$.
\item Let a rule see only its own run so far and know only $B$ and the range. Then it guarantees no more than $G$ on loops whose average accuracy is in $\mathcal Q$. This holds even if it sees the exact accuracy at every step and draws at random, and even if every $q$ is concave and accuracy never falls within a run.
\end{enumerate}
\end{theorem}

By parts (a) and (b), the share $x_0$ is exactly minimax optimal. Until a run breaks through, a loop that is almost finished looks the same as one in which some runs still break through, so even exact accuracies do not tell a rule in time whether waiting will pay. On a given loop, such a rule can still gain on average (\cref{thm:perfect}). If a loop stops only after whole rounds, the guarantee falls by at most about the share of calls that one round costs (\cref{app:proofs}). A deterministic rule that sees the average curve $q$ itself guarantees no more than $G$ either, if $q$ may become steeper (\cref{app:proofs}).

The minimax share depends on the range. Across our four test sets, elasticity spans \val{2.2}{minimax.all.low}\% (late rounds of public runs) to \val{10.2}{minimax.all.high}\% (HyperAgents). There the minimax share is \val{5.4}{minimax.all.share}\%, with worst-case loss under \val{1.4}{minimax.all.loss_up}\%. By part (a), a 4\% share loses under \val{3}{minimax.all.four_loss_up}\% there, and under \val{0.6}{minimax.depth.four_loss_up}\% within public runs. From 0 to \val{10.2}{minimax.all.high}\%, the minimax share is \val{3.6}{price.all.share}\%, and a 4\% share loses at most 4\%. Averaged over whole runs, the elasticities of task--model pairs whose accuracy does not fall lie between 0 and \val{24.2}{fit.kind.gpu.trec.qwen2_5-1_5b.elasticity}\%. For loops whose elasticity stays in this range, the minimax share is \val{7.9}{pair.guarantee}\%, and a 4\% share can lose up to \val{18.7}{minimax.pairs.four_loss}\%. The theory thus supports one constant share, but not the exact value of 4\%, which we set on the design runs.

\section{The constant-share rule}
\label{sec:rule}

\Cref{sec:theory} reduces the question of when to stop during a run to one simple default. When nothing is known about a loop, stop improving after the first round $t$ with
\begin{equation}
\label{eq:rule}
C_t\;\ge\;0.04\,B
\end{equation}
and spend the rest of the total budget $B$ on deployment with the version held. A round is never cut short. We set 4\% on the design runs alone, where it is the best of eleven improvement shares from 0.5\% to 20\% (\cref{tab:shares}). The rule reads no selection scores, so it fits any loop that counts its calls. We call it the \emph{4\% rule}.

The total budget $B$ counts the checks and every deployment call that reuses the result, summed across jobs if several share it. A rough estimate of $B$ is enough. On the test runs, every share from \val{1.0}{avg.within.low}\% to \val{7.1}{avg.within.high}\% loses at most 1\% against the hindsight-optimal share. If $B$ is off by a factor of two, the realized share is 2\% or 8\%, which gives \val{445.3}{share.2} or \val{440.6}{share.8} correct answers per 1{,}000 calls, against \val{444.3}{share.4} at 4\%. With all calls priced alike, the downside is bounded too. A loop that finds nothing loses only the share it spent. By \cref{cor:price}, so does a loop stopped early, unless its elasticity after the stop exceeds \val{11.4}{price.elasticity}\%.

\textbf{When the elasticity is known.} If finished runs of the same task--model pair are available, \cref{thm:share} replaces 4\% in \cref{eq:rule} with the \emph{elasticity-based share} $\varepsilon/(1+\varepsilon)$, which has no free parameter, or with zero if accuracy does not grow. This gives a direct out-of-sample test of the share that \cref{thm:share} predicts. In practice, though, a finished run already leaves a version that can be reused (\cref{app:fitted}).

\section{Experiments}
\label{sec:results}

\begin{table}[t]
\centering\small
\caption{\textbf{The 4\% rule beats both baselines on the four test sets and the long runs.} Correct answers per 1{,}000 calls of the total budget, $1000\,V_t/B$ (\cref{eq:worth}), for the no-improvement baseline, the full-run baseline and the 4\% rule, averaged over the four main total budgets (and at 262{,}144 calls for the long runs). Last column: 95\% intervals.}
\label{tab:sets}
\setlength{\tabcolsep}{3pt}
\begin{tabular}{@{}l r ccc@{\hspace{9.5pt}}l@{}}
\toprule
 &  & No & Full &  & \multicolumn{1}{c}{Lead over} \\
Set of runs & Runs & improv. & run & 4\% & \multicolumn{1}{c}{full run} \\
\midrule
Public test & 333 & 369.7 & 405.3 & \textbf{428.4} & \ld{$+$23.1}{[17.0, 30.3]} \\
Our greedy & 32 & 260.8 & 322.2 & \textbf{327.1} & \ld{$+$4.9}{[$-$0.4, 9.5]} \\
GEPA & 37 & 614.0 & 650.7 & \textbf{664.3} & \ld{$+$13.7}{[11.6, 15.6]} \\
HyperAgents & 64 & 260.0 & 343.0 & \textbf{357.4} & \ld{$+$14.4}{[4.8, 24.9]} \\
\midrule
Long & 40 & 280.3 & 287.8 & \textbf{316.2} & \ld{$+$28.4}{[21.5, 34.6]} \\
\bottomrule
\end{tabular}

\end{table}

\begin{table*}[t]
\centering\small
\caption{\textbf{The 4\% rule against the two baselines and 14 competing rules.} \emph{Average}: correct answers per 1{,}000 calls, averaged over the four test sets with equal weight (\val{466}{all.runs} runs in total) and over total budgets of 32{,}768, 65{,}536, 131{,}072 and 262{,}144 calls. \emph{Our lead}: the average of the 4\% rule minus the average of the rule in that row, with its 95\% interval. \emph{Loss}: how many correct answers a rule loses against the hindsight-optimal share, in per cent. \emph{Worst} is its largest loss at any total budget from 8{,}192 to 262{,}144 calls, and \emph{Per pair} is its mean loss over task--model pairs, each against the best share of that pair. Each rule has one setting for all total budgets, tuned on the design runs where needed. \emph{Tuned per $B$}: results when the setting is tuned separately for each total budget (\cref{app:rules}). Bold marks our rule.}
\label{tab:rules}
\setlength{\tabcolsep}{2.8pt}
\begin{tabular}{@{}l@{\hspace{5pt}}l c l c c c c@{}}
\toprule
& & \multicolumn{2}{c}{Correct answers} & \multicolumn{2}{c}{Loss (\%)} & \multicolumn{2}{c}{Tuned per $B$} \\
\cmidrule(lr){3-4}\cmidrule(lr){5-6}\cmidrule(l){7-8}
Rule & After & Average & \multicolumn{1}{c}{Our lead, 95\% CI} & Worst & Per pair & Average & Worst \\
\midrule
No improvement &  & 376.1 & \ld{$+$68.2}{[45.2, 90.5]} & 17.6 & 19.7 &  &  \\
Full run &  & 430.3 & \ld{$+$14.0}{[10.8, 17.4]} & 45.0 & 16.5 &  &  \\
\addlinespace[3pt]
\multicolumn{8}{@{}l}{\emph{Ignores the total budget}} \\
Five stalled rounds &  & 427.4 & \ld{$+$16.9}{[8.9, 26.2]} & 16.2 & 8.2 &  &  \\
Top three scores the same for five rounds & \citet{zhang2025aflow} & 429.6 & \ld{$+$14.7}{[8.7, 22.2]} & 24.2 & 7.9 &  &  \\
Adaptive patience & \citet{autogluon2022software} & 427.0 & \ld{$+$17.3}{[10.2, 25.8]} & 27.5 & 8.0 &  &  \\
Sequential test on the gain & \citet{yin2026enough} & 438.1 & \ld{$+$6.2}{[2.7, 10.2]} & 17.1 & 6.2 &  &  \\
Secretary rule & \citet{bruss2000sum} & 437.9 & \ld{$+$6.4}{[2.9, 10.2]} & 30.2 & 11.8 &  &  \\
Number of rounds & \citet{hu2025adas} & 427.3 & \ld{$+$17.0}{[8.3, 27.0]} & 10.4 & 8.0 & 431.0 & 4.5 \\
Number of checks & \citet{agrawal2026gepa} & 442.1 & \ld{$+$2.2}{[0.5, 3.9]} & 20.0 & 5.4 & 444.8 & 0.6 \\
Patience in rounds & \citet{goodfellow2016deep} & 426.2 & \ld{$+$18.1}{[9.0, 28.4]} & 9.9 & 8.3 & 430.4 & 6.1 \\
Patience in checks &  & 439.5 & \ld{$+$4.8}{[2.0, 7.8]} & 17.1 & 6.1 & 443.3 & 2.7 \\
Growing patience & \citet{bengio2012practical} & 422.1 & \ld{$+$22.1}{[11.7, 33.4]} & 6.6 & 8.6 & 432.3 & 4.8 \\
Score threshold & \citet{hammar2026optimal} & 420.7 & \ld{$+$23.6}{[11.9, 35.4]} & 7.3 & 9.9 & 434.6 & 5.1 \\
\addlinespace[3pt]
\multicolumn{8}{@{}l}{\emph{Uses the total budget and the run's progress}} \\
First repaid improvement & \citet{fekry2020tune} & 426.6 & \ld{$+$17.7}{[10.1, 25.2]} & 17.0 & 10.0 &  &  \\
Average pace & \citet{charnov1976optimal} & 439.0 & \ld{$+$5.3}{[3.2, 7.3]} & 6.3 & 5.5 &  &  \\
Learning curve & \citet{li2026evolutionary} & 431.5 & \ld{$+$12.7}{[4.2, 22.4]} & 5.9 & 6.4 & 433.9 & 3.8 \\
\addlinespace[3pt]
\multicolumn{8}{@{}l}{\emph{Uses only the total budget}} \\
\rowcolor{mist}\textbf{4\% rule} & this paper & \textbf{444.3} &  & \textbf{0.8} & \textbf{3.9} &  &  \\
\midrule
Best stop in hindsight & & 471.2 & & & & & \\
\bottomrule
\end{tabular}

\end{table*}

We test whether the 4\% rule, without observing scores, beats the two baselines and 14 competing rules, whether it holds in the evaluation on new models with longer runs, and whether elasticity predicts the exceptions.

\textbf{Beating today's standard practice.} On the four test sets and the long runs, the 4\% rule beats both the no-improvement and the full-run baseline (\cref{tab:sets}). Only for the small set of our greedy runs does the interval of the lead over the full-run baseline include zero. Across the four test sets (\cref{tab:rules}) and with all calls priced alike, the 4\% rule leads the no-improvement baseline by \val{68.2}{rule.never.lead} per 1{,}000 calls, or \val{18}{rule.never.lead_pct}\% (CI \ci{45.2}{90.5}{rule.never.lead}), and the full-run baseline by \val{14.0}{rule.full.lead} or \val{3}{rule.full.lead_pct}\% (CI \ci{10.8}{17.4}{rule.full.lead}). It also leads the common rule of stopping after five stalled rounds by \val{16.9}{rule.patience5.lead} or \val{4}{rule.patience5.lead_pct}\% (CI \ci{8.9}{26.2}{rule.patience5.lead}), mostly because of HyperAgents (\cref{tab:leads}). The lead over the full-run baseline peaks when calls are scarce (\val{40.5}{avg.vs_full.32k} at 32{,}768 calls, CI \ci{33.2}{48.6}{avg.vs_full.32k}, \cref{tab:kinds}). It holds on \val{13}{pair.full.ahead} of \val{17}{pair.count} task--model pairs with more than one run, while \val{four}{pair.full.level} are level (interval includes zero).

\textbf{Beating the two baselines and 14 competing rules.} \Cref{tab:rules} compares the 4\% rule with both baselines and with every competing rule at a single setting. All of them trail the 4\% rule, with intervals above zero. The leads range from \val{0.5}{rule.one_tuned_amount.lead_pct}\% for a fixed number of checks to \val{18}{rule.never.lead_pct}\% for the no-improvement baseline. The comparison includes recent rules for self-evolving loops \citep{yin2026enough}, evolutionary search \citep{li2026evolutionary} and AFlow \citep{zhang2025aflow}. Rules that ignore the total budget spend the same number of checks whatever its size, so at their worst total budget they lose \val{6.6}{loop_only.min_worst}\% to \val{30.2}{loop_only.max_worst}\% against the hindsight-optimal share. The 4\% rule loses at most \val{0.8}{rule.share4.worst}\%, consistent with \cref{thm:minimax}. Even when tuned separately for each total budget, the competing rules lose up to \val{6.1}{tuned.max_worst}\%. The best of them, a number of checks tuned for each total budget, loses \val{0.6}{rule.tuned_amount.worst}\%, and that number amounts to a constant share (\cref{app:shares}).

\textbf{Equal weight across task--model pairs.} The best share differs from pair to pair, from 0 to \val{15.5}{pair.best.max}\% across our \val{17}{pair.count} task--model pairs. We therefore also weight all pairs equally and measure each rule's loss against the best share of each pair. On average, the 4\% rule loses \val{3.9}{pair.share4}\%, while the \val{16}{count.others} baselines and competing rules lose \val{5.4}{pair.others.min}\% to \val{19.7}{pair.others.max}\% (\cref{tab:rules}). For \val{15}{pair.behind} of them, the interval of this gap lies above zero (\cref{tab:loss}).

\begin{figure}[t]
\centering
\includegraphics[width=\columnwidth]{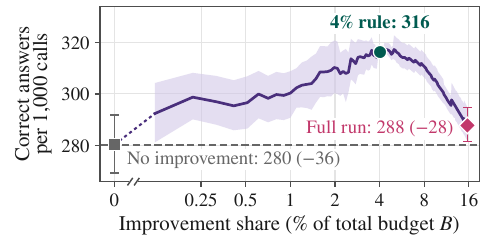}
\caption{\textbf{Evaluation on new models and longer runs.} The \val{40}{long.runs} long runs at 262{,}144 calls each, stopped at different improvement shares (log scale; the vertical axis does not start at zero). The 4\% rule beats the full-run baseline, which runs all \val{160}{long.rounds} rounds and spends \val{16}{long.full_share}\% of the calls. Band and error bars: 95\% interval of the difference from the 4\% rule; parentheses give this difference for the two baselines.}
\label{fig:long}
\end{figure}

\textbf{Evaluation on new models.} The logged runs are short. At 262{,}144 calls, only \val{56}{long.logged_reach} of the \val{466}{all.runs} test runs last long enough to spend 4\% of the calls, which favors the full-run baseline. Our \val{40}{long.runs} long runs with two new models remove this limit. At 262{,}144 calls, the 4\% rule beats the full-run baseline of \val{160}{long.rounds} rounds by \val{28.4}{long.full.lead.262k} correct answers per 1{,}000 calls (CI \ci{21.5}{34.6}{long.full.lead.262k}), a \val{10}{long.more_pct}\% gain (\cref{tab:sets,fig:long}). It is ahead on \val{three}{long.pairs_ahead} of the four task--model pairs and level on the fourth. Against the hindsight-optimal share, the 4\% rule loses only \val{0.4}{long.loss.262k}\% at 262{,}144 calls and at most \val{1.9}{long.loss.65k}\% at the two smaller total budgets of this evaluation. It is ahead of \val{ten}{long.ahead} of the \val{16}{count.others} baselines and competing rules in \cref{tab:rules} and level with the other \val{six}{long.level}.

\textbf{Where 4\% is not enough, the elasticity predicts the exceptions.} Finally, we test the elasticity-based share, estimated from finished runs that share no questions with the target run. It adds \val{10.0}{fit.lead} correct answers per 1{,}000 calls over the 4\% rule on the test runs (CI \ci{5.3}{15.3}{fit.lead}) and \val{15.9}{fit.long.lead} on the long runs (CI \ci{9.9}{22.2}{fit.long.lead}). Nearly all of the gain on the test runs comes from \val{172}{fit.near_zero} runs with near-zero elasticity, which should barely improve, and most of it from our \val{16}{look.bank.runs} greedy Banking77 runs. On the long runs, SmolLM2 more than doubles its accuracy on TREC. There the elasticity-based share gains \val{25.5}{fit.long.smol_trec.lead} over the 4\% rule (CI \ci{7.8}{45.6}{fit.long.smol_trec.lead}), at a share of \val{12}{fit.long.smol_trec.low}\% to \val{14}{fit.long.smol_trec.high}\%. The elasticity is specific to its task--model pair. Taken from runs with other task models, it adds nothing over the 4\% rule (\val{0.9}{look.others.lead}, CI \ci{$-$1.3}{3.2}{look.others.lead}). This confirms 4\% as the right default for unseen pairs (\cref{app:fitted}).

The same two exceptions appear in other data. Self-rewriting coding agents on SWE-bench Verified \citep{jimenez2024swebench,chowdhury2024swebench,zhang2025dgm} have a high elasticity (\val{14}{coding.elasticity}\%). As the elasticity predicts, they solve \val{347}{coding.full} issues per 1{,}000 calls with the full-run baseline and only \val{319}{coding.share4} with the 4\% rule (\cref{app:dgm}). At the other extreme, when a loop gains nothing, the elasticity-based share prescribes no improvement at all. For Ministral on MMLU-Pro, the no-improvement baseline leads the 4\% rule by \val{35.8}{-long.mini_mmlu.vs_never} correct answers per 1{,}000 calls at 262{,}144 calls (CI \ci{25.3}{47.5}{-long.mini_mmlu.vs_never}). The 4\% rule also trails the no-improvement baseline by \val{14.6}{bank.loss}\% on our greedy Banking77 runs, \val{3.8}{gsm8k.loss}\% on GSM8K and up to \val{6.9}{short.loss.max}\% across \val{216}{short.runs} short runs (\cref{app:short}).

\textbf{When longer prompts cost more.} Improved prompts are longer, and providers may charge per token rather than per call. On the \val{382}{pricing.runs} runs with saved prompts, we therefore price each call by its prompt tokens, charging the part shared by all calls of a version in full or at a tenth (\cref{app:tokens}). At both prices, the 4\% rule still beats the full-run baseline on every set, but it loses its lead over the no-improvement baseline. The two are level on the public test runs and our greedy runs. On the long runs, they are level at a tenth, but at the full price the no-improvement baseline is ahead. On GEPA, whose prompts grow from \val{1{,}213}{pricing.gepa.first} to \val{3{,}040}{pricing.gepa.last} tokens, the no-improvement baseline gives more than twice as many correct answers as the 4\% rule. The elasticity explains why: improvement pays only while accuracy grows faster than the price of a call. This criterion predicts correctly whether to improve for all \val{14}{pricing.full.right} task--model pairs at the full price and for \val{12}{pricing.tenth.right} at a tenth. Evolved agents can also use more tokens per task \citep{sah2026routers}. The HyperAgents data record no tokens, so the costs of agents (longer attempts, tool calls and judge calls) remain untested.

\section{Related work}
\label{sec:related}

\textbf{Loops and how they stop.} Language-model loops improve prompts \citep{zhou2023ape,pryzant2023protegi,yang2024opro,guo2024evoprompt,fernando2024promptbreeder,opsahl2024mipro,yuksekgonul2024textgrad,agrawal2026gepa}, programs \citep{romera2024mathematical,zelikman2024stop,novikov2025alphaevolve} and agents \citep{hu2025adas,zhang2025aflow,yin2025godel,zhang2025dgm,zhang2026hyperagents}, mostly with a fixed improvement limit. Recent stopping rules target self-evolving loops \citep{yin2026enough}, skill evolution \citep{zhang2026skillsec}, prompt optimization \citep{satheesha2026rlmopt}, single-answer refinement \citep{hammar2026optimal}, evolutionary search \citep{li2026evolutionary}, hyperparameter search \citep{xie2025cost,vu2026freezethaw}, tool selection \citep{feng2026scores}, coding agents \citep{yang2026done} and research agents \citep{zheng2026stalls,lin2026roar}, but none models how much deployment follows. \citet{wei2026serve} include demand, but for a serving cluster that builds an artifact of known or expected benefit.

\textbf{The price of improvement.} \citet{rsitax2026} match or beat three self-improving agents with a short note, at a third of the tokens. \citet{el2025inefficiencies} and \citet{li2026token} measure how many tasks repay agent search. Other work splits a fixed budget across parallel searches \citep{xing2026allocation}, between drafting and checking candidates \citep{xu2026specrsi}, or across parts of an agent's instructions \citep{nguyen2026harness}. We ask how long one loop should run. Downstream use likewise sets model size \citep{sardana2024beyond}, the value of test-time compute \citep{snell2025scaling} and the amount of applied research \citep{evenson1976stochastic}, whose returns diminish \citep{kortum1997research,bloom2020ideas,jones2023recipes,economics2026}.

\textbf{Exploration for later use.} Later use also decides when to stop exploring in clinical trials \citep{anscombe1963sequential,colton1963model}, A/B tests \citep{feit2019test}, bandits \citep{garivier2016explore} and recurring tuning \citep{fekry2020tune}; \citet{dahan2001extreme} apply extreme-value analysis to concept testing. Constant shares appear in the training--inference split \citep{erdil2024optimally}, in the secretary problem with an unknown number of options \citep{bruss1984unified}, as an upper bound in two-arm tests without a prior \citep{kawato2026experiment}, as a heuristic in the INGRES optimizer \citep[reported by][]{graefe1987exodus} and auto-tuning \citep{endo2016pushing}, and in the data-free theory of \citet{hoffman2016modeling}. \Cref{thm:watch} extends the independence of record times \citep{renyi1962theorie} to noisy scores, \cref{thm:perfect} contrasts fixed-sample \citep{stigler1961economics} with sequential search \citep{mccall1970economics,weitzman1979optimal}, and \cref{thm:minimax} applies competitive analysis \citep{karlin1988competitive}.

\section{Conclusion}
\label{sec:conclusion}


We study how to maximize total correct answers when one fixed total budget of model calls covers both checks (testing candidates on labelled questions) and deployment (answering new questions). Our analysis of 823 logged runs shows that stopping when progress stalls misses this tradeoff. On average, rules that wait for improvements also work no better on observed runs than on replicate runs. We show that the elasticity of accuracy sets the best share. When only a range of elasticities is known, one constant share has the best worst-case guarantee among rules that observe only their own run, including its exact accuracy. We recommend a simple default: stop improving once 4\% of the total budget is spent. The 4\% rule observes no scores, and its average number of correct answers stays within 1\% of that of the hindsight-optimal share across 466 test runs from 8,192 to 262,144 calls. By scaling improvement with the total budget rather than using fixed improvement limits or noisy progress signals, the rule beats the two baselines and 14 competing rules without tuning for each total budget. It also transfers to new models, where its lead over the full-run baseline widens on longer runs.

\paragraph{Limitations.}
Because elasticity does not transfer across task models, the 4\% rule is not globally optimal and can stop too early on high-elasticity loops.
Furthermore, because accuracy is bounded by 1, the best share shrinks toward zero as the total budget $B$ grows, so 4\% will eventually overspend at much larger total budgets. If accuracy never falls during the loop, a share of 4\% still loses at most 4\% of the correct answers at such total budgets (\cref{thm:growth}c). The rule can also overspend when $B$ is unknown or far off.
Our theorems assume random order of versions (the initial one included), non-predictive logs, or diminishing returns. If a loop's past logs predict future gains, adaptive stopping could still beat a constant share.
Finally, we assume that model calls cost the same during the improvement and deployment phases of a fixed-horizon run.
\section*{Impact Statement}

This paper presents work whose goal is to advance the field of machine learning. It helps self-improving systems use less computation for the same amount of useful work. Such systems raise questions of oversight, and a rule that fixes the amount of self-improvement in advance makes them easier to plan and to supervise. We see no other consequences that must be highlighted.

\section*{AI Disclosure Statement}

AI language models were used solely for finding related works, assisting in writing experiments' code, proofreading and editorial assistance on the manuscript text. All research, experiments, analyses, and proofs are the work of the authors, who take full responsibility for the content of the paper.

\bibliography{refs}
\bibliographystyle{icml2027}

\newpage
\appendix
\onecolumn
\section{Proofs}
\label{app:proofs}

\subsection{Observing improvements (\cref{thm:watch})}

\textbf{Setting.} Versions $0,1,\dots,N$, of which version 0 is the initial one, have pairs $(S_i,A_i)$ of a score and an accuracy in $[0,1]$. The sequence of pairs is exchangeable, and the scores are distinct with probability one. A loop that breaks ties at random is covered as well. Its equal scores are ordered by independent random numbers, one for each version. The triples of score, random number and accuracy are exchangeable again, and the rule sees the resulting order but not the ties. The first $i$ candidates cost $c_i$ checks, which is fixed in advance, with $0=c_0\le c_1\le\dots\le c_N\le B$. After candidate $i$ the loop holds the version among $0,\dots,i$ with the highest score, and $Q_i$ is its accuracy. Let $R_i$ be the order of the scores $S_0,\dots,S_i$, and let $U$ be the rule's own random numbers, drawn independently of all pairs; a rule that uses no chance ignores $U$. A rule that decides from the order of the scores, with or without chance, is a stopping time $\tau\in\{0,\dots,N\}$ for which the event $\{\tau=i\}$ is determined by $(U,R_i)$. It gives $V_\tau$ correct answers with $V_i=(B-c_i)\,Q_i$. A replicate run has pairs with the same distribution that are independent of $\tau$, and $V'_i$ is defined for it in the same way. The claim is $\Ex V_\tau=\Ex V'_\tau\le\max_i\Ex V_i$.

\begin{lemma}
\label{lem:order}
For every $i$, the order $R_i$ is independent of $(Q_i,Q_{i+1},\dots,Q_N)$. In particular it is independent of the accuracy held and of every later gain.
\end{lemma}

\begin{proof}
Let $Z$ be the set of the first $i+1$ pairs without their order. By exchangeability, given $Z$ and all later pairs, each of the $(i+1)!$ orders in which the pairs in $Z$ could have appeared is equally likely. The scores are distinct, so these orders correspond one to one to the values of $R_i$. Hence $R_i$ is uniformly distributed whatever $Z$ and the later pairs are, and it is independent of them. For $j\ge i$ the version held after candidate $j$ is the one with the highest score among the pairs in $Z$ and the later pairs up to $j$. So $Q_i,\dots,Q_N$ are functions of $Z$ and the later pairs.
\end{proof}

\begin{proof}[Proof of \cref{thm:watch}]
$U$ is independent of all pairs, so by \cref{lem:order} the event $\{\tau=i\}$ is independent of $Q_i$. For the replicate run it is independent of $Q'_i$ by definition, and $\Ex Q'_i=\Ex Q_i$. Therefore
\[
\Ex V_\tau=\sum_{i=0}^N(B-c_i)\,\Ex\bigl[Q_i\mathbf 1\{\tau=i\}\bigr]=\sum_{i=0}^N\Pro(\tau=i)\,(B-c_i)\,\Ex Q_i=\Ex V'_\tau ,
\]
and the third expression is at most $\max_i(B-c_i)\,\Ex Q_i=\max_i\Ex V_i$.
\end{proof}

\Cref{lem:order} and the theorem are what \cref{sec:facts} tests. In random order, among runs at the same round, neither the accuracy held nor the next gain depends on the stall time. Real loops start from a fixed initial version, reject a candidate with an equal score and write candidates from the version held. In the public runs the next gain rises a little with the stall time (\cref{tab:pattern}), which is the opposite of what a rule that waits for improvements assumes. The examples below show how two of these departures give a rule something to gain. The probability that candidate $i$ becomes the new best is $1/(i+1)$ whatever the order of the earlier scores is, which is the theorem of \citet{renyi1962theorie} on records. The loop need not know how its versions are distributed. An exchangeable sequence may be a mixture in which some loops have much to gain and others little, and the order of the scores does not tell which of them is at hand. 

\textbf{The conditions are needed.} In the following examples the score of a version is its accuracy. \emph{Equal scores.} Let every version be right on all questions or on none, with probability $\frac12$ each and independently, and let the loop keep its version when a candidate scores the same. Let $B=10$ and every candidate cost one check. The best fixed number of candidates is two, with $8\,(1-\frac18)=7$ correct answers on average. The rule that stops at the first accepted candidate, and after two candidates if there is none, gives $\frac12\cdot8+\frac14\cdot9+\frac18\cdot8=7.25$, because an accepted candidate shows here that the highest score is reached. \emph{The initial version.} Let the candidates be as before, and let the initial version always have accuracy $\frac12$. Two candidates are again the best fixed number and give 7 correct answers. The rule that stops at the first candidate that beats the initial version gives $\sum_{i\le10}2^{-i}(10-i)=\val{8.0}{example.original}$. \emph{Costs.} Let the accuracies be independent and uniform on $[0,1]$, let $B=20$, and let a candidate cost one check, and three more for a confirmation if it is accepted. The best fixed number of candidates is one, with \val{11.67}{example.costs.fixed} correct answers on average. The rule that tries a second candidate only if the first one was rejected gives \val{11.71}{example.costs.rule}, because the order of the scores now tells how much was spent.

\subsection{Other loops and other rules}

Now the loop may accept its candidates by any criterion, the versions may come in any way, and the rule may read everything that the loop logs. Let $\mathcal F_i$ be what the rule has seen after candidate $i$, its own random numbers included, with $\mathcal F_0\subseteq\mathcal F_1\subseteq\cdots$. A rule is a stopping time $\tau\in\{0,\dots,N\}$ with $\{\tau=i\}\in\mathcal F_i$. The costs $c_i$ are fixed as before, $q_i=\Ex Q_i$, and $D_i=Q_i-q_i$ is the luck in the version held.

\begin{proposition}[What observing gives]
\label{prop:log}
Let the log not predict the next gain, $\Ex[Q_{i+1}-Q_i\mid\mathcal F_i]=q_{i+1}-q_i$ for all $i<N$.
\begin{enumerate}[label=(\alph*),leftmargin=1.7em,itemsep=1pt,topsep=2pt]
\item Every rule satisfies
\[
\Ex V_\tau-\Ex V'_\tau=-\operatorname{Cov}(c_\tau,D_\tau)\qquad\text{and}\qquad\Ex V'_\tau\le\max_i\Ex V_i .
\]
\item Let $q_i$ not fall with $i$, let all runs start at the same accuracy $q_0$, and let no run hold a version that is less accurate than the initial version. Then for some $k$ every rule satisfies
\[
\Ex V_\tau\le\max_i\Ex V_i+c_k\,(q_k-q_0) .
\]
\end{enumerate}
\end{proposition}

\begin{proof}
(a) By the condition, $\Ex[D_{i+1}-D_i\mid\mathcal F_i]=0$. The event $\{\tau>i\}$ is in $\mathcal F_i$, and $\Ex D_0=0$, so $\Ex D_\tau=\sum_{i<N}\Ex[\mathbf 1\{\tau>i\}\,(D_{i+1}-D_i)]=0$. We have $V_\tau=(B-c_\tau)\,q_\tau+(B-c_\tau)\,D_\tau$, and therefore $\Ex V_\tau=\Ex[(B-c_\tau)\,q_\tau]-\Ex[c_\tau D_\tau]$, where the last term is the covariance. For the replicate run, $Q'_i$ is independent of $\tau$ and has mean $q_i$, so $\Ex V'_\tau=\Ex[(B-c_\tau)\,q_\tau]\le\max_i(B-c_i)\,q_i$.

(b) Let $\zeta_i=(B-c_i)\,q_0+\sum_{j<i}(B-c_{j+1})(q_{j+1}-q_j)$. We have $V_{i+1}-V_i=(B-c_{i+1})(Q_{i+1}-Q_i)-(c_{i+1}-c_i)\,Q_i$. With the condition and $Q_i\ge q_0$,
\[
\Ex[V_{i+1}-V_i\mid\mathcal F_i]\le(B-c_{i+1})(q_{i+1}-q_i)-(c_{i+1}-c_i)\,q_0=\zeta_{i+1}-\zeta_i .
\]
Multiplying by $\mathbf 1\{\tau>i\}$, taking expectations and summing over $i$ gives $\Ex V_\tau-\Ex V_0\le\Ex \zeta_\tau-\zeta_0$. Since $\Ex V_0=B\,q_0=\zeta_0$, we get $\Ex V_\tau\le \zeta_k$, where $k$ maximizes $\zeta_i$. Finally,
\[
\zeta_k-\Ex V_k=\sum_{j<k}(B-c_{j+1})(q_{j+1}-q_j)-(B-c_k)(q_k-q_0)=\sum_{j<k}(c_k-c_{j+1})(q_{j+1}-q_j)\le c_k\,(q_k-q_0) .\qedhere
\]
\end{proof}

Under the condition of the proposition, a rule can gain from observing in one way only. It has to stop early when the version held is better than usual, and late otherwise. The replicate comparison measures this gain directly, as the difference on the left of the first equation. By part (b), the gain over the best fixed number is at most $c_k(q_k-q_0)$, the checks of some fixed number $k$ of candidates times the accuracy that they add. \Cref{fig:facts} (left) tests the condition for the stall time.

\textbf{Patience rules.} \Cref{thm:watch} needs random order. Rules that count stalled rounds see less than the order of the scores, and for them the conclusion holds under conditions on how accepted candidates come. Here $i$ counts rounds: the first $i$ rounds cost $c_i$ checks, fixed in advance, with $c_0\le\dots\le c_N\le B$, and $Q_i$ and $V_i=(B-c_i)\,Q_i$ are taken after round $i$. Let $I_j=1$ if round $j$ accepted a candidate and $I_j=0$ if it stalled, and let $a_i=I_1+\dots+I_i$. A \emph{patience rule} stops after some round $\tau\in\{0,\dots,N\}$. Whether it stops after round $i$ depends only on $I_1,\dots,I_i$ and on its own random numbers $U$, which are independent of the run. For every value of $U$, turning a stalled round into an accepted one never makes it stop earlier. Patience in rounds or in checks, five stalled rounds among them, growing patience and adaptive patience (\cref{app:rules}) are patience rules, because a later last accepted candidate only extends the run. The secretary rule is not, and neither is a patience set by the gaps between accepted candidates, such as twice the average gap, because an extra accepted candidate shortens the gaps. A replicate run is independent of the run and of $U$, and $V'_i$ is defined for it in the same way.

\begin{proposition}[Patience rules without random order]
\label{prop:patience}
Suppose that, given $I_1,\dots,I_i$,
\begin{enumerate}[label=(\roman*),leftmargin=1.7em,itemsep=1pt,topsep=2pt]
\item round $i+1$ accepts a candidate with a chance that depends only on $i$, or only on $a_i$; in the second case, the chance does not rise with $a_i$, and its drops do not grow;
\item the expected accuracy held after round $i$ and the expected gain of round $i+1$, in which a stalled round counts as a gain of zero, depend only on $i$ and $a_i$; the first does not fall and the second does not rise as $a_i$ grows.
\end{enumerate}
Then a patience rule gives (a) $\Ex V_\tau\le\Ex V'_\tau$ and (b) $\Ex V_\tau\le\max_i\Ex V_i$. In the setting of \cref{thm:watch} with one candidate per round, (i) and (ii) hold and (a) is an equality.
\end{proposition}

The proof uses one lemma.

\begin{lemma}
\label{lem:patience}
Assume (i) of \cref{prop:patience}, and let $\omega$ be a function of $I_1,\dots,I_i$ that does not fall when a stalled round becomes an accepted one. Then $\Ex[\omega\mid a_i=k]$ does not fall with $k$, over the counts $k$ that have positive probability.
\end{lemma}

\begin{proof}
Let $\chi_i(k)=\Pro(I_i=1\mid a_i=k)$, and let $a_i=k$ and $a_i=k+1$ both have positive probability.

\emph{First, $\chi_i(k)\le\chi_i(k+1)$.} Suppose that the chance $1-r_i$ that round $i$ accepts depends only on $i$. Then $I_1,\dots,I_i$ are independent. If $r_i$ is $0$ or $1$, so is $\chi_i$, for every count. Otherwise
\[
\frac{\chi_i(k)}{1-\chi_i(k)}=\frac{1-r_i}{r_i}\cdot\frac{\Pro(a_{i-1}=k-1)}{\Pro(a_{i-1}=k)}\in[0,\infty] ,
\]
which does not fall with $k$, because a sum of independent indicators has a log-concave distribution without internal zeros. Suppose instead that the chance depends only on the count, and let $r_j$ be the chance that a round stalls after $j$ accepted rounds. By (i), $r$ does not fall and is concave. If $i=k+1$, then $\chi_i(k+1)=1$. Let $i\ge k+2$. Then $r_k>0$, since otherwise $r_0=\dots=r_k=0$ and $a_i=k$ is impossible. Let $h_m$ be the sum of all products of $m$ variables, repeats allowed, with $h_0=1$, and let $\Lambda_m=h_m/h_{m-1}$. A run with $a_i=k$ stalls $s_j$ times at count $j$, for $j=0,\dots,k$, with $s_0+\dots+s_k=i-k$. Hence $\Pro(a_i=k)=\prod_{j<k}(1-r_j)\,h_{i-k}(r_0,\dots,r_k)$, and since $h_m$ is homogeneous of degree $m$,
\[
\frac1{1-\chi_i(k)}=\frac{h_{i-k}(r_0,\dots,r_k)}{r_k\,h_{i-k-1}(r_0,\dots,r_k)}=\Lambda_{i-k}\Bigl(\frac{r_0}{r_k},\dots,\frac{r_k}{r_k}\Bigr) .
\]
For $m\ge1$ and variables $z_0,\dots,z_k\ge0$, not all zero, $\Lambda_m$ has three properties: it does not rise with $m$, it is not lowered by one more variable, and it does not fall when a variable rises. The sequence $h_0,h_1,\dots$ is the convolution of the sequences $1,z_l,z_l^2,\dots$ for $l=0,\dots,k$. Each of these is log-concave without internal zeros, and convolution keeps this property, which gives the first. For the other two, single out $z_k>0$ and let $\bar h_m$ be the sums without $z_k$. If the other variables are all zero, $\Lambda_m=z_k$. Otherwise every $\bar h_m$ is positive and
\[
\Lambda_m=\frac{\sum_{c<m}z_k^c\,\bar h_{m-c}}{\sum_{c<m}z_k^c\,\bar h_{m-1-c}}+\Bigl(\sum_{c<m}z_k^{c-m}\,\bar h_{m-1-c}\Bigr)^{-1} .
\]
The first term is an average of the ratios $\bar h_{m-c}/\bar h_{m-1-c}$ with weights proportional to $z_k^c\,\bar h_{m-1-c}$. By the first property, these ratios do not fall with $c$, and the one for $c=0$ is $\Lambda_m$ without $z_k$. This gives the second property. A larger $z_k$ moves weight to larger $c$ and raises the second term, which gives the third; $z_k=0$ follows by continuity. Now let $m=i-k\ge2$. By the second, third and first properties,
\[
\Lambda_{m-1}\Bigl(\frac{r_0}{r_{k+1}},\dots,\frac{r_{k+1}}{r_{k+1}}\Bigr)\ge\Lambda_{m-1}\Bigl(\frac{r_1}{r_{k+1}},\dots,\frac{r_{k+1}}{r_{k+1}}\Bigr)\ge\Lambda_{m-1}\Bigl(\frac{r_0}{r_k},\dots,\frac{r_k}{r_k}\Bigr)\ge\Lambda_m\Bigl(\frac{r_0}{r_k},\dots,\frac{r_k}{r_k}\Bigr) .
\]
The middle step uses $r_{l+1}/r_{k+1}\ge r_l/r_k$ for $0\le l\le k$, which holds because $r$ is nonnegative and concave, so that $r_j^2\ge r_{j-1}r_{j+1}$. Hence $\chi_i(k)\le\chi_i(k+1)$.

\emph{Second, induction on $i$.} For $i=0$ there is nothing to show. By (i), given $a_{i-1}$, whether round $i$ accepts is independent of which earlier rounds did. Let $\Omega_1(j)$ and $\Omega_0(j)$ be the means of $\omega$ given $a_{i-1}=j$, with round $i$ set to accepted and to stalled. By induction they do not fall with $j$, and $\Omega_1\ge\Omega_0$. Given $a_i=k$, the mean of $\omega$ is $\chi_i(k)\,\Omega_1(k-1)+(1-\chi_i(k))\,\Omega_0(k)$, where a term with weight zero is left out. The count $a_{i-1}=k$ has positive probability, because otherwise $\chi_i(k)=1$ and $\chi_i(k+1)=0$. So the mean given $a_i=k+1$ is
\[
\chi_i(k+1)\,\Omega_1(k)+(1-\chi_i(k+1))\,\Omega_0(k+1)\ge\chi_i(k)\,\Omega_1(k)+(1-\chi_i(k))\,\Omega_0(k) ,
\]
which is at least the mean given $a_i=k$.
\end{proof}

\begin{proof}[Proof of \cref{prop:patience}]
By (ii), the expected change in correct answers in round $i+1$ is
\[
\Ex[V_{i+1}-V_i\mid I_1,\dots,I_i]=(B-c_{i+1})\,\Ex[Q_{i+1}-Q_i\mid I_1,\dots,I_i]-(c_{i+1}-c_i)\,\Ex[Q_i\mid I_1,\dots,I_i]=d_i(a_i) ,
\]
where $d_i$ does not rise, because $c_i\le c_{i+1}\le B$. Let $\omega_i$ be the chance, over $U$, that the rule goes on after round $i$. It is a function of $I_1,\dots,I_i$ that does not fall when a stalled round becomes an accepted one. The rule stops by round $N$, and $U$ is independent of the run, so $\Ex V_\tau=\Ex V_0+\sum_{i<N}\Ex[\omega_i\,d_i(a_i)]$. The replicate run is independent of $\tau$, so $\Ex V'_\tau=\Ex V_0+\sum_{i<N}\Ex\omega_i\,\Ex d_i(a_i)$. Therefore
\[
\Ex V_\tau-\Ex V'_\tau=\sum_{i<N}\operatorname{Cov}\bigl(\Ex[\omega_i\mid a_i],\,d_i(a_i)\bigr)\le0 ,
\]
because, by \cref{lem:patience}, the first function of $a_i$ does not fall and the second does not rise. This is (a). Part (b) follows from $\Ex V'_\tau=\sum_i\Pro(\tau=i)\,\Ex V_i$. In the setting of \cref{thm:watch} with one candidate per round, $I_1,\dots,I_i$ are a function of $R_i$. Round $i$ accepts with chance $1/(i+1)$ whatever the earlier rounds did \citep{renyi1962theorie}, so (i) holds. By \cref{lem:order}, $R_i$ is independent of $Q_i$ and $Q_{i+1}$, so the two means in (ii) do not depend on $a_i$. Then every $d_i$ is constant, every covariance is zero, and (a) is an equality.
\end{proof}

\emph{Limits.} Conditions (i) and (ii) fix the chances given the rounds so far, so all runs of a configuration must share them. When runs differ, the rounds so far show which kind of run is at hand. Let half of the runs improve in every round and the others never, with $B=10$, at most four rounds of one check each, and accuracy $0.2$, $0.4$, $0.55$, $0.65$ and $0.7$ after $0$ to $4$ accepted candidates. The best fixed number of rounds is two, with $3$ correct answers on average. Stopping at the first stalled round, or else after three rounds, gives $(1.8+4.55)/2=3.175$. On the long runs, growing patience gains \val{3.4}{long.twins.one_growing.gain} from observing (CI \ci{0.8}{6.5}{long.twins.one_growing.gain}; \cref{sec:facts}), so the conditions can fail in real loops.

\subsection{What an oracle rule could add (\cref{thm:perfect})}

\textbf{Setting of part (a).} Candidate $i$ costs $m_i>0$ checks, fixed in advance, so the first $i$ candidates cost $c_i=m_1+\dots+m_i$, with $c_0=0$. Let $Q_i$ be the accuracy held after candidate $i$, let $q_i=\Ex Q_i$, and let $\mathcal F_i$ be everything seen up to then. All runs start from the same accuracy, so $Q_0=q_0$. A rule is a stopping time $\tau$ with $c_\tau\le B$. It may know the distribution of the loop's runs, see everything in $\mathcal F_i$ and use random numbers that are independent of the run. It gives $V_\tau=(B-c_\tau)\,Q_\tau$ correct answers, and $V^*=\max_i(B-c_i)\,q_i$. Diminishing returns mean that, for every $i$,
\begin{align*}
\Ex[Q_{i+1}-Q_i\mid\mathcal F_i]&=m_{i+1}\,g(Q_i),\\
\Ex[(Q_{i+1}-z)^+\mid\mathcal F_i]&\le m_{i+1}\,g(z)\quad\text{for }z\ge Q_i ,
\end{align*}
where $g$ does not rise and is convex. At $z=Q_i$ the two together give $Q_{i+1}\ge Q_i$: the accuracy held never falls.

\begin{proof}[Proof of part (a)]
Let $j$ be the best fixed number, so that $V^*=(B-c_j)\,\rho$ with $\rho=q_j$, and let $x=c_{j+1}/B<1$ and $W=1/(1-x)$. If $\rho=0$, then $Q_j=0$, and one more candidate would give $(B-c_{j+1})\,m_{j+1}\,g(0)$, which is not more than $V^*=0$ only if $g(0)=0$. Then no run ever leaves zero, and there is nothing to prove. Let $\rho>0$.

\emph{The best fixed number.} One more candidate does not give more, so $(B-c_{j+1})\,q_{j+1}\le(B-c_j)\,\rho$, that is, $(B-c_{j+1})(q_{j+1}-\rho)\le m_{j+1}\,\rho$. Since $g$ is convex, Jensen's inequality gives $q_{j+1}-\rho=m_{j+1}\,\Ex g(Q_j)\ge m_{j+1}\,g(\rho)$. Together, $g(\rho)\le W\rho/B$.

\emph{Any rule.} Let $M_i=\max(Q_i,\rho)$. Since $Q_0=q_0\le\rho$, $M_0=\rho$. The accuracy held never falls, so $M_{i+1}-M_i=(Q_{i+1}-M_i)^+$. Given $\mathcal F_i$, its mean is at most $m_{i+1}\,g(M_i)\le m_{i+1}\,g(\rho)$, because $M_i\ge Q_i$, $M_i\ge\rho$ and $g$ does not rise. Since $B-c_\tau\le B-c_i$ for $i\le\tau$,
\[
V_\tau\le(B-c_\tau)\,M_\tau\le(B-c_\tau)\,\rho+\sum_{1\le i\le\tau}(B-c_i)(M_i-M_{i-1}) .
\]
Whether the rule tests candidate $i$ is decided before its result is seen. So the sum has a mean of at most $g(\rho)\,\Ex\sum_{i\le\tau}m_i(B-c_i)$, which is at most $g(\rho)\,\Ex\bigl[Bc_\tau-\frac12c_\tau^2\bigr]$, because $m_i(B-c_i)\le\int_{c_{i-1}}^{c_i}(B-t)\,dt$. With $u=c_\tau/B\in[0,1]$ and $g(\rho)\le W\rho/B$, the rule gives on average at most
\[
B\rho\,\max_{0\le u\le1}\Bigl\{1-u+W\Bigl(u-\frac{u^2}2\Bigr)\Bigr\}=\frac12\Bigl(W+\frac1W\Bigr)B\rho ,
\]
with the maximum at $u=1-1/W=x$. Since $V^*=(B-c_j)\,\rho\ge(B-c_{j+1})\,\rho=B\rho/W$, this is at most $\frac12(W^2+1)\,V^*$, which is the bound.

\emph{Independent draws.} Let the loop hold the best of its versions, let every candidate cost $m$ checks, let $\nu=B/m$, and let the accuracies $X_0,X_1,\dots$ of all versions be independent draws from one distribution. The conditions of diminishing returns then hold with $g(z)=\Ex(X_0-z)^+/m$, which does not rise and is convex. Only the initial version is now random. This adds $B\,(X_0-\rho)^+$ to the bound on $V_\tau$, with mean $Bm\,g(\rho)\le mW\rho$. Here $V^*=(B/W+m)\,\rho$, and $W\le\frac12(W^2+1)$, so
\begin{align*}
\frac12\Bigl(W+\frac1W\Bigr)B\rho+mW\rho&\le\frac12(W^2+1)\Bigl(\frac BW+m\Bigr)\rho\\
&=\frac12(W^2+1)\,V^* .
\end{align*}
The bound also holds for rules that read scores, which need not be exact. Let the pairs $(S_j,A_j)$ of score and accuracy be independent draws from one distribution for which $\psi(s)=\Ex[A_j\mid S_j=s]$ does not fall when the score rises, and let the loop hold the version with the highest score. Given the scores, the version held after candidate $i$ has mean accuracy $\max_{j\le i}\psi(S_j)$, so the argument applies with $X_j=\psi(S_j)$. An oracle rule is the case $S_j=A_j$.
\end{proof}

The factor in the bound is $1+x$ up to terms of order $x^2$, and the term $x$ cannot be improved. Let a version be right on all questions with probability $s/\nu$ and wrong on all of them otherwise, and let $\nu\to\infty$. The best rule stops at the first version that is right and gives the fraction $1-(1-e^{-s})/s$ of $B$. A fixed share $u$ gives $(1-u)(1-e^{-su})$. For large $s$ the best $u$ is close to $(\ln s)/s$, and the best rule gives $1+u$ times as much, up to terms of smaller order than $u$. At a best share of 4\% it gives \val{4.2}{see.example}\% more.

\textbf{Setting of part (b).} The initial version is free, every other one costs $m$ checks, and $\nu=B/m$. The accuracies $A_0,A_1,\dots$ are independent draws from a distribution on $[0,1]$ with distribution function $F$ in the domain of attraction of an extreme-value law with index $\gamma$. Let $\bar F=1-F$, let $x_F$ be the largest possible accuracy, that is, the supremum of all $x$ with $F(x)<1$, and let $e(z)=\Ex(A_0-z)^+=\int_z^{x_F}\bar F$. The mean accuracy $r(k)$ of the best of $k$ versions extends to real $k\ge1$ as in the proof of \cref{cor:draws}, where it is shown to be concave with a positive continuous derivative. Let $V^*$ be the largest value of $(B-(k-1)m)\,r(k)$ over whole numbers $k$, $R^*$ the supremum of $\Ex V_\tau$ over all rules that know the distribution and see all accuracies so far, and $P^*$ the mean value of the best stop in hindsight. Let $k^*$ be the best real $k$ and $\varepsilon$ the elasticity at $n^*=(k^*-1)m$ checks. All limits are for $\nu\to\infty$, and formulas for $\gamma=0$ are the limits for $\gamma\to0$, for example $e^{-x}$ for $(1+\gamma x)^{-1/\gamma}$.

\textbf{The tail.} Membership in the domain of attraction means that there is a positive function $f$ with
\begin{equation}
\label{eq:tail}
\frac{\bar F(z+xf(z))}{\bar F(z)}\;\to\;(1+\gamma x)^{-1/\gamma}\qquad\text{as }z\uparrow x_F ,\text{ for all $x$ with }1+\gamma x>0 ,
\end{equation}
and any $f$ of the same order, $\tilde f\sim f$, serves as well \citep{dehaan2006extreme}. For $\gamma>0$ the distribution would be unbounded, so $\gamma\le0$. By \cref{eq:tail} the largest accuracy $x_F$ itself has probability zero, so $\bar F(z)\to0$. One can take $f(z)=(1-\gamma)\,e(z)/\bar F(z)$. This is the usual choice for $\gamma=0$, and for $\gamma<0$ it follows from Karamata's theorem, because $\bar F(x_F-h)$ varies regularly in $h$ with exponent $-1/\gamma$. The quotient $e(z)/\bar F(z)$ is the mean of $A_0-z$ given $A_0>z$. It is at most $x_F-z$, so $f(z)\to0$. The left side of \cref{eq:tail} has the integral $e(z)/(\bar F(z)f(z))=\frac1{1-\gamma}$ over $x\ge0$, and so has the right side. By Scheff\'e's lemma the integrals from any $x$ on converge as well, which gives
\begin{equation}
\label{eq:etail}
\frac{e(z+xf(z))}{e(z)}\;\to\;(1+\gamma x)^{1-1/\gamma} .
\end{equation}

\textbf{The threshold.} The function $e$ is continuous, falls from $\Ex A_0>0$ at $z=0$ to $0$ at $x_F$ and is positive before. So there is exactly one $z\in(0,x_F)$ with
\begin{equation}
\label{eq:threshold}
e(z)=\frac z\nu ,
\end{equation}
and $z\to x_F$ as $\nu\to\infty$. For this $z$ let $p=\bar F(z)$, $a=f(z)$ and $\lambda=1/(\nu p)$. Then $p\to0$ and $a\to0$, and since $\frac1\nu=e(z)/z$ and $e(z)=pa/(1-\gamma)$,
\begin{equation}
\label{eq:scale}
\lambda z=\frac{e(z)}p=\frac a{1-\gamma},\qquad\lambda\to0,\qquad\frac z\nu=e(z)=o(a) .
\end{equation}

\begin{proof}[Proof of part (b), rules]
\emph{Any rule.} Let $\tau\le\nu$ be a rule and $M_\tau=\max_{j\le\tau}A_j$. Since $M_\tau\le z+\sum_{j\le\tau}(A_j-z)^+$,
\[
\frac{V_\tau}B=\Bigl(1-\frac\tau\nu\Bigr)M_\tau\le\Bigl(1-\frac\tau\nu\Bigr)z+\sum_{j\le\tau}(A_j-z)^+ .
\]
Whether the rule looks at version $j$ is decided before $A_j$ is seen, so the sum has mean $\Ex[\tau+1]\,e(z)=\Ex[\tau+1]\,z/\nu$. Hence $R^*/B\le z+z/\nu=z+o(a)$. For the other direction, stop at the first version with $A_j>z$, or when no calls are left. Without the limit on the calls, the number of candidates would be geometric with mean at most $1/p$. The accuracy found is independent of this number and has mean $z+e(z)/p=(1+\lambda)\,z$. Accuracies are not negative, so this rule gives at least
\begin{equation}
\label{eq:perfect}
\Bigl(1-\frac1{\nu p}\Bigr)(1+\lambda)\,z\,B=(1-\lambda^2)\,z\,B .
\end{equation}
By \cref{eq:scale}, $\lambda^2z=\lambda a/(1-\gamma)=o(a)$, and therefore $R^*/B=z+o(a)$.

\emph{A fixed number.} Let $k\to\infty$ with $kp\to t>0$, and let $M$ be the best of $k$ versions. By \cref{eq:tail}, $\Pro(M\le z+ax)=F(z+ax)^k\to\exp\{-t\,(1+\gamma x)^{-1/\gamma}\}$. Accuracies are bounded, so the moments converge too \citep{pickands1968moment}, and
\[
r(k)=z+a\,g(t)+o(a),\qquad g(t)=\frac{\Gamma(1-\gamma)\,t^\gamma-1}\gamma ,
\]
where $g(t)=\ln t+\gamma_E$ for $\gamma=0$. This holds for real $k$ as well, because $r$ increases. By \cref{eq:scale}, $\frac{k-1}\nu\,r(k)=(t+o(1))\,\lambda\,(z+O(a))=\frac{ta}{1-\gamma}+o(a)$. So the value of $k$ versions is
\begin{equation}
\label{eq:fixed}
\Bigl(1-\frac{k-1}\nu\Bigr)r(k)=z+a\,h(t)+o(a),\qquad h(t)=g(t)-\frac t{1-\gamma}.
\end{equation}
The function $h$ is strictly concave with $h'(t)=\Gamma(1-\gamma)\,t^{\gamma-1}-\frac1{1-\gamma}$. Its maximum is where $t^{1-\gamma}=(1-\gamma)\,\Gamma(1-\gamma)=\Gamma(2-\gamma)$, which is $t_\gamma$, and there $\Gamma(1-\gamma)\,t_\gamma^\gamma=\frac{t_\gamma}{1-\gamma}$, so that $h(t_\gamma)=(t_\gamma-1)/\gamma$, with the limit $h(1)=\gamma_E-1$ for $\gamma=0$. By the proof of \cref{thm:share}a the logarithm of the value in \cref{eq:fixed} is strictly concave in $k$. For every small $\delta>0$ and large $\nu$ the value at $k=t_\gamma/p$ is above those at $(t_\gamma\pm\delta)/p$, so $k^*$ lies between these two numbers. Hence $k^*p\to t_\gamma$. The best whole number is one of the two next to $k^*$, and $p\to0$, so \cref{eq:fixed} gives $V^*/B=z+a\,h(t_\gamma)+o(a)$.

\emph{The ratio.} By \cref{thm:share}a, $\varepsilon/(1+\varepsilon)=(k^*-1)/\nu=(t_\gamma+o(1))\,\lambda$. So $\varepsilon\to0$, and by \cref{eq:scale}
\begin{equation}
\label{eq:eps}
\frac az=(1+o(1))\,\frac{1-\gamma}{t_\gamma}\,\varepsilon .
\end{equation}
Therefore
\[
\frac{R^*-V^*}{V^*}=\frac{-a\,h(t_\gamma)+o(a)}{z+O(a)}=\frac{1-\gamma}{t_\gamma}\cdot\frac{1-t_\gamma}\gamma\,\varepsilon+o(\varepsilon)=\kappa_\gamma\,\varepsilon+o(\varepsilon) .\qedhere
\]
\end{proof}

\begin{proof}[Proof of part (b), hindsight]
The best stop comes right after a new best version or at the start, so $P^*/B=\Ex S$ with $S=\max_{0\le j<\nu}(1-\frac j\nu)A_j$. For $0<s<x_F$ let $\phi_s(u)=\ln F\bigl(\frac s{1-u}\bigr)$ on $[0,1)$, and let $\Phi(s)=\exp\int_0^1\phi_s(u)\,du$. The function $\phi_s$ is at most zero and does not decrease. We compare its integral with sums over the points $j/\nu$ and get $\sum_{j<\nu}\phi_s(\frac j\nu)\le\nu\int_0^1\phi_s\le\sum_{1\le j<\nu}\phi_s(\frac j\nu)$. Since $\ln\Pro(S\le s)=\sum_{j<\nu}\phi_s(\frac j\nu)$ and $\phi_s(0)=\ln F(s)$,
\begin{equation}
\label{eq:hindsight}
F(s)\,\Phi(s)^\nu\;\le\;\Pro(S\le s)\;\le\;\Phi(s)^\nu .
\end{equation}
$\Phi$ is a distribution function on $[0,x_F]$, and so is $\Phi^\nu$. Let $M$ have the distribution function $\Phi^\nu$, and let $A$ be one more draw from $F$ that is independent of $M$. By \cref{eq:hindsight}, $\Ex M\le\Ex S\le\Ex\max(M,A)$.

\emph{The mean of $M$.} As $s\uparrow x_F$, $-\ln F(y)\sim\bar F(y)$ uniformly for $y\ge s$, and with $y=\frac s{1-u}$
\[
1-\Phi(s)\;\sim\;-\ln\Phi(s)\;\sim\;\int_0^1\bar F\Bigl(\frac s{1-u}\Bigr)du=\int_s^{x_F}\bar F(y)\,\frac s{y^2}\,dy\;\sim\;\frac{e(s)}{x_F} .
\]
By \cref{eq:etail}, $\Phi$ therefore satisfies \cref{eq:tail} with the index $\gamma'=\gamma/(1-\gamma)$ and $f/(1-\gamma)$ in the place of $f$, because $(1+\gamma x)^{1-1/\gamma}=(1+\gamma'y)^{-1/\gamma'}$ for $y=(1-\gamma)\,x$. By \cref{eq:threshold}, $\nu\,(1-\Phi(z))\sim\nu\,e(z)/x_F=z/x_F\to1$. So $\Phi^\nu$ is the law of the best of $\nu$ draws from $\Phi$, for which the convergence of moments used above, with $t=1$, gives
\[
\Ex M=z+\frac a{1-\gamma}\cdot\frac{\Gamma(1-\gamma')-1}{\gamma'}+o(a)=z+a\,\frac{\Gamma\bigl(\frac{1-2\gamma}{1-\gamma}\bigr)-1}\gamma+o(a) ,
\]
with the limit $z+\gamma_E\,a+o(a)$ for $\gamma=0$.

\emph{One more draw.} We have $\max(M,A)\le M+(A-z)^++(z-M)^+\,\mathbf 1\{A>M\}$. The second term has mean $e(z)=o(a)$. The third has mean $\Ex[(z-M)^+\,\bar F(M)]$, which is $o(a)$ as well, because $(z-M)^+/a$ has bounded second moments and $\bar F(M)\le1$ tends to zero in probability. So $P^*/B=\Ex M+o(a)$.

\emph{The ratio.} With $V^*/B=z+a\,(t_\gamma-1)/\gamma+o(a)$ and \cref{eq:eps},
\[
\frac{P^*-V^*}{V^*}=\frac az\cdot\frac{\Gamma\bigl(\frac{1-2\gamma}{1-\gamma}\bigr)-t_\gamma}\gamma+o\Bigl(\frac az\Bigr)=\frac{1-\gamma}{-\gamma}\Bigl(1-\frac{\Gamma\bigl(\frac{1-2\gamma}{1-\gamma}\bigr)}{t_\gamma}\Bigr)\,\varepsilon+o(\varepsilon)=\eta_\gamma\,\varepsilon+o(\varepsilon) .\qedhere
\]
\end{proof}

For the uniform distribution, $\gamma=-1$, the constants are $\kappa_{-1}=2-\sqrt2$ and $\eta_{-1}=2-\sqrt{\pi/2}$.

\textbf{Earlier results.} \citet{stigler1961economics} asks for the best fixed number of draws, and \citet{mccall1970economics} for the best rule that can stop after every draw. The threshold in \cref{eq:threshold} is the reservation value of such a search \citep{weitzman1979optimal}. \citet{kennedy1992limit} derive the limits of the threshold-stopped value and of the largest value in hindsight as the cost of a draw goes to zero. Part (b) sets both against the best fixed number of draws when the draws and the later deployment share one total budget. It gives the two gains in units of the elasticity at this number, which can be measured.

\subsection{The elasticity sets the share (\cref{thm:share})}

\begin{proof}[Proof of part (a)]
On $[0,B)$ we have $\ln V(n)=\ln(B-n)+\ln q(n)$. The first term is strictly concave. The second is concave because $q$ is concave and positive. Hence $\ln V$ is strictly concave. Since $V(B)=0<V(0)$, $V$ has exactly one maximizer on $[0,B]$, and it is smaller than $B$. The derivative is $V'(n)=(B-n)\,q'(n)-q(n)$. If $V'(0)=B\,q'(0)-q(0)\le0$, the maximizer is $0$. Otherwise it is the zero of $V'$, that is, $(B-n^*)\,q'(n^*)=q(n^*)$ with $n^*>0$. Multiplying by $n^*$ and dividing by $(B-n^*)\,q(n^*)$ gives $n^*/(B-n^*)=\varepsilon(n^*)$, which is the claim.
\end{proof}

\begin{proof}[Proof of part (b)]
For a total budget $B$ and $0<x<1$,
\[
V'(xB)=(B-xB)\,q'(xB)-q(xB)=q(xB)\Bigl[\frac{1-x}x\,\varepsilon(xB)-1\Bigr].
\]
Since $\ln V$ is strictly concave on $[0,B)$, $n^*\ge xB$ if and only if $V'(xB)\ge0$, that is, $\varepsilon(xB)\ge x/(1-x)$. In the same way, $n^*\le xB$ if and only if $\varepsilon(xB)\le x/(1-x)$. We use the first statement for $x_1$ and the second for $x_2$. When $B$ runs from $B_1$ to $B_2$, $x_iB$ runs from $x_iB_1$ to $x_iB_2$. The last sentence is the case $x_1=x_2=x$.
\end{proof}

Constant elasticity on an interval means that $q$ is a power law there, $q(n)=c\,n^{\varepsilon}$.

\begin{proof}[Proof of part (c)]
If $n^*=0$, then $\varepsilon=\varepsilon(0)=0$, so $q$ is constant up to $xB$ and $V(xB)=(1-x)\,V(0)$, which is the claim. Let $n^*>0$. Between $n^*$ and $xB$, $\ln q$ is linear in $\ln n$ with slope $\varepsilon$, so $q(xB)/q(n^*)=(x/x^*)^\varepsilon$. By part (a), $x^*=\varepsilon/(1+\varepsilon)$, and therefore $1=(1+\varepsilon)(1-x^*)$ and $\varepsilon=(1+\varepsilon)\,x^*$. Hence
\[
\ln\frac{V(n^*)}{V(xB)}=\ln\frac{1-x^*}{1-x}+\varepsilon\ln\frac{x^*}x=(1+\varepsilon)\Bigl[(1-x^*)\ln\frac{1-x^*}{1-x}+x^*\ln\frac{x^*}x\Bigr]=(1+\varepsilon)\,D(x^*\Vert x).\qedhere
\]
\end{proof}

\subsection{How the best number of checks grows (\cref{thm:growth})}

\begin{proof}[Proof of part (a)]
Let $h(n)=n+q(n)/q'(n)$ for $n\ge0$. This function is continuous and strictly increasing, because $q$ increases and $q'$ is positive and does not increase. By \cref{thm:share}a, $n^*>0$ means $B>q(0)/q'(0)=h(0)$, and then $(B-n^*)\,q'(n^*)=q(n^*)$, that is, $B=h(n^*)$. So $n^*$ is the inverse function of $h$. With $q(n^*)/q'(n^*)=n^*/\varepsilon$ and $q''(n^*)/q'(n^*)=-\beta/n^*$,
\[
h'(n^*)=2-\frac{q(n^*)\,q''(n^*)}{q'(n^*)^2}=2+\frac\beta\varepsilon ,
\]
which is positive because $\beta\ge0$ by concavity. So $n^*$ is differentiable in $B$ with derivative $1/h'(n^*)$. Since $B/n^*=(1+\varepsilon)/\varepsilon$ by \cref{thm:share}a,
\[
\frac{d\ln n^*}{d\ln B}=\frac B{n^*}\cdot\frac1{h'(n^*)}=\frac{1+\varepsilon}{\varepsilon}\cdot\frac{\varepsilon}{\beta+2\varepsilon}=\frac{1+\varepsilon}{\beta+2\varepsilon} .\qedhere
\]
\end{proof}

\begin{proof}[Proof of part (b)]
If $\beta<1$, there is a $\delta\in(\beta,1)$ with $q'(n)\ge n^{-\delta}$ for all large $n$, and $q$ would be unbounded. So $\beta\ge1$. Let $B$ be so large that $B\,q'(0)>q(0)$, and let $n^*$ be the solution of $(B-n^*)\,q'(n^*)=q(n^*)$ from \cref{thm:share}a.

First, $n^*\to\infty$. Otherwise $n^*\le K$ for some $K$ along a sequence $B\to\infty$. Since $q'$ is nonincreasing, $(B-K)\,q'(K)\le(B-n^*)\,q'(n^*)=q(n^*)\le1$ along this sequence, which is impossible because $q'(K)>0$.

Second, $n^*<B/2$. By concavity $n\,q'(n)\le q(n)-q(0)<q(n)$, so $\varepsilon(n^*)<1$ and $n^*/(B-n^*)<1$. Hence $\ln(B-n^*)=\ln B+O(1)$. Since $q(0)\le q(n^*)\le1$, the equation for $n^*$ gives $-\ln q'(n^*)=\ln(B-n^*)-\ln q(n^*)=\ln B+O(1)$. Dividing by $\ln n^*\to\infty$ and using $-\ln q'(n^*)/\ln n^*\to\beta$ gives $\ln B/\ln n^*\to\beta$, and the claim follows, with limit $0$ if $\beta=\infty$.
\end{proof}

\begin{proof}[Proof of part (c)]
By concavity $n\,q'(n)\le2\,(q(n)-q(n/2))$. The right side tends to zero, because $q$ increases and is at most one. So $\varepsilon(n)\to0$. The first step of the proof of part (b) gives $n^*\to\infty$ and does not use the limit of $\ln q'(n)/\ln n$. By \cref{thm:share}a the best share $\varepsilon(n^*)/(1+\varepsilon(n^*))$ therefore tends to zero.

Now let $n^*\le xB$. Since $q$ increases, $V(xB)=(1-x)\,B\,q(xB)\ge(1-x)\,B\,q(n^*)\ge(1-x)\,V(n^*)$. If $n^*>0$, the last step is strict, because $V(n^*)=(B-n^*)\,q(n^*)$. If $n^*=0$, the first step is strict, because $q$ increases strictly.

For the limit, $xB\to\infty$ and $n^*\to\infty$, so $q(xB)$ and $q(n^*)$ both tend to $\sup q>0$. Since $n^*/B\to0$,
\[
\frac{V(xB)}{V(n^*)}=\frac{1-x}{1-n^*/B}\cdot\frac{q(xB)}{q(n^*)}\to1-x .\qedhere
\]
\end{proof}

\begin{corollary}[Independent draws]
\label{cor:draws}
Let a loop hold the best of its versions, let each version cost the same number of checks, and let their accuracies be independent draws from a distribution on $[0,1]$ in the domain of attraction of an extreme-value law with index $\gamma$. Then $\gamma\le0$ and $\ln n^*/\ln B\to1/(1-\gamma)$.
\end{corollary}

A bandit with infinitely many arms has the same exponent if $\gamma\ge-1$ \citep{berry1997bandit,wang2008algorithms}.

\begin{proof}
Let $m$ be the number of checks per version, $F$ the distribution function of the accuracies and $M_k$ the best of $k$ draws. After $n$ checks the loop has $k=1+n/m$ versions, the first of which is the initial version. The formula $r(k)=\int_0^1(1-F(x)^k)\,dx$ gives $\Ex M_k$ for integers $k$ and extends it to all real $k\ge1$. A distribution in the domain of attraction of an extreme-value law is not concentrated on one point, so the derivative $r'(k)=\int_0^1F(x)^k\,|\ln F(x)|\,dx$ is continuous, positive and decreasing. So $q(n)=r(1+n/m)$ satisfies the assumptions of \cref{thm:growth}, and by its part (b) it is enough to show $\ln r'(k)/\ln k\to\gamma-1$.

Let $u(t)$ be the quantile of $F$ at level $1-1/t$. Membership in the domain of attraction means that there is a positive function $a$, regularly varying with index $\gamma$, such that $(u(tx)-u(t))/a(t)\to(x^\gamma-1)/\gamma$ for all $x>0$, where the limit is $\ln x$ if $\gamma=0$ \citep{dehaan2006extreme}. For $\gamma>0$ the distribution would be unbounded, so $\gamma\le0$. Its moments converge as well \citep{pickands1968moment}, which gives $(\Ex M_k-u(k))/a(k)\to c$ with $c=(\Gamma(1-\gamma)-1)/\gamma$, or Euler's constant if $\gamma=0$. With $a(2k)/a(k)\to2^\gamma$ we get
\[
\frac{\Ex M_{2k}-\Ex M_k}{a(k)}\;\to\;2^\gamma c+\frac{2^\gamma-1}\gamma-c=\Gamma(1-\gamma)\,\frac{2^\gamma-1}\gamma>0 ,
\]
and $\ln2$ if $\gamma=0$. Since $\ln a(k)/\ln k\to\gamma$ \citep{bingham1987regular}, the differences $\Delta_k=\Ex M_{2k}-\Ex M_k$ satisfy $\ln\Delta_k/\ln k\to\gamma$. By concavity $k\,r'(2k)\le\Delta_k\le k\,r'(k)$. The right inequality gives $\liminf\ln r'(k)/\ln k\ge\gamma-1$ and the left one $\limsup\ln r'(k)/\ln k\le\gamma-1$ along even integers. Since $r'$ is monotone, both hold for all real $k$.
\end{proof}

A loop makes a whole number of candidates. Since $\ln V$ is strictly concave, the best whole number is one of the two next to the best real one, and the limit is the same. A loop can also be close to finished. If the largest possible accuracy has a positive probability $p<1$, then $F\le1-p$ below it, so $r'(k)\le(1-p)^{k-1}\int F\,|\ln F|$ falls exponentially. This is the case $\beta=\infty$, in which the best share vanishes as the total budget grows.

\subsection{A constant share has the best guarantee (\cref{thm:minimax})}

For $\varepsilon\ge0$ let $\xi(\varepsilon)=\varepsilon/(1+\varepsilon)$ and $f_\varepsilon(x)=(1-x)\,x^\varepsilon$ on $[0,1]$, with $0^0=1$. The function $f_\varepsilon$ increases up to $\xi(\varepsilon)$ and decreases afterwards, and its maximum is $e^{-H(\varepsilon)}$ with $H(\varepsilon)=(1+\varepsilon)\ln(1+\varepsilon)-\varepsilon\ln\varepsilon$ and $0\ln0=0$. Let $\varphi_\varepsilon=e^{H(\varepsilon)}f_\varepsilon\le1$. If accuracy is a multiple of the power law $n^\varepsilon$, a share $x$ gives the fraction $\varphi_\varepsilon(x)$ of the best number of correct answers. Write $x_1=\xi(\varepsilon_1)$, $x_2=\xi(\varepsilon_2)$, $\varphi_1=\varphi_{\varepsilon_1}$ and $\varphi_2=\varphi_{\varepsilon_2}$.

Since $H'(\varepsilon)=-\ln\xi(\varepsilon)$ for $\varepsilon>0$, the share $x_0$ of the theorem satisfies
\begin{equation}
\label{eq:slope}
-\ln x_0=\frac{H(\varepsilon_2)-H(\varepsilon_1)}{\varepsilon_2-\varepsilon_1},\qquad\text{so that}\qquad\ln\frac{\varphi_1(x)}{\varphi_2(x)}=(\varepsilon_2-\varepsilon_1)\ln\frac{x_0}x .
\end{equation}
Hence $\varphi_1(x_0)=\varphi_2(x_0)$, and the common value is $G$. Since $\xi$ is strictly increasing, its geometric mean satisfies $x_1<x_0<x_2$. It follows that
\begin{equation}
\label{eq:cross}
\varphi_1(x)\le G\ \text{ for }x\ge x_0,\qquad\varphi_2(x)\le G\ \text{ for }x\le x_0 .
\end{equation}

\begin{proof}[Proof of part (a)]
Let $n_1/B\le x<1$, $x>0$, and let $n=yB$ with $0<y<1$. If $y\ge x$, the upper bound of the class gives $q(yB)\le q(xB)\,(y/x)^{\varepsilon_2}$, and therefore $V(yB)\le V(xB)\,f_{\varepsilon_2}(y)/f_{\varepsilon_2}(x)\le V(xB)/\varphi_2(x)$. If $n_1/B\le y\le x$, the lower bound gives $q(yB)\le q(xB)\,(y/x)^{\varepsilon_1}$, and in the same way $V(yB)\le V(xB)/\varphi_1(x)$. It remains to compare with $n<n_1$, which happens only if $\varepsilon_1>0$. Since $n_1/B=e^{-H(\varepsilon_1)/\varepsilon_1}$ and $q$ does not decrease,
\[
V(n)\le B\,q(n_1)\le B\,q(xB)\Bigl(\frac{n_1}{xB}\Bigr)^{\varepsilon_1}=\frac{V(xB)}{(1-x)\,x^{\varepsilon_1}e^{H(\varepsilon_1)}}=\frac{V(xB)}{\varphi_1(x)} .
\]
So
\begin{equation}
\label{eq:any}
V(xB)\;\ge\;\min\{\varphi_1(x),\varphi_2(x)\}\,\sup_nV(n)\qquad\text{for every share }x\ge n_1/B .
\end{equation}
By \cref{eq:slope} the minimum is $\varphi_2(x)$ for $x\le x_0$ and $\varphi_1(x)$ for $x\ge x_0$. Since $\varphi_2$ increases up to $x_2>x_0$ and $\varphi_1$ decreases after $x_1<x_0$, it is largest at $x_0$, where it is $G$. The share $x_0$ is allowed, because $x_0>x_1=n_1(1+\varepsilon_1)^{1/\varepsilon_1}/B>n_1/B$ if $\varepsilon_1>0$. Moreover, $H$ is concave with $H(0)=0$, because $H'$ decreases. For $\varepsilon_1>0$ its slope between $\varepsilon_1$ and $\varepsilon_2$ is therefore at most $H(\varepsilon_1)/\varepsilon_1$. By \cref{eq:slope} this means $\varepsilon_1\ln x_0+H(\varepsilon_1)\ge0$, so $G=(1-x_0)\,e^{\varepsilon_1\ln x_0+H(\varepsilon_1)}\ge1-x_0$. For $\varepsilon_1=0$ the two sides are equal.
\end{proof}

\begin{proof}[Proof of part (b)]
Let $B=1$, and let $\varepsilon_1>0$ first. For $i=1,2$ let
\[
q_i(t)=t^{\varepsilon_2}\ \text{ for }t\le x_i,\qquad q_i(t)=x_i^{\varepsilon_2-\varepsilon_1}\,t^{\varepsilon_1}\ \text{ for }t>x_i,\qquad V_i(t)=(1-t)\,q_i(t).
\]
The elasticity of $q_i$ is $\varepsilon_2$ up to $x_i$ and $\varepsilon_1$ afterwards, and its slope falls at $x_i$. So $q_i$ is concave and in $\mathcal Q$. Since $x_1<x_2$, $V_i$ increases up to $x_i$ and decreases afterwards. On $[x_1,x_2]$ the amount $t$ therefore gives the fraction $V_i(t)/V_i(x_i)=\varphi_i(t)$ of the best number of correct answers.

\emph{Two loops.} In the first loop every run has the accuracy $q_1(t)$. In the second loop a run has the accuracy $q_1(t)$ until a random time $T$, its breakthrough. Let $K=(1-x_2)\,x_2^{\varepsilon_1}$. From $T$ on, the accuracy is $K/(1-t)$ up to $x_2$ and $t^{\varepsilon_1}$ afterwards. No breakthrough comes before $x_1$ or after $x_2$, and
\[
F(t)=\Pro(T\le t)=\frac{V_2(t)-V_1(t)}{K-V_1(t)}\qquad(x_1\le t\le x_2).
\]
This is a distribution function: $K>V_2(x_2)\ge V_2(t)\ge V_1(t)$, so $1-F=(K-V_2)/(K-V_1)$ is positive. It is one at $x_1$ and does not rise, because $V_2$ increases and $V_1$ decreases on $[x_1,x_2]$. With the remaining probability a run has no breakthrough.

Accuracy never falls within a run and is at most one. At $T$ it rises, because $K>V_1(T)$, and afterwards both expressions increase and agree at $x_2$. The average curve of the second loop is $q_2$: up to $x_1$ both curves are $t^{\varepsilon_2}$, on $[x_1,x_2]$ stopping at $t$ gives $(1-F)V_1+FK=V_2$ correct answers on average, and after $x_2$ the accuracy of every run grows by the factor $(t/x_2)^{\varepsilon_1}$, as $q_2$ does.

\emph{The bound.} Let everything else that a rule sees follow the same distribution in the two loops, independently of $T$. Fix all of this and the random numbers of the rule, and let $Y$ be the amount at which it stops on the first loop. If it never stops, it gives no correct answers. On the second loop it stops at $Y$ too if $T>Y$. If $T\le Y$, it gives at most $K$ correct answers, because after the breakthrough every stop up to $x_2$ gives $K$ and later stops give fewer. For $x_1\le Y\le x_2$ the rule thus gives $V_1(Y)$ correct answers on the first loop and on average at most $(1-F(Y))V_1(Y)+F(Y)K=V_2(Y)$ on the second. For $Y<x_1$ or $Y>x_2$ these bounds still hold with the nearer of $x_1$ and $x_2$ in the place of $Y$. So we may take $x_1\le Y\le x_2$, and the rule gives at most the fractions $\Ex\varphi_1(Y)$ and $\Ex\varphi_2(Y)$, where the mean is over everything that we fixed.

For $0\le\varepsilon\le1$ the second derivative $f_\varepsilon''(x)=-\varepsilon(1-\varepsilon)\,x^{\varepsilon-2}-\varepsilon(1+\varepsilon)\,x^{\varepsilon-1}$ is at most zero on $(0,1)$, so $\varphi_i$ is concave and $\Ex\varphi_i(Y)\le\varphi_i(\Ex Y)$. By \cref{eq:cross}, $\varphi_1(\Ex Y)$ or $\varphi_2(\Ex Y)$ is at most $G$. So the rule guarantees at most $G$.

For $\varepsilon_1=0$ take a small $\delta>0$ in the place of $\varepsilon_1$. The two average curves are in $\mathcal Q$, and the bound tends to $G$ as $\delta\to0$.
\end{proof}

\textbf{Rules that see the average curve.} If $q$ may also become steeper, no deterministic rule guarantees more than $G$ on loops whose average accuracy is in $\mathcal Q$ either, even if it sees $q$ itself up to the present.

\begin{proof}
For small $\theta>0$ let $p_1(n)=\max(n,\theta B)^{\varepsilon_1}$. This curve starts above zero, stays level up to $\theta B$ and is in $\mathcal Q$ if $\theta B\le n_1$ or $\varepsilon_1=0$. We also take $\theta<x_0$ and $\theta^{\varepsilon_2}e^{H(\varepsilon_2)}\le G$. Since $p_1(n)\ge n^{\varepsilon_1}$, the best number of correct answers on $p_1$ is at least the one on $n^{\varepsilon_1}$.

Take a deterministic rule that sees $q(s)$ for all $s$ up to the present amount $n$, and the accuracy of the initial version if $n=0$. Run it on $p_1$ and let it stop at the share $y$. If it never stops, it gives no correct answers. If $y\ge x_0$, it gives at most the fraction $\varphi_1(y)\le G$ by \cref{eq:cross}. If $y<x_0$, let $z=\max(y,\theta)$, and let $q_2$ agree with $p_1$ up to $zB$ and be $p_1(zB)\,(n/(zB))^{\varepsilon_2}$ from there on. Then $q_2\in\mathcal Q$, and the rule stops at $yB$ on $q_2$ too, because it has seen the same accuracies. Since $x_2>x_0>z$, the best fixed number of checks on $q_2$ gives at least $V(x_2B)=B\,p_1(zB)\,z^{-\varepsilon_2}e^{-H(\varepsilon_2)}$, and the rule gives $B\,(1-y)\,p_1(zB)$. If $y\ge\theta$, this is at most the fraction $\varphi_2(y)\le G$. If $y<\theta$, it is at most the fraction $\theta^{\varepsilon_2}e^{H(\varepsilon_2)}\le G$.
\end{proof}

The curve $q_2$ in this proof becomes steeper after $zB$. If curves of this kind are excluded and $q$ is concave, a rule that sees $q$ itself and its slope can stop at the first $n$ with $(B-n)\,q'(n)\le q(n)$, which is $n^*$ by \cref{thm:share}a. So part (b) and this result concern different rules: a rule in part (b) sees one run but not the average curve $q$, and a rule here sees $q$. The result does not cover rules that see $q$ and also draw at random.

The bound in part (b) does not need extreme accuracies. All accuracies in its proof may be multiplied by the same constant below one. Up to $n_1$ its two average curves may also follow their common tangent at $n_1$. They then start at the fraction $1-\varepsilon_2$ of their value at $n_1$ and, for $\varepsilon_2<1$, not at zero.

The share $x_0$ is the only one that guarantees $G$, because $\varphi_1$ falls strictly after $x_1$ and $\varphi_2$ rises strictly up to $x_2$. By the proof of \cref{thm:share}c, $-\ln\varphi_\varepsilon(x)=(1+\varepsilon)\,D(\xi(\varepsilon)\Vert x)$. So $x_0$ is the share at which the losses at the two ends of the range are equal, $(1+\varepsilon_1)\,D(x_1\Vert x_0)=(1+\varepsilon_2)\,D(x_2\Vert x_0)$.

The guarantee also holds on average over any mix of loops, against the best number of checks for each one. The next statement needs only the two sides of the stop.

\begin{corollary}[The share bounds the loss]
\label{cor:price}
Let $\varepsilon>0$ and $0\le\rho<1$, and let a loop stop with a share $x<1$ of its calls spent, where $x\ge\varepsilon\,(1+\varepsilon)^{-1-1/\varepsilon}$. If $q(xB)\ge(1-\rho)\,q(n)$ for all $n\le xB$ and $q(n)\le q(xB)\,(n/xB)^{\varepsilon}$ for all $n\ge xB$, then
\[
V(xB)\;\ge\;(1-x)\,(1-\rho)\,\sup_nV(n) .
\]
\end{corollary}

\begin{proof}[Proof of \cref{cor:price}]
For $n\le xB$ we have $V(n)\le B\,q(n)\le B\,q(xB)/(1-\rho)=V(xB)/((1-x)(1-\rho))$. For $n\ge xB$ the first step in the proof of part (a), with $\varepsilon$ in the place of $\varepsilon_2$, gives $V(n)\le V(xB)/\varphi_\varepsilon(x)$. Here $\varphi_\varepsilon(x)=(1-x)\,x^\varepsilon e^{H(\varepsilon)}\ge1-x$, because $\ln x\ge\ln\varepsilon-(1+\frac1\varepsilon)\ln(1+\varepsilon)=-H(\varepsilon)/\varepsilon$.
\end{proof}

\textbf{Where the range is needed.} The class $\mathcal Q$ bounds the elasticity only from $n_1$ on, which is \val{0.8}{minimax.all.from}\% of all calls for the range from \val{2.2}{minimax.all.low}\% to \val{10.2}{minimax.all.high}\%. Below $n_1$ accuracy only has to be nondecreasing, so a loop may start at any accuracy and learn quickly in its first checks.

\textbf{Loops that may be finished.} For $\varepsilon_1=0$ the accuracy may stay the same for any number of checks. Then $x_0=\varepsilon_2(1+\varepsilon_2)^{-1-1/\varepsilon_2}$ and $G=1-x_0$, as in \cref{cor:price} with $\rho=0$. If all we know about a loop is that its elasticity is never above \val{10.2}{minimax.all.high}\%, the minimax share is \val{3.6}{price.all.share}\%, and it loses at most what it spends.

\textbf{Whole rounds.} A loop stops at the end of a round. If the last round has $c$ checks, the share spent is $x'$ with $x_0\le x'\le x_0+c/B$, and by \cref{eq:slope,eq:any} the loop keeps at least the fraction $\varphi_1(x')\ge G\,(1-x')/(1-x_0)$. So the guarantee falls by at most the factor $1-c/((1-x_0)B)$.

\section{Runs and protocol}
\label{app:data}

\textbf{Checks.} A check is one attempt of the task model at one labelled question that the loop uses to choose its versions. This includes the attempts that score the initial version, every candidate and, where the acceptance criterion asks for them, the questions that confirm a change. The questions on which we measure the accuracy $q_t$ are not counted. The calls that write the candidates are counted separately in \cref{app:editor}.

\textbf{Public runs.} The 650 public runs are all runs released by \citet{hu2026winners} that select on a fixed set of labelled questions, apart from runs that select on the test questions themselves and 14 runs without outcomes for their final version. The tasks are TREC \citep{li2002learning}, Banking77 \citep{casanueva2020banking} and GSM8K \citep{cobbe2021gsm8k}, and the task models are Qwen2.5 1.5B and 7B \citep{qwen2024qwen25} and Qwen3.5 4B \citep{qwen2026qwen35}. A run is a design run if the first byte of the SHA-256 hash of its name is even, which gives \val{317}{design.runs} design runs and \val{333}{public.runs} public test runs. The split is by run, so \val{43}{look.shared.both} of the \val{45}{look.shared.test} sets of questions behind the public test runs also occur in design runs. The share does not hang on any one set. If the design runs with one of their \val{47}{look.leave.sets} sets are left out, 4\% stays the best share of \cref{tab:shares} in \val{42}{look.leave.four} cases and 3\% is the best in the other \val{five}{look.leave.three}. A run has 20 or 25 rounds, and \val{79}{proposals.four}\% of the rounds score four candidates. The selection set has 16 to 256 questions. In \val{606}{prompt.same_model} of the 650 runs one model is both task model and proposer model (the model that writes the candidates). In \val{149}{public.greedy} of the public test runs a candidate is accepted if it scores higher. In the others it must meet a stricter acceptance criterion (\cref{tab:groups}). Every version that a run held was measured on 600 questions outside the data of the run.

\textbf{Our greedy runs.} Our \val{32}{gpu.runs} greedy runs accept a candidate if it scores higher. The task model and proposer model are Qwen2.5 1.5B, the tasks are TREC and Banking77, and the selection sets have 16 and 64 questions, with eight seeds each. Every round proposes up to four new candidates and every run has 25 rounds. They ran on one H100 with vLLM \citep{kwon2023vllm}, and every version held was measured on 600 other questions.

\textbf{GEPA.} The release of \citet{hu2026winners} also contains runs of GEPA \citep{agrawal2026gepa} with Qwen3.5 4B as task model and Qwen3.8 27B \citep{qwen2026qwen38} as proposer model. We use the \val{37}{gepa.runs} runs with a complete record, \val{21}{gepa.task.trec} on TREC, \val{15}{gepa.task.banking77} on Banking77 and \val{one}{gepa.task.gsm8k} on GSM8K, with selection sets of \val{16}{gepa.n_min} to \val{256}{gepa.n_max} questions (GEPA's validation sets) and improvement limits of 3{,}000 or 4{,}000 calls. A round is one new candidate. The logs give the number of calls when a candidate is found, and we add the selection-set questions on which it is then scored. The version held is the one with the highest selection score, and its accuracy comes from 600 test questions. In \val{nine}{gepa.missing} runs a version that was held for some time was never measured on the test questions, and we give it the mean accuracy of the versions held before and after it. With the values that are worst for the 4\% rule instead, its lead over the full-run baseline on GEPA is \val{12.5}{gepa.worst_vs_full}. Of the 37 runs, \val{23}{gepa.scratch} start from a prompt of one sentence and \val{14}{gepa.optimized} from a prompt that an earlier GEPA run had already optimized. Another \val{38}{gepa_all.cut} runs exist only as copies that end at an improvement limit. \Cref{app:gepa} reports the results without the runs from an optimized prompt and with the copies.

\textbf{HyperAgents.} We use the \val{64}{hyper.runs} of the 71 runs released by \citet{zhang2026hyperagents} that score versions on grading olympiad proofs (\val{29}{hyper.imo} runs) or reviewing papers (\val{35}{hyper.review} runs) with as many held-out questions (the study's validation questions) as training questions. There are 100 of each in 44 runs and 10 of each in 20 runs. The agent rewrites itself with Claude Sonnet 4.5 \citep{anthropic2025sonnet45}, and it works with o4-mini \citep{openai2025o4mini} when it grades proofs and with GPT-4o \citep{openai2024gpt4o} when it reviews papers. A round is one new version of the agent. The replay starts at the first version that was scored on all training questions. The version held is the one with the highest training score among these versions, and its accuracy is its score on the held-out questions. As for the other runs, the questions that choose the version count as checks, which are the training questions here, and those that measure the accuracy do not. The released code also looks at held-out accuracy when it picks the version to modify next. The runs belong to several experiments of the original study. Besides the full system they include ablations, for example with a fixed rewriting agent or without an open-ended archive, runs of the Darwin G\"odel Machine \citep{zhang2025dgm} on these tasks, and transfer runs. We use all of them as logged runs, and their average does not measure the published system.

\textbf{Long runs.} The \val{40}{long.runs} long runs use the instruction-tuned \ministral{} and \smollm{}, each as task model and as proposer model, on TREC and MMLU-Pro. Each of these four task--model pairs has \val{ten}{long.seeds} runs, and every run of a pair has its own selection set of 64 questions, which both models share. The initial prompt is \emph{Classify the question.} on TREC and \emph{Answer the multiple-choice question. Return only its option letter.} on MMLU-Pro. In each of \val{160}{long.rounds} rounds the proposer model sees up to four current errors and writes four different candidates of one line at temperature \val{0.9}{long.setup.temperature}. The best of them is accepted if it scores higher than the version held. The task model answers without sampling, with up to \val{48}{long.setup.tokens.trec} tokens on TREC and \val{12}{long.setup.tokens.mmlu} on MMLU-Pro, and an answer that reaches this limit is scored as it is. After round $t$ a run has spent $64+256\,t$ checks, which makes \val{41{,}024}{long.checks_run} at the end. Only one run spends less, because \val{three}{long.missing} of its rounds have one fewer candidate. A share of 4\% of 262{,}144 calls is spent after round \val{41}{long.stop_round}. The runs held \val{198}{long.versions} different versions, and each was measured on \val{3{,}000}{long.held_out} other questions of its task after all runs had ended. They ran on one H100 with vLLM.

\textbf{Order of the analysis.} The four total budgets, the split into design and test runs and a first stopping rule were written down before any test run was evaluated. The first rule compared the checks since the last accepted candidate with the value of one more improvement of the usual size. It was tested against the no-improvement baseline, the full-run baseline, five stalled rounds and two tuned rules on the public test runs, our greedy runs and HyperAgents. Everything else came later. The first comparison in \cref{sec:facts} showed that the time since the last accepted candidate, on which the first rule relies, does not predict the next gain, and this led to the constant-share rule. Its 4\% was set on the design runs alone, but the form of the rule was chosen after the test runs had been evaluated with other rules. GEPA, the remaining rules and the replicate comparison were also added at that stage. The first rule is one of the \val{seven}{count.level} rules that are level with the 4\% rule and not in \cref{tab:rules}, and it is the one that is ahead on the long runs (\cref{sec:results}). In the first plan, HyperAgents also paid for its held-out questions. We now count checks in the same way for all runs, which halves the cost of a HyperAgents round. \Cref{tab:counts} gives the main results under the first count as well.

The long runs were made to test the finished rule. Before any of them ran, we fixed the comparison of the 4\% rule with the full-run baseline at 262{,}144 calls, and a grid of \val{seven}{long.plan.shares} shares from zero to \val{15}{long.plan.max}\% at \val{65{,}536}{long.workload.65k}, \val{131{,}072}{long.workload.131k} and 262{,}144 calls. The evaluation on new models first had four tasks, and we cut it to TREC and MMLU-Pro when one run was complete and nothing had been measured on test questions. The comparison with the other rules, at the settings that serve all total budgets, was fixed after the runs had ended and before any version was measured on the test questions. The replicate runs, stalled rounds, elasticities and best shares of the long runs were looked at afterwards. The formula of the elasticity-based share was part of this paper before the long runs were evaluated. We tested it on all sets of runs last, when all other results were known.

\textbf{Intervals.} All intervals are percentile intervals from paired bootstrap draws, 10{,}000 for the comparison of rules and 2{,}000 for the measurements in \cref{sec:facts}. Runs that share a task and a seed share their questions and are drawn together, which gives \val{45}{public.groups} groups of public test runs, \val{16}{gpu.groups} of our greedy runs and \val{21}{gepa.groups} of GEPA runs. HyperAgents runs are drawn one by one. For averages over the four test sets, each set is drawn separately and gets the same weight. For the long runs, every draw takes new test questions and new selection sets for each task, the same for both models. The no-improvement baseline is not charged for scoring the initial version. All results are computed from unrounded values, so the last digit can differ from what the printed inputs give.

\section{Rules in the comparison}
\label{app:rules}

All rules see the same log and stop at the end of a round. Below, $s_t$ is the selection score of the version held after round $t$, and progress is an accepted candidate.

\subsection{Rules that ignore the total budget}

\textbf{Published settings.} \emph{Five stalled rounds} stops after five rounds in a row without an accepted candidate. AFlow \citep{zhang2025aflow} stops when the mean of its three best scores has stayed the same for five rounds in a row, and \emph{top three scores the same for five rounds} is this test with the settings of the released code. \emph{Adaptive patience} is the early-stopping rule of the AutoGluon software \citep{erickson2020autogluon}, which has been part of it since version 0.4.0 \citep{autogluon2022software}. The rule stops when the stall time reaches $0.3\,\tau+10$, rounded, where $\tau$ is the round of the last accepted candidate. \emph{Sequential test on the gain} is the test of \citet{yin2026enough}. It bets against the hypothesis that a round still gains one point on average, stops when the bets have grown 20-fold, and returns the version from before the estimated end of progress. The test needs the questions won and lost in every round. For the public runs and our greedy runs they are in the logs. For GEPA and HyperAgents only scores are logged, and we set the number of questions on which two versions disagree to 0.44 of what independent answers would give, as measured on the design runs. The \emph{secretary rule} \citep{ferguson1989who,bruss2000sum} lets the loop run for the fraction $1/e$ of its own improvement limit and stops at the next accepted candidate.

\textbf{Tuned settings.} For each of the other rules, \cref{tab:settings} lists the setting with the most correct answers on the \val{317}{design.runs} design runs, once for all total budgets together and once for each total budget, and the setting whose largest loss at any total budget is smallest. \emph{Number of rounds} and \emph{number of checks} are fixed improvement limits, as in most published loops. \emph{Patience} is a number of rounds, or of checks, without progress. With \emph{growing patience} \citep{bengio2012practical} a loop whose last accepted candidate came after $n$ checks may go on until $fn$ checks. The \emph{score threshold} follows \citet{hammar2026optimal} and stops as soon as the selection score reaches a fixed value.

\begin{table}[h!]
\centering\small
\caption{\textbf{Settings of the tuned rules,} chosen on the design runs. The first two settings serve all total budgets. One has the best average and the other the smallest loss at its worst total budget. The loss is the largest one on the test runs, in per cent. With these safest settings the rules that ignore the total budget still lose \val{3.5}{safe.min_worst}\% to \val{9.4}{safe.max_worst}\%.}
\label{tab:settings}
\setlength{\tabcolsep}{5pt}
\begin{tabular}{@{}l c cc cccccc@{}}
\toprule
 & Best & \multicolumn{2}{c}{Smallest worst loss} & \multicolumn{6}{c}{Best average at one total budget} \\
\cmidrule(lr){3-4}\cmidrule(l){5-10}
Rule & average & Setting & Loss (\%) & 8{,}192 & 16{,}384 & 32{,}768 & 65{,}536 & 131{,}072 & 262{,}144 \\
\midrule
Number of rounds & 6 & 2 & 8.0 & 1 & 2 & 3 & 6 & 6 & 19 \\
Number of checks & 2{,}435 & 861 & 3.5 & 304 & 609 & 1{,}218 & 2{,}435 & 2{,}435 & 6{,}889 \\
Patience in rounds & 3 & 1 & 9.4 & 1 & 1 & 2 & 3 & 6 & 18 \\
Patience in checks & 1{,}024 & 256 & 4.3 & 256 & 362 & 724 & 1{,}024 & 2{,}048 & 4{,}096 \\
Growing patience, factor $f$ & 1.5 & 1.25 & 6.8 & 1.25 & 1.25 & 1.25 & 1.5 & 3 & 16 \\
Score threshold & 0.35 & 0.35 & 7.3 & 0.25 & 0.25 & 0.35 & 0.35 & 0.55 & 0.7 \\
Learning curve, $T_{\min}$ and $M$ & 1, 3 & 1, 1 & 7.8 & 1, 1 & 2, 1 & 3, 1 & 3, 1 & 1, 5 & 10, 5 \\
\bottomrule
\end{tabular}

\end{table}

\subsection{Rules that use the total budget}

\emph{First repaid improvement} stops at the first round after which the improved version gives at least as many correct answers on the remaining calls as the initial version would give on all calls, $(B-C_t)\,s_t\ge B\,s_0$ with $s_t>s_0$, an idea of \citet{fekry2020tune}. \emph{Average pace} follows \citet{charnov1976optimal} and stops when gains at the average pace of the whole run no longer repay a check, $(B-C_t)\,\frac L{L+29}\,(s_t-s_0+\frac1L)<(C_t-C_0)\,s_t$. The factor $L/(L+29)$ discounts a reported gain for the luck in a selected score, and 29 is the least-squares fit of real against reported gains on the design runs. The \emph{learning curve rule} \citep{domhan2015speeding,li2026evolutionary} fits a convex mixture of exponential, power, stretched exponential, and hyperbolic curves to the best score so far. The rule predicts the next round and stops once its gain on the remaining calls has been below its cost $M$ consecutive times, after at least $T_{\min}$ rounds. \citet{li2026evolutionary} charge a fixed price per evaluation. Here the remaining deployment sets the price.

The \emph{best stop in hindsight} takes the round with the most correct answers for each run and total budget, or no improvement if that is better.

\section{Further results}
\label{app:further}

\subsection{Each set of runs}

\Cref{tab:kinds} compares the no-improvement baseline, the full-run baseline and the 4\% rule at every total budget, and \cref{tab:leads} gives the lead of the 4\% rule over the rules of \cref{tab:rules} for each set of runs. \Cref{tab:groups} splits the runs by task, task model, acceptance criterion and selection-set size. The 4\% rule is level with the full-run baseline or ahead of it in every group. It helps runs with large selection sets most, because each of their rounds is expensive. Public test runs with a selection set of 256 questions give \val{375.3}{group.n.256.full} correct answers per 1{,}000 calls with the full-run baseline, fewer than the \val{433.0}{group.n.256.never} of the no-improvement baseline, and \val{490.0}{group.n.256.share4} with the 4\% rule. The curve in \cref{fig:idea} joins the averages at \val{21}{idea.points} shares from \val{0.25}{idea.first}\% to 100\% of all calls and the value of the no-improvement baseline. At its total budget of \val{16{,}384}{idea.B} calls, the versions held at the end of the runs are on average \val{46.5}{idea.full.held}\% accurate, and those held after 4\% of the calls \val{44.6}{idea.share4.held}\%. Correct answers are averaged run by run, so they are not the product of such averages. On average over the four main total budgets the rule keeps \val{93}{share4.kept}\% of the accuracy that the full-run baseline gains.

\begin{table}[h!]
\centering\small
\caption{\textbf{Every set of runs at every total budget.} Correct answers per 1{,}000 calls and the accuracy of the version used in deployment, which is averaged over the four total budgets for the 4\% rule. Brackets hold 95\% intervals.}
\label{tab:kinds}
\begin{tabular}{@{}ll cccc c@{}}
\toprule
& & \multicolumn{4}{c}{Total budget $B$} & \\
\cmidrule(lr){3-6}
Set & Rule & 32{,}768 & 65{,}536 & 131{,}072 & 262{,}144 & Accuracy (\%) \\
\midrule
Public test runs & No improvement & 369.7 & 369.7 & 369.7 & 369.7 & 37.0 \\
 & Full run & 356.1 & 402.4 & 425.6 & 437.2 & 44.9 \\
 & 4\% rule & 415.3 & 426.0 & 433.0 & 439.3 & 44.3 \\
 & Lead over the full run & $+$59.2 & $+$23.6 & $+$7.4 & $+$2.1 & \\[-1pt]
 & & {[44.6, 76.5]} & {[16.8, 31.3]} & {[4.4, 10.7]} & {[1.1, 3.3]} & \\
 & Checks used (\% of the full run) & 23 & 38 & 62 & 77 & \\\addlinespace[3pt]
Our greedy runs & No improvement & 260.8 & 260.8 & 260.8 & 260.8 & 26.1 \\
 & Full run & 302.8 & 321.0 & 330.2 & 334.7 & 33.9 \\
 & 4\% rule & 317.5 & 325.9 & 330.1 & 334.7 & 33.6 \\
 & Lead over the full run & $+$14.7 & $+$4.8 & $-$0.1 & 0.0 & \\[-1pt]
 & & {[0.6, 26.4]} & {[$-$1.9, 12.0]} & {[$-$1.5, 0.8]} & {[0.0, 0.0]} & \\
 & Checks used (\% of the full run) & 40 & 60 & 93 & 100 & \\\addlinespace[3pt]
GEPA & No improvement & 614.0 & 614.0 & 614.0 & 614.0 & 61.4 \\
 & Full run & 609.8 & 648.3 & 667.5 & 677.1 & 68.7 \\
 & 4\% rule & 653.9 & 658.8 & 667.5 & 677.1 & 68.6 \\
 & Lead over the full run & $+$44.1 & $+$10.5 & 0.0 & 0.0 & \\[-1pt]
 & & {[37.6, 50.3]} & {[7.7, 13.5]} & {[0.0, 0.0]} & {[0.0, 0.0]} & \\
 & Checks used (\% of the full run) & 39 & 73 & 100 & 100 & \\\addlinespace[3pt]
HyperAgents & No improvement & 260.0 & 260.0 & 260.0 & 260.0 & 26.0 \\
 & Full run & 297.0 & 340.3 & 361.9 & 372.8 & 38.4 \\
 & 4\% rule & 340.9 & 352.4 & 363.1 & 373.1 & 36.9 \\
 & Lead over the full run & $+$43.9 & $+$12.1 & $+$1.2 & $+$0.3 & \\[-1pt]
 & & {[23.7, 67.3]} & {[$-$0.5, 25.2]} & {[$-$8.8, 9.9]} & {[$-$3.0, 3.2]} & \\
 & Checks used (\% of the full run) & 22 & 37 & 59 & 83 & \\
\bottomrule
\end{tabular}

\end{table}

\begin{table}[h!]
\centering\small
\caption{\textbf{Lead of the 4\% rule for each set of runs.} Correct answers per 1{,}000 calls, averaged over the four total budgets, with 95\% intervals. Rules with a free constant have one setting for all total budgets.}
\label{tab:leads}
\begin{tabular}{@{}l llll@{}}
\toprule
Rule & \multicolumn{1}{c}{Public test runs} & \multicolumn{1}{c}{Our greedy runs} & \multicolumn{1}{c}{GEPA} & \multicolumn{1}{c}{HyperAgents} \\
\midrule
No improvement & \ld{$+$58.7}{[25.4, 87.6]} & \ld{$+$66.2}{[0.7, 130.6]} & \ld{$+$50.4}{[9.5, 90.2]} & \ld{$+$97.4}{[60.2, 139.1]} \\
Full run & \ld{$+$23.1}{[17.0, 30.3]} & \ld{$+$4.9}{[$-$0.4, 9.5]} & \ld{$+$13.7}{[11.6, 15.6]} & \ld{$+$14.4}{[4.8, 24.9]} \\
Five stalled rounds & \ld{$+$9.7}{[6.2, 13.4]} & \ld{$-$0.7}{[$-$7.2, 5.8]} & \ld{$+$6.5}{[$-$0.3, 13.8]} & \ld{$+$52.2}{[21.7, 88.5]} \\
Top three scores the same for five rounds & \ld{$+$15.5}{[11.0, 20.8]} & \ld{$-$0.9}{[$-$5.9, 3.0]} & \ld{$+$8.3}{[4.8, 11.8]} & \ld{$+$35.9}{[13.1, 64.6]} \\
Adaptive patience & \ld{$+$17.8}{[12.7, 24.0]} & \ld{$-$0.4}{[$-$5.8, 3.9]} & \ld{$+$8.0}{[4.3, 11.9]} & \ld{$+$43.9}{[16.8, 77.5]} \\
Sequential test on the gain & \ld{$+$6.2}{[4.1, 8.5]} & \ld{$+$4.2}{[$-$4.2, 16.6]} & \ld{$+$2.6}{[$-$3.1, 8.5]} & \ld{$+$11.8}{[3.8, 20.4]} \\
Secretary rule & \ld{$+$13.8}{[9.7, 19.1]} & \ld{$+$3.5}{[$-$4.5, 12.5]} & \ld{$+$2.9}{[$-$1.9, 7.3]} & \ld{$+$5.2}{[$-$3.9, 15.3]} \\
Number of rounds & \ld{$+$5.8}{[1.5, 10.5]} & \ld{$+$8.0}{[$-$4.5, 22.9]} & \ld{$+$1.4}{[$-$7.2, 10.2]} & \ld{$+$52.9}{[22.3, 89.2]} \\
Number of checks & \ld{$+$1.1}{[$-$0.2, 2.7]} & \ld{$+$0.5}{[$-$2.9, 3.6]} & \ld{$+$3.8}{[0.7, 7.2]} & \ld{$+$3.5}{[$-$1.3, 8.5]} \\
Patience in rounds & \ld{$+$8.4}{[0.7, 16.5]} & \ld{$+$4.4}{[$-$9.1, 21.1]} & \ld{$+$0.7}{[$-$5.6, 7.4]} & \ld{$+$59.0}{[27.7, 96.5]} \\
Patience in checks & \ld{$+$2.9}{[$-$1.7, 7.2]} & \ld{$+$3.0}{[$-$2.6, 10.5]} & \ld{$+$3.2}{[$-$0.9, 7.7]} & \ld{$+$10.0}{[3.6, 17.3]} \\
Growing patience & \ld{$+$8.3}{[$-$1.3, 17.3]} & \ld{$+$14.2}{[$-$7.9, 39.0]} & \ld{$+$3.4}{[$-$8.7, 16.7]} & \ld{$+$62.7}{[31.5, 99.3]} \\
Score threshold & \ld{$+$9.5}{[$-$0.5, 19.2]} & \ld{$+$5.9}{[$-$11.5, 29.3]} & \ld{$+$49.5}{[10.8, 88.3]} & \ld{$+$29.4}{[16.1, 43.3]} \\
First repaid improvement & \ld{$+$17.7}{[10.8, 24.0]} & \ld{$+$22.9}{[2.0, 44.7]} & \ld{$+$14.6}{[0.1, 31.9]} & \ld{$+$15.5}{[3.8, 27.9]} \\
Average pace & \ld{$+$5.7}{[3.1, 8.3]} & \ld{$+$3.4}{[$-$1.2, 7.1]} & \ld{$+$5.3}{[0.6, 9.5]} & \ld{$+$6.8}{[1.7, 11.6]} \\
Learning curve & \ld{$+$2.7}{[$-$2.4, 8.0]} & \ld{$-$1.5}{[$-$8.5, 5.6]} & \ld{$-$4.0}{[$-$12.1, 6.0]} & \ld{$+$53.9}{[22.6, 90.8]} \\
\bottomrule
\end{tabular}

\end{table}

\begin{table}[h!]
\centering\small
\caption{\textbf{Results by task, task model, acceptance criterion and selection-set size.} Averages over the four total budgets with 95\% intervals. Three public test runs with a further acceptance criterion and the one GEPA run on GSM8K are not listed.}
\label{tab:groups}
\begin{tabular}{@{}l r ccc ll@{}}
\toprule
& & \multicolumn{3}{c}{Correct answers per 1{,}000 calls} & \multicolumn{2}{c}{Lead of the 4\% rule} \\
\cmidrule(lr){3-5}\cmidrule(l){6-7}
& Runs & No improv. & Full run & 4\% & \multicolumn{1}{c}{over full run} & \multicolumn{1}{c}{over no improv.} \\
\midrule
\multicolumn{7}{@{}l}{\emph{Task, public test runs}} \\
TREC & 162 & 215.0 & 332.9 & 349.8 & \ld{$+$16.9}{[9.5, 30.3]} & \ld{$+$134.8}{[117.8, 152.1]} \\
Banking77 & 112 & 456.3 & 418.1 & 448.3 & \ld{$+$30.2}{[23.0, 37.6]} & \ld{$-$8.0}{[$-$16.7, 4.8]} \\
GSM8K & 59 & 630.1 & 580.1 & 606.4 & \ld{$+$26.3}{[19.0, 33.5]} & \ld{$-$23.6}{[$-$37.3, $-$10.7]} \\
\addlinespace[3pt]\multicolumn{7}{@{}l}{\emph{Task, our greedy runs}} \\
TREC & 16 & 95.0 & 289.5 & 289.5 & \ld{$+$0.1}{[$-$7.9, 6.5]} & \ld{$+$194.5}{[162.6, 226.9]} \\
Banking77 & 16 & 426.7 & 354.9 & 364.6 & \ld{$+$9.7}{[5.3, 14.9]} & \ld{$-$62.1}{[$-$84.7, $-$41.9]} \\
\addlinespace[3pt]\multicolumn{7}{@{}l}{\emph{Task, GEPA}} \\
TREC & 21 & 578.7 & 658.9 & 672.6 & \ld{$+$13.6}{[10.5, 16.6]} & \ld{$+$93.9}{[32.0, 145.8]} \\
Banking77 & 15 & 641.1 & 623.4 & 636.5 & \ld{$+$13.1}{[10.5, 15.2]} & \ld{$-$4.6}{[$-$13.7, 4.8]} \\
\addlinespace[3pt]\multicolumn{7}{@{}l}{\emph{Task, HyperAgents}} \\
IMO grading & 29 & 210.7 & 286.0 & 312.4 & \ld{$+$26.4}{[8.5, 44.5]} & \ld{$+$101.7}{[41.2, 170.1]} \\
Paper review & 35 & 300.9 & 390.2 & 394.7 & \ld{$+$4.4}{[$-$4.2, 12.5]} & \ld{$+$93.8}{[52.3, 143.9]} \\
\addlinespace[3pt]\multicolumn{7}{@{}l}{\emph{Task model, public test runs}} \\
Qwen2.5 1.5B & 232 & 332.6 & 366.2 & 380.3 & \ld{$+$14.1}{[8.5, 20.0]} & \ld{$+$47.7}{[13.4, 80.3]} \\
Qwen2.5 7B & 72 & 430.2 & 477.2 & 502.2 & \ld{$+$25.0}{[17.7, 32.8]} & \ld{$+$71.9}{[41.4, 101.6]} \\
Qwen3.5 4B & 29 & 516.0 & 539.9 & 629.9 & \ld{$+$90.0}{[65.8, 117.4]} & \ld{$+$113.9}{[47.1, 180.5]} \\
\addlinespace[3pt]\multicolumn{7}{@{}l}{\emph{Acceptance criterion, public test runs}} \\
Higher score & 149 & 387.1 & 416.4 & 459.7 & \ld{$+$43.3}{[32.6, 55.6]} & \ld{$+$72.6}{[33.0, 109.0]} \\
Confirmation on new questions & 42 & 364.3 & 412.1 & 418.6 & \ld{$+$6.5}{[2.1, 10.7]} & \ld{$+$54.3}{[19.5, 84.3]} \\
McNemar's test & 49 & 395.4 & 407.9 & 414.5 & \ld{$+$6.6}{[2.4, 10.2]} & \ld{$+$19.0}{[0.7, 38.7]} \\
Empirical Bernstein stopping & 44 & 338.0 & 395.1 & 401.7 & \ld{$+$6.6}{[2.2, 12.4]} & \ld{$+$63.6}{[$-$4.7, 113.3]} \\
Pilot test & 30 & 370.9 & 414.5 & 420.9 & \ld{$+$6.4}{[1.6, 10.4]} & \ld{$+$50.0}{[$-$0.4, 89.5]} \\
E-process & 16 & 278.2 & 317.4 & 326.3 & \ld{$+$8.9}{[4.2, 13.2]} & \ld{$+$48.1}{[0.2, 95.2]} \\
\addlinespace[3pt]\multicolumn{7}{@{}l}{\emph{Selection-set size, public test runs}} \\
16 & 131 & 383.7 & 422.9 & 423.5 & \ld{$+$0.6}{[0.0, 1.3]} & \ld{$+$39.9}{[13.8, 65.3]} \\
32 & 22 & 326.7 & 408.3 & 416.4 & \ld{$+$8.1}{[5.3, 11.8]} & \ld{$+$89.6}{[0.9, 151.1]} \\
64 & 120 & 348.8 & 405.7 & 420.1 & \ld{$+$14.4}{[9.1, 19.9]} & \ld{$+$71.3}{[33.0, 107.0]} \\
128 & 12 & 251.4 & 324.0 & 340.0 & \ld{$+$16.0}{[$-$0.5, 41.0]} & \ld{$+$88.6}{[14.6, 130.2]} \\
256 & 48 & 433.0 & 375.3 & 490.0 & \ld{$+$114.6}{[90.4, 137.8]} & \ld{$+$56.9}{[23.1, 90.3]} \\
\bottomrule
\end{tabular}

\end{table}

\subsection{Other shares and all total budgets}
\label{app:shares}

\Cref{tab:shares} varies the share. On the average of the four test sets, every share from \val{1.0}{avg.within.low}\% to \val{7.1}{avg.within.high}\% gives a number of correct answers within 1\% of that of the hindsight-optimal share. \Cref{tab:loss} gives the loss of every rule at every total budget, which \cref{tab:rules} sums up by its largest value. A negative loss means that a rule gives more correct answers than the hindsight-optimal share at this total budget. The last two columns set the largest loss of a rule and its loss per task--model pair against those of the 4\% rule. Every draw has its own best shares and its own worst total budgets. All \val{16}{worst.behind} intervals of the largest loss are above zero, and in \val{93}{worst.smallest}\% of the draws no rule with one setting loses less than the 4\% rule at its worst total budget. The best rule that is tuned for each total budget, the number of checks, spends \val{3.7}{tuned.amount_share.8k}\% of all calls at each of the four smaller total budgets, \val{1.9}{tuned.amount_share.131k}\% at 131{,}072 calls and \val{2.6}{tuned.amount_share.262k}\% at 262{,}144.

\textbf{Per pair.} For the loss per pair, the \val{17}{pair.count} task--model pairs with more than one run count alike, the long runs included (\cref{tab:fitted}). The correct answers of a rule, averaged over the four main total budgets, are compared with those of the best share of the pair, which is one of 70 shares between 0.25\% and 50\% or no improvement. For the intervals, we draw pairs. The 4\% rule loses \val{3.9}{pair.share4}\% on average, \val{1.7}{pair.share4.median}\% in the median and \val{18.8}{pair.share4.max}\% at most, on TREC with SmolLM2. In \cref{tab:fitted} it is ahead of the full-run baseline for \val{13}{pair.full.ahead} pairs with intervals above zero, drawn over groups of runs that share questions, and level for the other \val{four}{pair.full.level}.

\begin{table}[h!]
\centering\small
\caption{\textbf{Other shares.} Correct answers per 1{,}000 calls, averaged over the four main total budgets.}
\label{tab:shares}
\setlength{\tabcolsep}{4.5pt}
\begin{tabular}{@{}l ccccccccccc@{}}
\toprule
Share of all calls (\%) & 0.5 & 1 & 2 & 3 & 4 & 5 & 6 & 8 & 10 & 15 & 20 \\
\midrule
Design runs & 398.8 & 406.9 & 411.4 & 412.2 & 412.3 & 411.4 & 410.6 & 408.7 & 406.9 & 402.7 & 400.2 \\
Public test runs & 418.1 & 424.9 & 428.6 & 428.8 & 428.4 & 427.2 & 426.2 & 424.4 & 422.5 & 418.3 & 415.4 \\
Our greedy runs & 318.3 & 324.3 & 328.1 & 328.0 & 327.1 & 326.6 & 326.6 & 325.4 & 324.3 & 322.9 & 322.2 \\
GEPA & 663.4 & 671.7 & 670.6 & 667.6 & 664.3 & 661.3 & 658.7 & 655.9 & 652.9 & 650.7 & 650.7 \\
HyperAgents & 329.7 & 345.4 & 353.9 & 358.1 & 357.4 & 359.2 & 359.4 & 356.7 & 355.8 & 352.8 & 350.7 \\
\midrule
Average of the four test sets & 432.4 & 441.6 & 445.3 & 445.6 & 444.3 & 443.6 & 442.7 & 440.6 & 438.9 & 436.2 & 434.7 \\
\bottomrule
\end{tabular}

\end{table}

\begin{table}[h!]
\centering\small
\caption{\textbf{Loss at every total budget.} Correct answers lost against the hindsight-optimal share at the same total budget, in per cent, averaged over the four test sets. The last two columns give in points, with 95\% intervals, by how much the loss of a rule is above that of the 4\% rule, at the worst total budget and on average over task--model pairs.}
\label{tab:loss}
\setlength{\tabcolsep}{3.7pt}
\begin{tabular}{@{}l cccccc ll@{}}
\toprule
& \multicolumn{6}{c}{Total budget $B$} & \multicolumn{2}{c}{Loss minus that of the 4\% rule} \\
\cmidrule(lr){2-7}\cmidrule(l){8-9}
Rule & 8{,}192 & 16{,}384 & 32{,}768 & 65{,}536 & 131{,}072 & 262{,}144 & \multicolumn{1}{c}{Worst} & \multicolumn{1}{c}{Per pair} \\
\midrule
No improvement & 7.9 & 11.6 & 13.6 & 15.1 & 16.4 & 17.6 & \ld{$+$16.8}{[11.0, 21.7]} & \ld{$+$15.8}{[6.2, 26.7]} \\
Full run & 45.0 & 23.5 & 10.1 & 3.4 & 0.8 & 0.2 & \ld{$+$44.2}{[40.9, 46.8]} & \ld{$+$12.6}{[5.9, 20.5]} \\
Five stalled rounds & 16.2 & 9.0 & 5.1 & 3.8 & 3.7 & 4.3 & \ld{$+$15.4}{[13.0, 17.8]} & \ld{$+$4.3}{[1.8, 7.2]} \\
Top three scores the same for five rounds & 24.2 & 12.7 & 6.2 & 3.3 & 2.6 & 2.9 & \ld{$+$23.4}{[21.0, 25.8]} & \ld{$+$4.0}{[2.2, 5.9]} \\
Adaptive patience & 27.5 & 14.7 & 7.3 & 4.0 & 3.0 & 3.1 & \ld{$+$26.7}{[23.9, 29.5]} & \ld{$+$4.1}{[2.0, 6.3]} \\
Sequential test on the gain & 17.1 & 7.5 & 2.9 & 1.3 & 1.2 & 1.8 & \ld{$+$16.3}{[14.2, 18.4]} & \ld{$+$2.2}{[1.0, 3.7]} \\
Secretary rule & 30.2 & 14.7 & 5.6 & 1.5 & 0.2 & 0.2 & \ld{$+$29.5}{[25.9, 32.6]} & \ld{$+$7.9}{[2.6, 14.4]} \\
Number of rounds & 10.4 & 5.9 & 4.0 & 3.7 & 4.2 & 5.0 & \ld{$+$9.7}{[7.5, 11.8]} & \ld{$+$4.0}{[1.2, 7.4]} \\
Number of checks & 20.0 & 7.9 & 2.4 & 0.5 & 0.2 & 0.7 & \ld{$+$19.2}{[17.5, 20.4]} & \ld{$+$1.5}{[0.2, 3.6]} \\
Patience in rounds & 9.9 & 6.1 & 4.2 & 3.9 & 4.5 & 5.3 & \ld{$+$9.2}{[7.0, 11.4]} & \ld{$+$4.4}{[1.1, 8.1]} \\
Patience in checks & 17.1 & 7.1 & 2.5 & 1.0 & 0.9 & 1.5 & \ld{$+$16.3}{[14.4, 17.9]} & \ld{$+$2.2}{[0.1, 5.2]} \\
Growing patience & 6.5 & 5.1 & 4.5 & 4.8 & 5.6 & 6.6 & \ld{$+$5.8}{[3.9, 8.3]} & \ld{$+$4.6}{[0.6, 9.2]} \\
Score threshold & 2.5 & 3.6 & 4.2 & 5.1 & 6.2 & 7.3 & \ld{$+$6.5}{[3.5, 8.9]} & \ld{$+$6.0}{[1.7, 11.2]} \\
First repaid improvement & 17.0 & 7.3 & 4.1 & 3.6 & 4.4 & 5.4 & \ld{$+$16.2}{[12.4, 20.2]} & \ld{$+$6.1}{[2.4, 10.6]} \\
Average pace & 5.1 & 6.3 & 3.9 & 1.8 & 0.6 & 0.2 & \ld{$+$5.6}{[3.5, 6.9]} & \ld{$+$1.6}{[$-$0.4, 3.4]} \\
Learning curve & 5.9 & 4.5 & 3.3 & 2.8 & 3.1 & 3.9 & \ld{$+$5.1}{[3.2, 7.1]} & \ld{$+$2.4}{[0.2, 5.4]} \\
\rowcolor{mist}4\% rule & 0.3 & 0.2 & 0.8 & 0.5 & 0.3 & 0.1 & & \\
\addlinespace[3pt]
\multicolumn{9}{@{}l}{\emph{Setting tuned for each total budget}} \\
Number of rounds & 4.3 & 4.5 & 3.4 & 3.7 & 4.2 & 2.3 & & \\
Number of checks & 0.3 & 0.2 & 0.6 & 0.5 & 0.2 & 0.0 & & \\
Patience in rounds & 5.7 & 6.1 & 4.4 & 3.9 & 3.7 & 2.2 & & \\
Patience in checks & 2.7 & 2.0 & 1.2 & 1.0 & 0.2 & 0.1 & & \\
Growing patience & 4.6 & 4.2 & 4.2 & 4.8 & 2.7 & 0.9 & & \\
Score threshold & $-$0.2 & 2.5 & 4.2 & 5.1 & 1.0 & 0.2 & & \\
Learning curve & 3.8 & 2.9 & 2.7 & 2.8 & 2.8 & 2.7 & & \\
\bottomrule
\end{tabular}

\end{table}

\subsection{Long runs with new models}
\label{app:long}

\Cref{tab:long} gives the evaluation on new models for each task--model pair, and \cref{tab:longrules} the lead of the 4\% rule over the rules of \cref{tab:rules}. On the average of the four pairs, the other shares of this evaluation, 1\%, 2\%, 8\%, \val{12}{long.plan.second}\% and \val{15}{long.plan.max}\%, give \val{300.3}{long.share.1.262k}, \val{309.9}{long.share.2.262k}, \val{310.5}{long.share.8.262k}, \val{295.9}{long.share.12.262k} and \val{289.8}{long.share.15.262k} correct answers per 1{,}000 calls at 262{,}144 calls, against \val{316.2}{long.share4.262k} for the 4\% rule. In hindsight the best shares at the three total budgets of this evaluation are \val{0.9}{long.best.65k}\%, \val{5.1}{long.best.131k}\% and \val{4.3}{long.best.262k}\%. The runs are long enough to test the 4\% rule at every total budget up to \val{524{,}288}{long.workload.524k} calls. From 8{,}192 calls on it loses at most \val{2.8}{long.loss.worst}\% against the hindsight-optimal share of each total budget.

The pairs differ. Ministral on MMLU-Pro is the pair that improvement harms. Its held-out accuracy falls from \val{48.6}{long.mini_mmlu.q0}\% to \val{47.1}{long.mini_mmlu.q1}\% over the \val{160}{long.rounds} rounds, and the no-improvement baseline leads the 4\% rule by \val{35.8}{-long.mini_mmlu.vs_never} at 262{,}144 calls (CI \ci{25.3}{47.5}{-long.mini_mmlu.vs_never}) and by \val{32.9}{-long.mini_mmlu.vs_never.avg} on the average of the three total budgets (CI \ci{22.7}{44.5}{-long.mini_mmlu.vs_never.avg}). SmolLM2 on TREC keeps gaining, and there the 4\% rule is level with the full-run baseline at the largest total budget.

\begin{table}[h!]
\centering\small
\caption{\textbf{The evaluation on new models.} Total budget of 262{,}144 calls. Held-out accuracy at the start, after 4\% of the calls and after \val{160}{long.rounds} rounds, correct answers, and the lead of the 4\% rule with 95\% intervals. \val{Ten}{long.seeds} runs for each task--model pair.}
\label{tab:long}
\setlength{\tabcolsep}{4pt}
\begin{tabular}{@{}l ccc ccc ll@{}}
\toprule
& \multicolumn{3}{c}{Accuracy (\%)} & \multicolumn{3}{c}{Correct answers per 1{,}000 calls} & \multicolumn{2}{c}{Lead of the 4\% rule} \\
\cmidrule(lr){2-4}\cmidrule(lr){5-7}\cmidrule(l){8-9}
Task model and task & Start & At 4\% & End & No improv. & Full run & 4\% & \multicolumn{1}{c}{over full run} & \multicolumn{1}{c}{over no improv.} \\
\midrule
Ministral 14B, MMLU-Pro & 48.6 & 46.9 & 47.1 & 486.3 & 397.7 & 450.6 & \ld{$+$52.9}{[45.1, 59.9]} & \ld{$-$35.8}{[$-$47.5, $-$25.3]} \\
Ministral 14B, TREC & 45.2 & 53.9 & 55.3 & 452.0 & 466.6 & 517.3 & \ld{$+$50.7}{[30.6, 64.8]} & \ld{$+$65.3}{[34.1, 94.5]} \\
SmolLM2 1.7B, MMLU-Pro & 10.0 & 13.9 & 14.7 & 100.0 & 123.7 & 133.4 & \ld{$+$9.7}{[2.9, 16.0]} & \ld{$+$33.4}{[19.3, 47.9]} \\
SmolLM2 1.7B, TREC & 8.3 & 17.1 & 19.3 & 83.0 & 163.2 & 163.7 & \ld{$+$0.5}{[$-$24.3, 19.0]} & \ld{$+$80.7}{[40.6, 121.3]} \\
\midrule
Average & 28.0 & 33.0 & 34.1 & 280.3 & 287.8 & 316.2 & \ld{$+$28.4}{[21.5, 34.6]} & \ld{$+$35.9}{[24.4, 46.9]} \\
\bottomrule
\end{tabular}

\end{table}

\begin{table}[h!]
\centering\scriptsize
\caption{\textbf{Lead of the 4\% rule on the long runs.} Correct answers per 1{,}000 calls with 95\% intervals. The settings are those of \cref{tab:rules}. Nothing was tuned on these runs, and the elasticity-based share of a run comes from the other runs of its task--model pair. A negative lead means that the other rule is ahead.}
\label{tab:longrules}
\begin{tabular}{@{}l c llll@{}}
\toprule
& Average & \multicolumn{4}{c}{Lead of the 4\% rule, 95\% CI} \\
\cmidrule(l){3-6}
Rule & answers & \multicolumn{1}{c}{Average} & \multicolumn{1}{c}{65{,}536} & \multicolumn{1}{c}{131{,}072} & \multicolumn{1}{c}{262{,}144} \\
\midrule
No improvement & 280.3 & \ld{$+$23.3}{[12.8, 34.6]} & \ld{$+$10.9}{[$-$1.0, 23.5]} & \ld{$+$23.0}{[11.2, 35.9]} & \ld{$+$35.9}{[24.4, 46.9]} \\
Full run & 216.6 & \ld{$+$87.0}{[79.4, 94.6]} & \ld{$+$163.6}{[153.7, 174.4]} & \ld{$+$69.0}{[58.0, 79.3]} & \ld{$+$28.4}{[21.5, 34.6]} \\
Five stalled rounds & 297.6 & \ld{$+$6.0}{[0.1, 12.2]} & \ld{$-$2.0}{[$-$5.7, 2.6]} & \ld{$+$4.8}{[$-$3.5, 13.9]} & \ld{$+$15.0}{[5.4, 25.5]} \\
Top three scores the same for five rounds & 299.3 & \ld{$+$4.3}{[$-$2.7, 10.5]} & \ld{$-$0.7}{[$-$7.5, 4.3]} & \ld{$+$2.6}{[$-$3.5, 9.3]} & \ld{$+$11.0}{[$-$1.1, 22.8]} \\
Adaptive patience & 303.1 & \ld{$+$0.5}{[$-$6.9, 7.3]} & \ld{0.0}{[$-$9.5, 8.5]} & \ld{$-$2.1}{[$-$7.5, 2.6]} & \ld{$+$3.6}{[$-$6.9, 14.2]} \\
Sequential test on the gain & 298.9 & \ld{$+$4.7}{[$-$2.7, 11.8]} & \ld{$-$2.9}{[$-$10.1, 3.4]} & \ld{$+$3.5}{[$-$4.0, 11.4]} & \ld{$+$13.5}{[1.5, 25.2]} \\
Secretary rule & 240.8 & \ld{$+$62.8}{[51.6, 74.4]} & \ld{$+$119.0}{[101.2, 137.1]} & \ld{$+$48.8}{[36.6, 62.0]} & \ld{$+$20.6}{[14.4, 26.9]} \\
Number of rounds & 297.5 & \ld{$+$6.1}{[0.7, 11.3]} & \ld{$-$3.2}{[$-$6.8, 0.8]} & \ld{$+$5.2}{[$-$2.9, 13.6]} & \ld{$+$16.3}{[7.3, 25.7]} \\
Number of checks & 296.3 & \ld{$+$7.3}{[2.9, 12.1]} & \ld{0.0}{same stops} & \ld{$+$6.1}{[$-$1.6, 14.5]} & \ld{$+$15.9}{[7.4, 25.5]} \\
Patience in rounds & 297.1 & \ld{$+$6.5}{[$-$0.5, 13.7]} & \ld{$-$3.3}{[$-$10.3, 4.5]} & \ld{$+$5.8}{[$-$2.6, 14.2]} & \ld{$+$17.1}{[6.5, 27.4]} \\
Patience in checks & 295.6 & \ld{$+$8.0}{[1.2, 14.8]} & \ld{$-$1.3}{[$-$7.8, 6.1]} & \ld{$+$7.2}{[$-$1.6, 15.9]} & \ld{$+$18.2}{[8.4, 27.9]} \\
Growing patience & 299.5 & \ld{$+$4.1}{[$-$3.2, 11.7]} & \ld{$-$6.6}{[$-$14.7, 2.2]} & \ld{$+$3.6}{[$-$6.1, 13.3]} & \ld{$+$15.4}{[5.6, 24.5]} \\
Score threshold & 291.9 & \ld{$+$11.7}{[1.7, 21.6]} & \ld{$+$19.6}{[7.4, 32.4]} & \ld{$+$7.4}{[$-$4.3, 17.9]} & \ld{$+$8.1}{[$-$3.2, 18.5]} \\
First repaid improvement & 282.1 & \ld{$+$21.5}{[9.2, 34.7]} & \ld{$+$22.6}{[0.5, 47.1]} & \ld{$+$16.4}{[3.9, 29.4]} & \ld{$+$25.6}{[15.8, 34.9]} \\
Average pace & 287.4 & \ld{$+$16.2}{[6.5, 24.8]} & \ld{$+$11.5}{[0.2, 23.1]} & \ld{$+$21.3}{[6.8, 35.0]} & \ld{$+$16.0}{[7.3, 23.6]} \\
Learning curve & 301.6 & \ld{$+$2.0}{[$-$6.4, 10.0]} & \ld{$-$2.7}{[$-$15.6, 9.5]} & \ld{$+$1.1}{[$-$8.2, 9.8]} & \ld{$+$7.6}{[$-$1.0, 15.7]} \\
\midrule
\textbf{4\% rule} & \textbf{303.6} & & & & \\
Elasticity-based share & 319.5 & \ld{$-$15.9}{[$-$22.2, $-$9.9]} & \ld{$-$20.8}{[$-$31.2, $-$10.8]} & \ld{$-$20.3}{[$-$28.4, $-$12.7]} & \ld{$-$6.6}{[$-$13.3, 0.4]} \\
\bottomrule
\end{tabular}

\end{table}

\subsection{The elasticity-based share}
\label{app:fitted}

\begin{figure}[h!]
\centering
\includegraphics{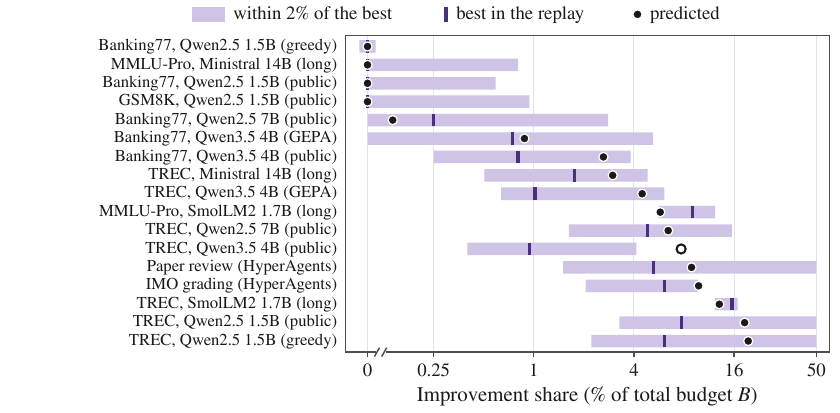}
\caption{\textbf{Theory and experiments for \val{17}{fit.many.kinds} task--model pairs.} Every row is one task--model pair in one set of runs (in parentheses), with more than one run. The light bar holds the shares that lose at most \val{2}{fit.many.near.pct}\% against the best share of the pair in the replay, which the dark mark shows. The dot is the share $\varepsilon/(1+\varepsilon)$ that the elasticity of the pair predicts, and it lies in the bar for \val{16}{fit.many.near} pairs (open dot: the other pair). Zero means the no-improvement baseline.}
\label{fig:kinds}
\end{figure}

Runs belong to one task--model pair if they come from the same set and have the same task and task model. HyperAgents are grouped by task alone. A run gets its share from the elasticity (\cref{app:growth}) of the other runs of its pair, without those that have the same selection set. The one GEPA run on GSM8K has no others and uses 4\%. \Cref{tab:fitted} shows every pair, and \cref{fig:kinds} compares the predicted with the best shares.

The elasticity-based share is ahead of the 4\% rule for \val{nine}{fit.count.ahead} of the \val{18}{fit.count} pairs with intervals above zero, level for \val{seven}{fit.count.level} and behind for \val{two}{fit.count.behind}. The two are TREC with Qwen3.5 4B among the public test runs, by \val{17.6}{-fit.kind.public.trec.qwen3_5-4b.lead} (CI \ci{12.4}{23.8}{-fit.kind.public.trec.qwen3_5-4b.lead}), and among the GEPA runs, by \val{1.5}{-fit.kind.gepa.trec.qwen3_5-4b.lead} (CI \ci{0.4}{2.8}{-fit.kind.gepa.trec.qwen3_5-4b.lead}). These runs gain \val{95}{fit.first.public}\% and \val{63}{fit.first.gepa}\% of their accuracy in the first round, so the elasticity over whole runs asks for too much. On the \val{466}{all.runs} test runs nearly all of the lead of \val{10.0}{fit.lead} comes from the \val{172}{fit.near_zero} runs whose elasticity-based share is below 0.5\%, which improve little or not at all. Our \val{16}{look.bank.runs} greedy Banking77 runs alone bring \val{77}{look.bank.part}\% of it, and without them it is \val{2.3}{look.nobank.lead} (CI \ci{$-$0.1}{4.8}{look.nobank.lead}). The lead over the 4\% rule on the test runs is between \val{8.3}{fit.lead.min} and \val{16.2}{fit.lead.max} at each of the six total budgets from 8{,}192 to 262{,}144 calls. On the long runs the lead comes from both sides, from a share of zero for Ministral on MMLU-Pro and from larger shares for SmolLM2.

\begin{table}[h!]
\centering\scriptsize
\caption{\textbf{Every task--model pair.} Elasticity over whole runs, the share that it predicts and the best share in the replay on the average of the four main total budgets, and correct answers per 1{,}000 calls with the no-improvement baseline, the full-run baseline, the 4\% rule and the elasticity-based share from the other runs of the same pair. For the long runs the answers are averaged over their three total budgets. 95\% intervals.}
\label{tab:fitted}
\setlength{\tabcolsep}{3.6pt}
\begin{tabular}{@{}l r c cl cccc l@{}}
\toprule
& & & \multicolumn{2}{c}{Share (\%)} & \multicolumn{4}{c}{Correct answers per 1{,}000 calls} & \multicolumn{1}{c}{Elasticity-based share,} \\
\cmidrule(lr){4-5}\cmidrule(lr){6-9}
Set & Runs & $\varepsilon$ (\%) & Predicted & \multicolumn{1}{c}{Best} & No improv. & Full run & 4\% & Elast.-based & \multicolumn{1}{c}{lead over the 4\% rule} \\
\midrule
\multicolumn{10}{@{}l}{\emph{Public test runs}} \\
TREC, Qwen2.5 1.5B & 94 & 22.7 & 18.5 & 7.7 [5.2, 13.3] & 95.7 & 241.9 & 243.3 & 244.4 & \ld{$+$1.1}{[$-$3.1, 5.5]} \\
TREC, Qwen2.5 7B & 54 & 6.9 & 6.4 & 4.8 [3.5, 7.1] & 360.9 & 441.5 & 462.5 & 463.0 & \ld{$+$0.5}{[$-$1.6, 2.9]} \\
TREC, Qwen3.5 4B & 14 & 8.3 & 7.7 & 0.9 [0.4, 1.5] & 452.5 & 524.4 & 630.1 & 612.5 & \ld{$-$17.6}{[$-$23.8, $-$12.4]} \\
Banking77, Qwen2.5 1.5B & 79 & $-$0.4 & 0.0 & 0.0 [0.0, 0.0] & 392.3 & 354.4 & 374.5 & 392.3 & \ld{$+$17.8}{[13.0, 21.6]} \\
Banking77, Qwen2.5 7B & 18 & 0.1 & 0.1 & 0.2 [0.0, 0.2] & 638.2 & 584.2 & 621.1 & 638.9 & \ld{$+$17.7}{[15.1, 22.0]} \\
Banking77, Qwen3.5 4B & 15 & 2.7 & 2.6 & 0.8 [0.2, 1.0] & 575.3 & 554.3 & 629.7 & 634.6 & \ld{$+$4.9}{[2.6, 6.9]} \\
GSM8K, Qwen2.5 1.5B & 59 & 0.0 & 0.0 & 0.0 [0.0, 0.4] & 630.1 & 580.1 & 606.4 & 626.5 & \ld{$+$20.1}{[8.6, 32.0]} \\
\addlinespace[3pt]\multicolumn{10}{@{}l}{\emph{Our greedy runs}} \\
TREC, Qwen2.5 1.5B & 16 & 24.2 & 19.5 & 6.1 [1.9, 9.7] & 95.0 & 289.5 & 289.5 & 289.5 & \ld{$-$0.1}{[$-$6.8, 8.1]} \\
Banking77, Qwen2.5 1.5B & 16 & $-$2.9 & 0.0 & 0.0 [0.0, 0.0] & 426.7 & 354.9 & 364.6 & 426.7 & \ld{$+$62.1}{[41.4, 85.8]} \\
\addlinespace[3pt]\multicolumn{10}{@{}l}{\emph{GEPA}} \\
TREC, Qwen3.5 4B & 21 & 4.7 & 4.5 & 1.0 [0.9, 2.4] & 578.7 & 658.9 & 672.6 & 671.1 & \ld{$-$1.5}{[$-$2.8, $-$0.4]} \\
Banking77, Qwen3.5 4B & 15 & 0.9 & 0.9 & 0.7 [0.4, 1.8] & 641.1 & 623.4 & 636.5 & 642.9 & \ld{$+$6.3}{[1.5, 11.8]} \\
GSM8K, Qwen3.5 4B & 1 & $-$0.3 & 0.0 & 0.0  & 948.3 & 885.9 & 908.4 & 908.4 & \ld{0.0}{} \\
\addlinespace[3pt]\multicolumn{10}{@{}l}{\emph{HyperAgents}} \\
IMO grading & 29 & 10.8 & 9.8 & 6.1 [2.2, 6.6] & 210.7 & 286.0 & 312.4 & 308.8 & \ld{$-$3.5}{[$-$10.5, 4.7]} \\
Paper review & 35 & 9.7 & 8.9 & 5.2 [2.4, 9.0] & 300.9 & 390.2 & 394.7 & 395.4 & \ld{$+$0.8}{[$-$4.8, 7.2]} \\
\addlinespace[3pt]Average of the four sets & 466 & & & & 376.1 & 430.3 & 444.3 & 454.3 & \ld{$+$10.0}{[5.3, 15.3]} \\
\midrule
\multicolumn{10}{@{}l}{\emph{Long runs}} \\
Ministral 14B, MMLU-Pro & 10 & $-$0.5 & 0.0 & 0.0 [0.0, 0.0] & 486.3 & 299.3 & 453.4 & 486.3 & \ld{$+$32.9}{[22.7, 44.5]} \\
Ministral 14B, TREC & 10 & 3.1 & 3.0 & 1.8 [0.2, 4.1] & 452.0 & 351.2 & 514.5 & 514.2 & \ld{$-$0.3}{[$-$8.1, 6.6]} \\
SmolLM2 1.7B, MMLU-Pro & 10 & 6.1 & 5.8 & 9.0 [0.2, 12.3] & 100.0 & 93.1 & 119.5 & 125.0 & \ld{$+$5.5}{[1.6, 9.4]} \\
SmolLM2 1.7B, TREC & 10 & 15.0 & 13.0 & 15.5 [10.5, 24.8] & 83.0 & 122.8 & 127.0 & 152.5 & \ld{$+$25.5}{[7.8, 45.6]} \\
\addlinespace[3pt]Average & 40 & & & & 280.3 & 216.6 & 303.6 & 319.5 & \ld{$+$15.9}{[9.9, 22.2]} \\
\bottomrule
\end{tabular}

\end{table}

The result does not depend on the details. If runs with other selection-set sizes are left out, or runs with other task models are included, or runs with the same questions are kept, the lead on the test runs is between \val{9.4}{fit.variants.min} and \val{10.3}{fit.variants.max}. On the test runs, the elasticity-based share comes within \val{0.8}{fit.below_perfect_pct}\% of the oracle rule in \cref{app:perfect}, which sees the held-out accuracy after every round. Elasticities from one half of the test questions and correct answers from the other half give a lead of \val{16.1}{fit.long.half} on the long runs, on average over \val{40}{fit.long.halves} such halves.

Other rules can learn from finished runs as well. We tune a number of rounds, a number of checks and patience in rounds and in checks directly on the same finished runs, for the most correct answers at the four total budgets, and let them choose not to improve. They give \val{450.7}{fit.tuned.min} to \val{453.2}{fit.tuned.max} correct answers. The elasticity-based share, which has nothing to tune, leads \val{three}{fit.tuned.count} of them with intervals above zero and is level with the number of checks. The best share found by a direct search on the same runs gives \val{456.0}{fit.tuned.share} and is level with the elasticity-based one (CI of the difference \ci{$-$0.2}{3.4}{-fit.tuned.share.behind}).

\textbf{Other task models and finished versions.} An elasticity does not carry over to another task model. If it is taken from the other task models on the same task, which exist for \val{402}{look.others.runs} test runs, the lead over the 4\% rule is \val{0.9}{look.others.lead} (CI \ci{$-$1.3}{3.2}{look.others.lead}), and on the long runs the elasticity of the other model costs \val{20.7}{-look.long.others} (CI \ci{15.0}{26.6}{-look.long.others}). With the same task and task model, a finished run leaves more than an elasticity. If the last version of such a run is used from the first call on, its checks are already paid. On average over the finished runs this gives \val{464.5}{look.reuse} correct answers on the test runs, \val{20.2}{look.reuse.lead} more than the 4\% rule (CI \ci{2.7}{38.2}{look.reuse.lead}), and \val{37.6}{look.long.reuse} more on the long runs (CI \ci{29.4}{47.3}{look.long.reuse}). The share is for a loop whose result does not exist yet.

\subsection{The pattern of improvements}
\label{app:pattern}

For \cref{fig:facts} (left), every round after the second is one observation. We compare rounds of the same number in runs with the same selection-set size and regress the gain in held-out accuracy on the binary logarithm of one plus the number of rounds since the last accepted candidate, the stall time. The bins of the figure are adjusted to the same mix of rounds and selection sets. For GEPA and our greedy runs the change in the next gain is \val{0.01}{watch.gepa.slope} (CI \ci{$-$0.01}{0.04}{watch.gepa.slope}) and \val{$-$0.02}{watch.gpu.slope} points (CI \ci{$-$0.12}{0.11}{watch.gpu.slope}) per doubling.

\Cref{tab:pattern} repeats the comparison with more held fixed. Among runs with the same task and task model, and among runs with the same configuration, the stalled ones gain slightly more in the next round. They also hold slightly less accurate versions, and at the same accuracy the difference in the next gain disappears. Stalled runs accept their next candidate less often when all runs are compared, because the acceptance criteria differ. Among runs with the same configuration, the chance of acceptance does not depend on the stall time, as the theorem of \citet{renyi1962theorie} says for versions in random order. For agents on long tasks, \citet{zheng2026stalls} find that the chance of a new best does fall: at each doubling of the time since the last improvement, the odds of a new best change by a factor of 0.92 on AutoLab, where the interval includes no change, and 0.74 on FrontierSWE.

\begin{table}[h!]
\centering\small
\caption{\textbf{Stalled runs and others.} Change per doubling of the stall time. Public runs, 95\% intervals.}
\label{tab:pattern}
\begin{tabular}{@{}l lll@{}}
\toprule
& \multicolumn{3}{c}{Compared are rounds of the same number and} \\
\cmidrule(l){2-4}
Change per doubling of the stall time & \multicolumn{1}{c}{selection-set size} & \multicolumn{1}{c}{also task and task model} & \multicolumn{1}{c}{same configuration} \\
\midrule
Next gain (points) & 0.00 [$-$0.02, 0.02] & 0.03 [0.01, 0.06] & 0.05 [0.01, 0.09] \\
Next gain at the same accuracy (points) & 0.00 [$-$0.02, 0.03] & 0.00 [$-$0.02, 0.02] & 0.02 [$-$0.01, 0.05] \\
Accuracy held (points) & 0.1 [$-$0.8, 1.0] & $-$1.1 [$-$1.6, $-$0.6] & $-$0.6 [$-$0.9, $-$0.2] \\
Score held (points) & $-$2.1 [$-$2.9, $-$1.2] & $-$3.0 [$-$3.5, $-$2.4] & $-$1.6 [$-$2.2, $-$1.0] \\
Next candidate accepted (\%) & $-$1.9 [$-$2.6, $-$1.1] & $-$1.4 [$-$2.1, $-$0.7] & $-$0.1 [$-$0.7, 0.8] \\
\bottomrule
\end{tabular}

\end{table}

\subsection{The replicate comparison}
\label{app:twins}

The comparison uses the \val{647}{twins.loops} public runs that have a replicate run, in \val{148}{twins.sets} groups of replicate runs with the same configuration and different seeds. A seed also determines the selection set. A rule picks a number of rounds on one run, with the one setting for all total budgets from \cref{tab:rules}. We compare the correct answers on this observed run with the mean over its replicate runs, which are stopped after the same number of rounds and pay for their own checks. \Cref{tab:twins} shows the averages over the four total budgets. By \cref{thm:watch} the difference is zero on average for rules that wait for improvements, if versions come in random order. For other rules and loops it is the covariance in \cref{prop:log}, as long as the log does not predict the next gain. A rule that reads scores can also profit from such a prediction. The average of the \val{six}{twins.pattern.count} rules that wait for improvements is \val{$-$1.0}{twins.pattern.mean} (CI \ci{$-$2.0}{0.2}{twins.pattern.mean}). Among the rules that read the score values, the sequential test profits most from observing. It returns an earlier version of the loop. A score threshold and the first repaid improvement profit because they end runs that reach a good score early. Even so, each of the \val{six}{twins.score.count} rules gives fewer correct answers on the observed runs than the 4\% rule, which does not observe.

On the other sets of runs, replicate runs share the task, the selection-set size and the variant of the loop. The average difference of the \val{six}{twins.pattern.count} rules that wait for improvements is \val{$-$1.7}{twins.kinds.gpu.mean} on our greedy runs (CI \ci{$-$6.6}{3.1}{twins.kinds.gpu.mean}), \val{0.3}{twins.kinds.gepa.mean} on GEPA (CI \ci{$-$3.0}{2.8}{twins.kinds.gepa.mean}) and \val{$-$3.5}{twins.kinds.hyper.mean} on HyperAgents (CI \ci{$-$9.3}{2.3}{twins.kinds.hyper.mean}). No single rule gains from observing on any of these sets with an interval above zero, and growing patience does worse on the observed HyperAgents runs, by \val{16.9}{-twins.kinds.hyper.one_growing} (CI \ci{$-$33.5}{$-$3.5}{twins.kinds.hyper.one_growing} for the difference).

On the long runs the average difference is \val{0.5}{long.twins.wait} (CI \ci{$-$1.3}{2.7}{long.twins.wait}). Growing patience gains \val{3.4}{long.twins.one_growing.gain} from observing (CI \ci{0.8}{6.5}{long.twins.one_growing.gain}) and the other five rules between \val{$-$1.6}{long.twins.secretary.gain} and \val{1.8}{long.twins.one_tuned_patience.gain}, with intervals that include zero. The sequential test gains \val{9.4}{long.twins.edetector.gain} (CI \ci{1.0}{17.8}{long.twins.edetector.gain}). The next gain does not depend on the stall time either. Over \val{6{,}320}{long.quiet.rounds} rounds, compared at the same round within a task--model pair, it changes by \val{0.00}{long.quiet.slope} points per doubling (CI \ci{$-$0.01}{0.02}{long.quiet.slope}).

\begin{table}[h!]
\centering\small
\caption{\textbf{Rules on the run that they observe and on its replicate runs.} Correct answers per 1{,}000 calls, averaged over the four total budgets, with 95\% intervals. \val{647}{twins.loops} public runs.}
\label{tab:twins}
\begin{tabular}{@{}l cc l@{}}
\toprule
Rule & Observed run & Its replicate runs & \multicolumn{1}{c}{Difference} \\
\midrule
\multicolumn{4}{@{}l}{\emph{Waits for improvements}} \\
Five stalled rounds & 412.2 & 413.4 & \ld{$-$1.1}{[$-$2.7, 0.7]} \\
Patience in rounds & 414.3 & 416.6 & \ld{$-$2.3}{[$-$3.7, $-$0.3]} \\
Patience in checks & 418.8 & 421.1 & \ld{$-$2.2}{[$-$3.8, $-$0.2]} \\
Growing patience & 412.7 & 413.6 & \ld{$-$0.9}{[$-$3.0, 1.2]} \\
Adaptive patience & 403.5 & 404.5 & \ld{$-$0.9}{[$-$2.2, 0.5]} \\
Secretary rule & 408.1 & 406.9 & \ld{$+$1.2}{[$-$0.5, 2.8]} \\
\addlinespace[3pt]
\multicolumn{4}{@{}l}{\emph{Reads the values of the scores}} \\
Top three scores the same for five rounds & 406.6 & 407.0 & \ld{$-$0.3}{[$-$1.6, 1.0]} \\
Sequential test on the gain & 415.2 & 408.0 & \ld{$+$7.2}{[2.5, 10.1]} \\
Score threshold & 414.0 & 410.1 & \ld{$+$3.9}{[$-$0.1, 6.9]} \\
First repaid improvement & 403.1 & 397.6 & \ld{$+$5.5}{[1.9, 7.9]} \\
Average pace & 415.2 & 415.9 & \ld{$-$0.7}{[$-$1.7, 0.5]} \\
Learning curve & 418.6 & 420.3 & \ld{$-$1.7}{[$-$3.4, 0.4]} \\
\addlinespace[3pt]
\multicolumn{4}{@{}l}{\emph{Does not observe}} \\
4\% rule & 421.3 & 421.3 & \ld{0.0}{[$-$1.0, 1.1]} \\
\bottomrule
\end{tabular}

\end{table}

\subsection{An oracle rule in the replay}
\label{app:perfect}

The best stop of every single run in hindsight gives \val{471.2}{rule.hindsight} correct answers per 1{,}000 calls (\cref{tab:rules}), and the 4\% rule reaches \val{94}{hindsight.reach}\% of this. Not all of the rest can be had by a rule that observes the run, even by an oracle rule, which sees the held-out accuracy. The oracle rule that we replay stops at the first round after which the held-out accuracy is at least $z$ or the checks are at least $xB$. For every total budget, the pair $(z,x)$ is the best of 41 accuracies, or none, and eleven shares from 0.5\% to 100\% or no improvement. It is chosen on the other runs with the same task, task model and selection-set size, which gives \val{42}{perfect.groups} groups of runs. HyperAgents are grouped by task alone. The rule sees the same measurement on which it is evaluated, so its result is an upper limit. It gives \val{457.8}{perfect.value} correct answers per 1{,}000 calls, \val{13.5}{perfect.gain} or \val{3.0}{perfect.gain_pct}\% more than the 4\% rule (CI \ci{8.3}{19.3}{perfect.gain}). It gives \val{438.6}{perfect.public} on the public test runs, \val{356.3}{perfect.gpu} on our greedy runs, \val{671.4}{perfect.gepa} on GEPA and \val{364.9}{perfect.hyper} on HyperAgents, where the 4\% rule gives \val{428.4}{rule.share4.public}, \val{327.1}{rule.share4.gpu}, \val{664.3}{rule.share4.gepa} and \val{357.4}{rule.share4.hyper}.

\Cref{thm:perfect} compares an oracle rule with the best amount for the loop at hand. Its counterpart in the replay is the best share for each group and total budget, chosen on the same runs, or no improvement if that is better. This gives \val{459.6}{perfect.group_share}, and the 4\% rule loses \val{3.3}{group_share.loss}\% against it. For elasticities from \val{2.2}{minimax.all.low}\% to \val{10.2}{minimax.all.high}\%, \cref{thm:minimax} allows it a loss of up to \val{3}{minimax.all.four_loss_up}\%, and task--model pairs outside this range lose more (\cref{tab:fitted}). When the pair $(z,x)$ is chosen on the same runs as well, this oracle rule gives \val{465.3}{perfect.same}, which is \val{1.2}{perfect.over_group}\% more than this share, and the best stop in hindsight gives \val{2.5}{hindsight.over_group}\% more. For loops that meet the conditions of \cref{thm:perfect}, the theorem expects less. At the best share of its group a run spends \val{1.7}{group_share.spent}\% of all calls on average, and by \cref{thm:share}a its elasticity there is \val{1.7}{group_share.elasticity}\%. Part (a) then allows an oracle rule \val{2.0}{group_share.allowed}\%. For an index between \val{$-$0.5}{index.prompt} and \val{$-$0.2}{index.from_fall}, the two estimates of \cref{app:growth}, part (b) expects \val{0.8}{theory.watching.groups.low}\% to \val{0.9}{theory.watching.groups.high}\% from an oracle rule and \val{1.4}{theory.hindsight.groups.low}\% to \val{1.5}{theory.hindsight.groups.high}\% in hindsight. The replay gives more for two reasons. The runs of a group have different questions and acceptance criteria, so they need not meet the conditions of the theorem, and the pair and the stops are chosen on the accuracies on which they are evaluated.

\subsection{How the best amount grows}
\label{app:growth}

\textbf{Elasticity.} For \cref{fig:theory,fig:kinds,tab:share}, every round of every run adds some accuracy while the logarithm of its checks grows. The sum of these gains, divided by the sum of the growth in $\ln C_t$, is the accuracy gained per unit of $\ln n$. The elasticity $\varepsilon$ is this number divided by the mean accuracy, in which every round has the weight of its growth in $\ln C_t$. The best share of a set of runs is the best of 70 shares between 0.25\% and 50\%, or no improvement, on the average of the four main total budgets. \Cref{tab:share} gives the numbers for whole sets of runs. In each of the first five rows the best share is smaller than the predicted one, and the runs of these sets lose at most \val{0.8}{predicted.loss}\% of their correct answers by using the predicted one. \Cref{tab:depth} applies the same measure to parts of the public runs. In \cref{fig:theory} the curve $(1-x)\,x^{\varepsilon}$ with this elasticity stands beside the replay at every share that at least \val{75}{curve.reach}\% of the runs of a set can spend, both in per cent of their best value. On average the two differ by \val{1.5}{curve.public.distance} points for the public test runs, \val{2.6}{curve.gpu.distance} for our greedy runs, \val{1.4}{curve.gepa.distance} for GEPA and \val{5.0}{curve.hyper.distance} for HyperAgents. If the elasticity comes from one half of the runs and the correct answers from the other half, they differ by \val{4.3}{curve.all.half} points, and the correct answers of the two halves differ from each other by \val{3.1}{curve.all.halves}.

\begin{table}[h!]
\centering\small
\caption{\textbf{The elasticity and the best share.} Elasticity $\varepsilon$ of accuracy with respect to checks, the share $\varepsilon/(1+\varepsilon)$ that it predicts, the best share in the replay, and the correct answers lost at a share of 4\% against the best one, on the average of the four main total budgets. All in per cent, with 95\% intervals. A share of zero means the no-improvement baseline.}
\label{tab:share}
\begin{tabular}{@{}l c l l c@{}}
\toprule
Set & $\varepsilon$ & \multicolumn{1}{c}{Predicted} & \multicolumn{1}{c}{Best found} & Loss at 4\% \\
\midrule
Design runs & 4.7 & 4.4 [2.3, 6.5] & 3.5 [1.8, 4.0] & 0.1 \\
Public test runs & 4.3 & 4.1 [2.1, 6.3] & 3.3 [1.6, 3.8] & 0.2 \\
Our greedy runs & 5.9 & 5.6 [0.8, 11.6] & 3.3 [0.6, 6.1] & 0.5 \\
GEPA & 3.2 & 3.1 [1.4, 4.6] & 0.9 [0.8, 2.4] & 1.1 \\
HyperAgents & 10.2 & 9.3 [6.7, 12.4] & 6.1 [3.0, 7.1] & 0.6 \\
\midrule 
Long runs & 3.1 & 3.0 [2.4, 3.6] & 4.1 [0.2, 6.1] & 0.2 \\ 
\quad Ministral, MMLU-Pro & $-$0.5 & 0.0 [0.0, 0.0] & 0.0 [0.0, 0.0] & 6.3 \\ 
\quad Ministral, TREC & 3.1 & 3.0 [2.3, 3.6] & 1.8 [0.2, 4.1] & 1.5 \\ 
\quad SmolLM2, MMLU-Pro & 6.1 & 5.8 [3.9, 7.5] & 9.0 [0.2, 12.3] & 4.5 \\ 
\quad SmolLM2, TREC & 15.0 & 13.0 [8.6, 17.0] & 15.5 [10.5, 24.8] & 18.8 \\ 
\bottomrule
\end{tabular}

\end{table}

\begin{table}[h!]
\centering\small
\caption{\textbf{Gains inside a run.} Points of held-out accuracy gained per doubling of the checks, and the elasticity of accuracy, by round. \val{650}{prompt.runs} public runs with 95\% intervals.}
\label{tab:depth}
\begin{tabular}{@{}l cccccc@{}}
\toprule
Rounds & 1 & 2 to 3 & 4 to 5 & 6 to 8 & 9 to 12 & 13 to 20 \\
\midrule
Points gained per doubling of the checks & 1.4 & 1.5 & 1.2 & 1.0 & 0.8 & 0.7 \\[-1pt]
 & {[1.0, 1.7]} & {[0.9, 2.0]} & {[0.6, 1.8]} & {[0.3, 1.7]} & {[0.3, 1.2]} & {[0.3, 1.0]} \\
Elasticity of accuracy (\%) & 5.3 & 5.3 & 4.2 & 3.4 & 2.6 & 2.2 \\[-1pt]
 & {[3.3, 7.3]} & {[2.9, 7.7]} & {[2.0, 6.5]} & {[1.1, 6.0]} & {[1.1, 4.2]} & {[1.0, 3.6]} \\
\bottomrule
\end{tabular}

\end{table}

\textbf{Inside a run.} \Cref{tab:depth} shows how the gain per doubling of the checks falls from the first rounds to the last. If the gain per check falls like $n^{-\beta}$ and every run has its own factor in front, the estimate of $\beta$ is \val{1.2}{within.prompt} for the public runs (CI \ci{1.1}{1.3}{within.prompt}), \val{1.8}{within.gepa} for GEPA (CI \ci{1.3}{2.5}{within.gepa}), \val{1.1}{within.hyper} for HyperAgents (CI \ci{0.8}{1.4}{within.hyper}) and \val{1.3}{within.gpu} for our greedy runs (CI \ci{0.6}{2.3}{within.gpu}). When all public runs share one factor, the estimate is \val{1.0}{pooled.public} (CI \ci{1.0}{1.1}{pooled.public}), because runs with larger selection sets spend more checks and gain more per doubling. This is why \cref{sec:facts} measures the total budget in multiples of the selection-set size. By \cref{cor:draws} an exponent of \val{1.2}{within.prompt} corresponds to an extreme-value index of \val{$-$0.2}{index.from_fall}. A direct estimate of the index from the same rounds is lower, \val{$-$0.5}{index.prompt} (CI \ci{$-$0.7}{$-$0.3}{index.prompt}), but the same estimator also gives \val{$-$0.3}{index.normal} for normal draws, whose index is zero. For an index between the two estimates, the growth exponent at very large total budgets lies between \val{0.68}{growth.limit.low} and \val{0.83}{growth.limit.high}.

\textbf{Between total budgets.} For \cref{fig:facts} (right), every run gets total budgets of 128, 256, 512 and 1{,}024 times its selection-set size. The growth exponent is the $\alpha$ for which stopping at $a\,B^\alpha$ checks gives the most correct answers relative to the best amount at each total budget, with one factor $a$ for all. For all \val{650}{prompt.runs} public runs it is \val{1.0}{scale.prompt.exponent} (CI \ci{0.6}{1.5}{scale.prompt.exponent}). At the largest of these total budgets fewer than 1\% of the draws put the best number of checks above the estimate, so the upper limit of its interval in \cref{fig:facts} is the estimate itself. The other sets have fewer runs, and there the interval covers most of the range from $-$0.2 to 1.6 that we searched. At fixed total budgets from 8{,}192 to 262{,}144 calls the exponent is \val{1.1}{raw.public} for the public test runs (CI \ci{0.7}{1.3}{raw.public}), \val{1.0}{raw.hyper} for HyperAgents (CI \ci{0.7}{1.4}{raw.hyper}), \val{0.6}{raw.gpu} for our greedy runs (CI \ci{0.0}{1.6}{raw.gpu}), \val{0.5}{raw.gepa} for GEPA (CI \ci{0.2}{0.8}{raw.gepa}) and \val{0.75}{raw.average} for the average of the four sets (CI \ci{0.37}{1.00}{raw.average}). \Cref{thm:growth}a predicts these exponents from the values of $\beta$ and $\varepsilon$ inside the runs, \val{0.80}{look.growth.public} for the public runs (CI \ci{0.71}{0.88}{look.growth.public}), \val{0.88}{look.growth.hyper} for HyperAgents (CI \ci{0.67}{1.18}{look.growth.hyper}), \val{0.77}{look.growth.gpu} for our greedy runs (CI \ci{0.43}{1.61}{look.growth.gpu}), \val{0.55}{look.growth.gepa} for GEPA (CI \ci{0.40}{0.75}{look.growth.gepa}) and \val{0.75}{look.growth.average} on average (CI \ci{0.66}{1.00}{look.growth.average}).

\subsection{What the runs find after the stop}
\label{app:after}

At 32{,}768 calls the 4\% rule ends \val{307}{after.public.32k.stopped} of the \val{333}{public.runs} public test runs early. In \val{99}{after.public.32k.higher} of these the full-run baseline ends with a more accurate version, and in \val{64}{after.public.32k.paid} the later improvement repays its checks. Of the \val{38}{after.hyper.32k.stopped} HyperAgents runs that are ended early, \val{21}{after.hyper.32k.higher} would have ended more accurate and \val{19}{after.hyper.32k.paid} would have repaid the checks.

\subsection{Calls that write the candidates}
\label{app:editor}

A candidate costs one call of the proposer model, which reads and writes more text than a check. If each of these calls is charged as 1, 5 or 10 checks, the lead of the 4\% rule over the full-run baseline on the public test runs grows from \val{23.1}{editor.0.vs_full} to \val{23.4}{editor.1.vs_full}, \val{24.7}{editor.5.vs_full} and \val{26.5}{editor.10.vs_full}. The lead over the no-improvement baseline falls from \val{58.7}{editor.0.vs_never} to \val{58.5}{editor.1.vs_never}, \val{57.8}{editor.5.vs_never} and \val{57.0}{editor.10.vs_never}.

\subsection{Calls priced by their tokens}
\label{app:tokens}

Prompts grow while a loop runs, so a call with an improved prompt can cost more than a call with the initial prompt. Elsewhere in this paper, every check and every answer costs one call, whatever the version. Here we instead price each call by the tokens of its prompt. A prompt consists of the question and a part that all calls of a version share: the instructions, the list of labels and the template. The question is always charged in full. The shared part is charged either in full or at a tenth of the price, as if it were read from a cache. The total budget is the cost of $B$ calls with the initial prompt. Each check in a round costs as much as a call with the version held at the start of that round. A longer prompt therefore makes both later checks and deployment more expensive.

Prompts are saved for \val{382}{pricing.runs} runs on TREC, Banking77 and MMLU-Pro, so only these runs can be priced. Our greedy runs log their tokens. For the other runs, we estimate the tokens from the length of the prompt, at the \val{4.05}{pricing.chars_per_token} characters per token of our greedy runs, and on MMLU-Pro from a mean of 247 prompt tokens per call for SmolLM2.

\textbf{Theory.} Let $n$ be the money spent on checks, measured in calls with the initial prompt, and let $c(n)$ be the price of a call with the version held at that point, with $c(0)=1$. Stopping there gives $(B-n)\,q(n)/c(n)$ correct answers. Accuracy per price, $q/c$, therefore takes the place of $q$ in \cref{thm:share}. Its elasticity is the elasticity of accuracy minus the elasticity of the price. If $q/c$ never rises above its first value, no improvement is best at every total budget. So improvement can pay only if accuracy grows faster than the price of a call.

We measure this elasticity as in \cref{app:growth} for the \val{14}{pricing.pairs} task--model pairs of these runs, counting a pair once in each set, as in \cref{tab:fitted}. We then compare its sign with the best share in the replay of the same runs. With every token paid in full, the sign is right for all \val{14}{pricing.full.right} pairs. Accuracy per price falls for \val{nine}{pricing.full.falls} of them, and for these no improvement is best. It rises for the other \val{five}{pricing.full.grows}, whose best shares lie between \val{0.5}{pricing.full.best.min}\% and \val{12.3}{pricing.full.best.max}\%. With the shared part at a tenth, the sign is right for \val{12}{pricing.tenth.right} pairs, and the other two have elasticities within \val{0.3}{pricing.tenth.miss} points of zero.

\textbf{The 4\% rule.} \Cref{tab:prices} compares the 4\% rule with the two baselines. At both prices, it leads the full-run baseline on every set, by more than when all calls cost the same. Its lead over the no-improvement baseline does not survive. With the shared part at a tenth, the two are level on the public test runs, our greedy runs and the long runs. With every token paid in full, they are level on the public test runs and our greedy runs, and the no-improvement baseline is ahead on the long runs. On GEPA, whose prompts grow from \val{1{,}213}{pricing.gepa.first} to \val{3{,}040}{pricing.gepa.last} tokens, the no-improvement baseline gives more than twice as many correct answers as the 4\% rule at both prices. So when prompts can grow and every token is paid, 4\% is not a safe default: the growth of the price must first be weighed against the growth of accuracy.

\begin{table}[h!]
\centering\small
\caption{\textbf{Calls priced by their tokens.} \emph{Tokens}: mean length of a prompt, question included, for the initial and the last version. \emph{Lead}: correct answers with the 4\% rule minus those with each baseline, for the cost of 1{,}000 calls with the initial prompt, averaged over the four main total budgets (for the long runs, over their three total budgets), with 95\% intervals. Runs on TREC, Banking77 and MMLU-Pro with saved prompts.}
\label{tab:prices}
\begin{tabular}{@{}l r c l ll@{}}
\toprule
& & & & \multicolumn{2}{c}{Lead of the 4\% rule} \\
\cmidrule(l){5-6}
Set & Runs & Tokens & Price of a call & \multicolumn{1}{c}{over full run} & \multicolumn{1}{c}{over no improv.} \\
\midrule
Public test runs & 274 & 339 $\to$ 442 & Every call the same & \ld{$+$22.4}{[15.5, 31.0]} & \ld{$+$76.4}{[40.5, 108.1]} \\
 & &  & Shared part at a tenth & \ld{$+$28.0}{[21.1, 36.5]} & \ld{$+$15.4}{[$-$10.5, 38.0]} \\
 & &  & Every token in full & \ld{$+$29.0}{[22.3, 37.5]} & \ld{0.0}{[$-$23.5, 20.2]} \\\addlinespace[3pt]
Our greedy runs & 32 & 346 $\to$ 511 & Every call the same & \ld{$+$4.9}{[$-$0.4, 9.5]} & \ld{$+$66.2}{[0.7, 130.6]} \\
 & &  & Shared part at a tenth & \ld{$+$11.2}{[7.7, 16.1]} & \ld{$-$6.9}{[$-$69.4, 52.1]} \\
 & &  & Every token in full & \ld{$+$12.4}{[8.6, 17.7]} & \ld{$-$23.2}{[$-$85.3, 35.1]} \\\addlinespace[3pt]
GEPA & 36 & 1{,}213 $\to$ 3{,}040 & Every call the same & \ld{$+$13.4}{[11.3, 15.4]} & \ld{$+$52.9}{[11.4, 94.5]} \\
 & &  & Shared part at a tenth & \ld{$+$44.3}{[31.6, 55.4]} & \ld{$-$318.7}{[$-$369.4, $-$253.0]} \\
 & &  & Every token in full & \ld{$+$41.9}{[29.4, 53.0]} & \ld{$-$339.7}{[$-$394.3, $-$269.0]} \\\addlinespace[3pt]
Long runs & 40 & 256 $\to$ 309 & Every call the same & \ld{$+$87.0}{[79.4, 94.6]} & \ld{$+$23.3}{[12.8, 34.6]} \\
 & &  & Shared part at a tenth & \ld{$+$92.4}{[84.5, 101.2]} & \ld{$-$3.7}{[$-$13.5, 7.2]} \\
 & &  & Every token in full & \ld{$+$96.5}{[88.0, 106.0]} & \ld{$-$20.6}{[$-$30.7, $-$9.6]} \\
\bottomrule
\end{tabular}

\end{table}

\textbf{What this leaves out.} Output tokens are not charged. Neither are the calls that write the candidates; charging each of them as 10 checks at the same token prices changes none of these conclusions. The HyperAgents data record no prompts or tokens, so for agents every attempt still counts as one call, however long it runs and however many tool or judge calls it makes. Whether 4\% suits agents when these costs are charged remains open.

\subsection{Other counts and other GEPA runs}
\label{app:gepa}

\Cref{tab:counts} repeats the main comparison with two changes. If HyperAgents also pays for its held-out questions, as in our first plan, the cost of its rounds doubles and the lead over the full-run baseline grows. If the \val{14}{gepa.optimized} GEPA runs that start from an optimized prompt are left out, the leads grow as well, because these runs have less to gain. In no case does another rule with one setting have a higher average.

\begin{table}[h!]
\centering\small
\caption{\textbf{Other ways to count.} Correct answers of the 4\% rule per 1{,}000 calls, its lead over other rules with 95\% intervals, its largest loss against the hindsight-optimal share in per cent, and the number of the \val{16}{count.others} baselines and competing rules of \cref{tab:rules} that are behind it with intervals above zero.}
\label{tab:counts}
\setlength{\tabcolsep}{4pt}
\begin{tabular}{@{}l c lll cc@{}}
\toprule
& & \multicolumn{3}{c}{Lead of the 4\% rule over} & Worst & Rules \\
\cmidrule(lr){3-5}
Count & Average & \multicolumn{1}{c}{no improvement} & \multicolumn{1}{c}{full run} & \multicolumn{1}{c}{five stalled rounds} & loss & behind \\
\midrule
As in \cref{tab:rules} & 444.3 & \ld{$+$68.2}{[45.2, 90.5]} & \ld{$+$14.0}{[10.8, 17.4]} & \ld{$+$16.9}{[8.9, 26.2]} & 0.8 & 16 \\
HyperAgents pays for both & 441.9 & \ld{$+$65.8}{[42.8, 87.9]} & \ld{$+$21.1}{[16.3, 26.7]} & \ld{$+$15.2}{[7.3, 24.3]} & 1.1 & 16 \\
GEPA from one sentence & 443.6 & \ld{$+$76.8}{[51.4, 101.1]} & \ld{$+$14.5}{[11.4, 18.0]} & \ld{$+$17.4}{[8.8, 26.8]} & 0.8 & 16 \\
\bottomrule
\end{tabular}

\end{table}

With the \val{38}{gepa_all.cut} runs that end at an improvement limit, GEPA has \val{75}{gepa_all.runs} runs. On these, the 4\% rule gives \val{712.4}{gepa_all.share4} correct answers per 1{,}000 calls, the full-run baseline \val{705.0}{gepa_all.full} and the no-improvement baseline \val{669.6}{gepa_all.never}. The lead over the full-run baseline is \val{7.4}{gepa_all.vs_full} (CI \ci{5.8}{8.9}{gepa_all.vs_full}) and the one over five stalled rounds \val{6.0}{gepa_all.vs_patience5} (CI \ci{$-$0.5}{13.0}{gepa_all.vs_patience5}). The average lead over the full-run baseline across the four sets is then \val{12.4}{gepa_all.average_vs_full}.

\subsection{Coding agents on SWE-bench}
\label{app:dgm}

The Darwin G\"odel Machine \citep{zhang2025dgm} rewrites the code of a coding agent, which runs on Claude 3.5 Sonnet (New) \citep{anthropic2024sonnet35}, and tests every version on issues from SWE-bench Verified \citep{jimenez2024swebench,chowdhury2024swebench}. We replay its \val{three}{coding.runs} released SWE-bench runs, which spend \val{1{,}588}{coding.cost.min} to \val{3{,}600}{coding.cost.max} checks. One half of the 60 test issues selects the version and the other half measures it, and then the halves swap. Over the runs the fraction of solved issues rises from \val{21}{coding.q0}\% to \val{36}{coding.q1}\%, an elasticity of \val{14}{coding.elasticity}\% between the initial and the last version, which is above that of the four test sets. On the average of the four total budgets the runs solve \val{319}{coding.share4} issues per 1{,}000 calls with the 4\% rule, \val{347}{coding.full} with the full-run baseline, \val{213}{coding.never} with the no-improvement baseline and \val{192}{coding.patience5} with five stalled rounds. By \cref{thm:share} a share of \val{12.6}{coding.predicted}\% would suit them. At this share no run is cut short, so it gives the same answers as the full-run baseline. The authors report a rise from 20\% to 50\% for their main result, while we average all three runs and measure accuracy on issues that did not select the version.

\subsection{Runs that find little}
\label{app:short}

On GSM8K the initial prompt is already close to the best one, and the 4\% rule gives \val{3.8}{gsm8k.loss}\% fewer correct answers than the no-improvement baseline on the public test runs, within the share that it spends. Our greedy Banking77 runs accept candidates that are worse on new questions, and their accuracy falls from \val{42.7}{bank.q0}\% to \val{37.5}{bank.q}\%. There the 4\% rule loses \val{14.6}{bank.loss}\% against the no-improvement baseline, and the full-run baseline \val{16.8}{bank.loss_full}\%. The elasticity of both is zero or negative, so their elasticity-based share is at most \val{0.1}{fit.kind.public.gsm8k.qwen2_5-1_5b.high}\% (\cref{tab:fitted}).

We also replay \val{216}{short.runs} short runs on news topics (AG News), commonsense questions (CommonsenseQA) and emotions in messages (Emotion) \citep{zhang2015character,saravia2018carer,talmor2019commonsenseqa}, with \val{72}{short.blocks} disjoint blocks of questions and three models, Qwen2.5 1.5B, Qwen2.5 7B and SmolLM2 1.7B, each as task model and proposer model. A run has three rounds with 3, 4 and 8 candidates. Every version is scored on 32 questions that guide the rewriting and on a selection set of 32, and its accuracy comes from 144 other questions. Selection ends at a better version in \val{29}{short.better} runs, at an equally good one in \val{147}{short.same} and at a worse one in \val{40}{short.worse}, and accuracy moves from \val{67.8}{short.q0}\% to \val{67.3}{short.q1}\%. The no-improvement baseline leads the 4\% rule by \val{43.3}{-short.vs_never.4096}, \val{44.9}{-short.vs_never.8192}, \val{47.0}{-short.vs_never.16384} and \val{26.0}{-short.vs_never.32768} correct answers per 1{,}000 calls at 4{,}096, 8{,}192, 16{,}384 and 32{,}768 calls. The 4\% rule leads the full-run baseline by \val{129.9}{short.vs_full.4096} and \val{44.2}{short.vs_full.8192} at the two smaller total budgets. From 16{,}384 calls on, the rule runs all three rounds, and the two are the same.

\end{document}